\def\ispreprintbuild{1}
\documentclass[10pt]{article}

\ifdefined\ispreprintbuild
  \usepackage[preprint]{tmlr}
\else
  \usepackage{tmlr}
\fi

\usepackage{microtype}
\usepackage{graphicx}
\usepackage{subcaption}
\usepackage{booktabs}
\usepackage{amsmath}
\usepackage{amssymb}
\usepackage{mathtools}
\usepackage{amsthm}
\usepackage{algorithm}

\usepackage{algorithmic}
\usepackage{enumitem}
\usepackage{xcolor}
\usepackage{tikz}
\definecolor{mydarkblue}{rgb}{0,0.08,0.45}
\usepackage[colorlinks=true,linkcolor=mydarkblue,citecolor=mydarkblue,urlcolor=mydarkblue]{hyperref}
\ifdefined\ispreprintbuild
  \hypersetup{pdftitle={Estimator-Aware Residual Transport Couplings for Multilevel MCMC},pdfauthor={Juan Pablo Madrigal-Cianci}}
\else
  \hypersetup{pdftitle={Estimator-Aware Residual Transport Couplings for Multilevel MCMC},pdfauthor={Anonymous Authors}}
\fi
\usepackage[capitalize,noabbrev]{cleveref}
\crefname{appendix}{Appendix}{Appendices}

\theoremstyle{plain}
\newtheorem{theorem}{Theorem}[section]
\newtheorem{proposition}[theorem]{Proposition}
\newtheorem{lemma}[theorem]{Lemma}
\newtheorem{corollary}[theorem]{Corollary}
\theoremstyle{definition}

\newtheorem{assumption}[theorem]{Assumption}
\newtheorem*{mapassumption}{Assumption on the residual map}
\theoremstyle{remark}

\newcommand{\R}{\mathbb{R}}

\newcommand{\E}{\mathbb{E}}
\newcommand{\Prob}{\mathbb{P}}
\newcommand{\V}{\mathbb{V}}
\newcommand{\TV}{\mathrm{TV}}
\newcommand{\KL}{\mathrm{KL}}
\newcommand{\infl}{\mathcal I}
\newcommand{\Id}{\mathrm{Id}}
\newcommand{\nrm}[1]{\lVert #1 \rVert}
\newcommand{\abs}[1]{\lvert #1 \rvert}
\newcommand{\Lkl}{\mathcal{L}}
\newcommand{\B}{\mathcal{B}}

\newcommand{\A}{\mathcal{A}}

\title{Estimator-Aware Residual Transport Couplings\\for Multilevel MCMC}

\author{\name Juan Pablo Madrigal-Cianci \email juan.madrigalcianci@alumni.epfl.ch}

\begin{document}

\maketitle

\begin{abstract}
Multilevel Markov chain Monte Carlo requires a coupling that makes
the difference between successive posterior expectations inexpensive
to estimate. We move each coarse draw along a learned vector field
and scale the displacement by the size of the log-likelihood increment.
This separates what we learn from the scale at which we apply it,
so that we can reuse the field on finer grids. We derive the leading
variance of the correction for independent Metropolis--Hastings and
self-normalized importance sampling. For the latter, even an exact
transport can be suboptimal because a change in weight can offset
the change in the observable. We identify the first-order effect of
transport with a Stein control variate and use this identity to learn
the field by least squares. We test the method on elliptic inverse
problems and Gaussian process classification. On Darcy flow, reusing
a field on the two finest grids reduces time to the first estimate
of mean log permeability by a factor of $5.87$ relative to refitting
at fixed sample counts, with nearly unchanged root mean squared error.
\end{abstract}

\section{Introduction}\label{sec:intro}

Consider the problem of estimating the posterior mean of the
log permeability at a point in a porous medium from noisy pressure
measurements. Given a candidate permeability field, evaluating its
likelihood requires solving a partial differential equation (PDE)
for the pressure \citep{stuart2010inverse,latz2020well}. A fine grid
may be needed to predict the measurements accurately. Must we solve
the PDE on that grid for every sample used to estimate the mean?

To see how we can use coarse solves, consider two grids. The same
permeability field gives two numerical predictions of the pressure
at the sensors. Evaluating the likelihood of the observed data with
each prediction gives two posterior distributions. We can estimate
the mean under the fine posterior by estimating the coarse mean
and the difference between the two means. Repeating this argument
on successively coarser grids leaves one mean to estimate on the
coarsest grid and one difference for each pair of consecutive grids.

What matters here is that we have a sequence of approximations to
the same likelihood. In Gaussian process (GP) classification
\citep{rasmussen2006gpml}, for example, the likelihood depends on
the values of a latent function at the training inputs. We approximate
these values from a subset of inputs, called inducing points, using
the Nystr\"om method \citep{williams2000nystrom}. Starting with a
small subset, we add inducing points at each level. Each addition
enlarges the span of kernel columns available to represent the latent
function. The training data and the prior on its coefficients remain
fixed.

Index the approximations by $\ell=0,\ldots,L$, with $0$ the coarsest and $L$ the finest. At level $\ell$, let $d_\ell$ be the number
of parameters, $\pi_\ell$ their posterior distribution on $\R^{d_\ell}$
and $\varphi_\ell$ an integrable real-valued quantity of interest.
We write $\E_\mu[f]$ for the expectation of a function $f$ under a
probability measure $\mu$. Our target is the mean at level $L$.
Multilevel Monte Carlo \citep{giles2015multilevel} uses the identity
\begin{equation}\label{eq:telescoping}
  \E_{\pi_L}[\varphi_L] = \E_{\pi_0}[\varphi_0] + \sum_{\ell=1}^{L}
  \bigl(\E_{\pi_\ell}[\varphi_\ell] - \E_{\pi_{\ell-1}}[\varphi_{\ell-1}]\bigr).
\end{equation}
We call the difference in parentheses the level-$\ell$ correction
and denote it by $\Delta_\ell$. Even if $\Delta_\ell$ tends to zero,
the variance of an estimator based on two independent samples need not decrease. The usefulness of~\eqref{eq:telescoping} therefore depends
on how we couple the two evaluations.

Two multilevel Markov chain Monte Carlo (ML-MCMC) estimators use a
sample from the coarse posterior to estimate both terms of the
correction. Independent Metropolis--Hastings (IMH) uses it as a
proposal for a chain targeting the fine posterior
\citep{hoang2013complexity,dodwell2015hierarchical,madrigal2023imh}.
Self-normalized importance sampling (SNIS) uses the same coarse
samples twice, with importance weights for the fine expectation and
equal weights for the coarse one \citep{beskos2017mlsmc}. If the fine
posterior assigns most of its mass to a region rarely visited by the
coarse chain, IMH rejects many proposals and a few samples carry
most of the weight in SNIS.

Can we move each coarse sample towards the fine posterior before
proposing or reweighting it? \citet[Section~7.2.1]{madrigal2022thesis}
suggests using a map that approaches the identity as the discretization
is refined. The thesis leaves open how to learn such a map and how
the error in the learned map affects a multilevel estimate. We develop
this suggestion into a coupling construction and use the variance of
the resulting estimator to guide the choice of training objective.

Let $v$ be a coarse draw. If refinement
introduces new parameters, we first append independent draws from
their prior so that $v\in\R^{d_\ell}$ (\cref{sec:lift}). Let
$\varepsilon_\ell>0$ describe the scale of the log-likelihood
increment between levels and let $g:\R^{d_\ell}\to\R^{d_\ell}$ be a
vector field. We keep $v$ for the coarse evaluation and use its image
as the IMH proposal or the sample to be reweighted in SNIS. We define
the residual transport map $T_\ell$ by
\begin{equation}\label{eq:map}
 T_\ell(v)=v+\varepsilon_\ell g(v).
\end{equation}
For a PDE discretization with mesh width $h_\ell$ and log-likelihood
error of order $s>0$, we take $\varepsilon_\ell=h_\ell^s$. In the GP
example we estimate the scale directly from the standard deviation
of the log-likelihood difference on coarse samples. In either case,
we account for the change in proposal density in the acceptance
probability or the importance weight. \Cref{alg:multi} shows how
these weighted corrections combine with the base chain to estimate
the finest posterior mean.

\begin{figure}[!ht]
\centering
\includegraphics[width=0.90\linewidth]{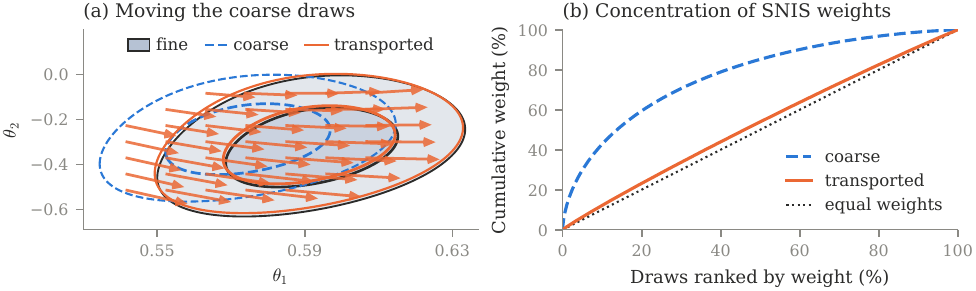}
\caption{Transport from 8 to 16 cells in the two-parameter elliptic
problem. (a) Arrows show the fitted displacement of the coarse draws.
Contours enclose $50\%$ and $90\%$ of the mass. (b) The heaviest
$10\%$ of the draws carry $43\%$ of the SNIS weight before transport
and $12\%$ afterwards.}\label{fig:illustration}
\end{figure}

At a single level, the step size can always be absorbed into the
field. The reason to separate them in~\eqref{eq:map} becomes clear
when we refine the grid. If halving the mesh width reduces the likelihood error by
$2^s$ without appreciably changing its dependence on the parameters,
we can try the same field with a displacement $2^{-s}$ times as
large. We still evaluate the fine likelihood for each estimate,
but avoid evaluating it and its derivatives on a new training set.

\Cref{fig:illustration} shows why one might train the map to match
the fine posterior. Moving the draws into regions of high posterior
mass raises IMH acceptance from $45\%$ to $94\%$ and makes the
importance weights nearly uniform. Would an exact match then give
the smallest possible variance?

Consider two normal distributions of
unit variance whose means differ by a small shift. Translating each
coarse draw by that shift matches the fine distribution exactly.
For the mean of the draw itself, every paired difference is constant.
For a rapidly oscillating function of the draw, the same translation
can give a much noisier estimate than leaving the draw in place and
reweighting it (\cref{sec:variance}). The observable therefore
matters even when exact transport is available.

We make four contributions.
\begin{enumerate}[leftmargin=1.5em,itemsep=2pt,topsep=3pt]
\item We turn the near-identity map in~\eqref{eq:map} into two
multilevel couplings on nested spaces. We prove validity for both,
including a conditional central limit theorem for SNIS when one chain
supplies both training and estimation draws (\cref{prop:validity}).
\item We derive how the same error in the learned field affects
distribution matching, acceptance and weighting. For SNIS the
relevant quantity is the variance of the combined change in weight
and observable (\cref{thm:expansion,thm:est_var}).
\item We identify this combined change with a Stein control,
construct a hybrid estimator that shares one map across observables,
and characterize when cancellation can reduce the variance from
second to fourth order (\cref{thm:cv_equiv,prop:rate_obstruction}).
\item We derive a closed-form regression that targets the correction
variance for one or several observables, including serial dependence.
We show how to reuse the fitted field on finer levels and measure the
resulting savings with all training costs included
(\cref{sec:regression,sec:exp}).
\end{enumerate}

For the permeability problem these results allow us to share work
both across locations and across grids. We can solve the fine
pressure equation once per draw and tailor a control to each
location. On Darcy flow, reusing the field learned on the $32^2$
to $64^2$ correction on the next two grids reduces time to the
first estimate from $12.42$ to $2.12$ seconds at fixed sample
counts, with nearly unchanged root mean squared error.

\subsection{Related work}

In multilevel MCMC the objective is to estimate a difference.
One way to induce dependence is to coordinate the transitions of two
chains, as in shared-noise Langevin methods
\citep{giles2016mlsgld,szpruch2016invariant,giles2020invariant}
and couplings of diffusions \citep{nusken2019constructing}.
Another is to evaluate both terms using one set of draws, as in
multilevel ratio estimators \citep{beskos2017mlsmc}. Our weighted
estimator takes the second approach. It keeps the coarse evaluation
fixed and learns where to evaluate the fine model.

Transport samplers learn maps to facilitate sampling from a target
\citep{parno2018transport,peherstorfer2019transport,gabrie2022adaptive,grenioux2023sampling,blechschmidt2026fm,baptista2026function}.
In a hierarchy one can exploit likelihood-informed subspaces
\citep{cui2019mldili}, couple posteriors through maps to a common
Gaussian reference \citep{muchandimath2025tm,muchandimath2025synce},
or couple particle populations by entropic optimal transport
\citep{beh2026seot,zhao2026seot,beh2026manifolds}. We learn a
single update between consecutive posteriors. Its residual
parameterization lets us use the discretization error to set the
size of the update. The criterion for choosing its direction comes
from the estimator that will use the transported draw.

This choice connects two uses of Stein operators. Stein transport
moves particles to change their distribution
\citep{reich2011dynamical,liu2016svgd,nusken2024stein}, whereas
Stein control variates adjust the integrand while preserving its
expectation \citep{mira2013zero,oates2017control,south2023regularized,li2023multilevel}.
For a small step, we show which control reproduces the effect of
moving a draw in the weighted correction. At a finite step there
is a practical difference. A control evaluated at the coarse draw
leaves the importance weights unchanged. Transport also changes
which draws carry most of the weight, as in \cref{fig:illustration}.
We exploit both effects in the hybrid estimator of \cref{sec:hybrid}.

\section{Problem Setting and Transport Estimators}\label{sec:setting}

\subsection{Posterior measures on a common space}\label{sec:lift}
We wish to estimate the correction $\Delta_\ell$ in~\eqref{eq:telescoping}.
We first put the two posterior distributions on the same space.
We can then ask how to use a sample from one distribution to
estimate an expectation under the other.

\phantomsection\label{sec:notation}
We equip Euclidean spaces with their Borel $\sigma$-algebras $\B$.
We use the same symbol for a probability measure and its Lebesgue
density when one exists. For a measurable real-valued function $f$,
we write $\E_\mu[f]$ and $\V_\mu[f]$ for its mean and variance under
a probability measure $\mu$, whenever they exist. For $1\le p<\infty$,
we use the norm
\[
 \|f\|_{L^p(\mu)}=\left(\int |f|^p\,\mathrm{d}\mu\right)^{1/p}.
\]
For vector-valued functions we replace the absolute value by the
Euclidean norm $\|\cdot\|_2$. We write $\|f\|_{L^\infty(\mu)}$ for
the essential supremum of $|f|$ under $\mu$. For a Lipschitz
observable $\varphi$, we denote a Lipschitz constant by $L_\varphi$.
We use $\TV$ for total variation distance, $\Rightarrow$ for
convergence in distribution and $\otimes$ for the product of measures.

We write $\Id$ for the identity map and $I_j$ for the identity matrix
of size $j$. The class $C^j$ consists of functions with continuous
derivatives through order $j$. We denote the Jacobian of a field $g$
by $\nabla g$, the Hessian of $f$ by $\nabla^2 f$, and the Frobenius
and Euclidean operator norms by $\|\cdot\|_F$ and $\|\cdot\|_{\rm op}$.
The \hyperref[sec:symbols]{index in Appendix~A} links the main
symbols to their definitions.

In asymptotic comparisons we use $\asymp$ and $\Theta$ for two-sided
bounds up to positive constants and $\sim$ for asymptotic equivalence.
A remainder $O_{L^p(\mu)}(t)$ has $L^p(\mu)$ norm bounded by a
constant times $|t|$.

Let $\mu_{0,\ell}$ be a centered Gaussian prior with symmetric positive
definite covariance $C_\ell$. Write $\theta$ for a parameter vector at this level. For a measurable negative log-likelihood
$\Phi_\ell:\R^{d_\ell}\to\R$ we assume that the evidence $Z_\ell$, defined by
\[
 Z_\ell=\int_{\R^{d_\ell}}\exp(-\Phi_\ell(\theta))\,\mu_{0,\ell}(\mathrm{d}\theta),
\]
is positive and finite. Denote the negative log posterior density up to
an additive constant by $U_\ell$ and its Lebesgue normalizer by
$\widetilde Z_\ell$. Bayes' formula gives
\begin{equation}\label{eq:posterior}
\begin{aligned}
 U_\ell(\theta)&=\Phi_\ell(\theta)+\tfrac12\|C_\ell^{-1/2}\theta\|_2^2,\\
 \widetilde Z_\ell&=(2\pi)^{d_\ell/2}(\det C_\ell)^{1/2}Z_\ell,
 &\pi_\ell(\theta)&=\widetilde Z_\ell^{-1}\exp(-U_\ell(\theta)).
\end{aligned}
\end{equation}

When refinement adds parameters, a coarse draw has too few coordinates
to evaluate the fine likelihood. We fill in the missing coordinates
in a way that preserves the coarse expectation.
Fix $\ell\ge1$. We assume that $d_\ell\ge d_{\ell-1}$ and that the
prior factors in the chosen coordinates. Denote by $d_\ell^\perp$
the number of new coordinates, by $\mu_{0,\ell}^\perp$ their prior law
and by $\Pi_{\ell-1}$ the projection onto the first $d_{\ell-1}$
coordinates. Thus
\[
 d_\ell^\perp=d_\ell-d_{\ell-1},\qquad
 \mu_{0,\ell}=\mu_{0,\ell-1}\otimes\mu_{0,\ell}^\perp.
\]
Given a draw from $\pi_{\ell-1}$, we append an independent draw from
$\mu_{0,\ell}^\perp$. This requires no additional PDE solve
\citep{dodwell2015hierarchical,madrigal2023imh}. We denote the law of
the resulting vector by $\widetilde\pi_{\ell-1}$, its potential by
$\widetilde U_{\ell-1}$, and the lifted observable by
$\widetilde\varphi_{\ell-1}$. More precisely,
\begin{equation}\label{eq:lift}
\begin{aligned}
 \widetilde\pi_{\ell-1}&=\pi_{\ell-1}\otimes\mu_{0,\ell}^\perp,
 &\widetilde\varphi_{\ell-1}&=\varphi_{\ell-1}\circ\Pi_{\ell-1},\\
 \widetilde U_{\ell-1}(v)&=\Phi_{\ell-1}(\Pi_{\ell-1}v)
 +\tfrac12\|C_\ell^{-1/2}v\|_2^2 .
\end{aligned}
\end{equation}
The two potentials now contain the same prior term. Consequently their
difference is the difference of the negative log-likelihoods, and the
ratio of fine to lifted coarse Lebesgue normalizers is $Z_\ell/Z_{\ell-1}$.
If the dimensions coincide the lift is the identity.

For the remainder of the analysis set $d=d_\ell$. We suppress the
tildes in~\eqref{eq:lift} and write $\Phi_{\ell-1}$ for
$\Phi_{\ell-1}\circ\Pi_{\ell-1}$ on the common space. Unless stated
otherwise, the fine and lifted coarse observables coincide. We denote
their common value by $\varphi$ and assume it is square integrable
under both laws. Appendix~A extends \cref{thm:est_var} to \hyperref[sec:levelobs]{level-dependent observables}.

\subsection{From a coarse sample to a weighted correction}\label{sec:weighted}

Fix a continuously differentiable bijection $T_\ell$ on $\R^d$ with
continuously differentiable inverse. We call such a map a $C^1$
diffeomorphism. Let $V\sim\pi_{\ell-1}$ and
denote the law of $T_\ell(V)$ by $q_{T_\ell}=T_{\ell\#}\pi_{\ell-1}$.
If $q_{T_\ell}=\pi_\ell$, the difference
$\varphi(T_\ell V)-\varphi(V)$ has expectation $\Delta_\ell$.
For a learned map, this equality of distributions is unlikely to
hold exactly. We therefore need to correct the law of the transported
sample.

At a point $x$ of the fine space, the required correction is the normalized density ratio $\bar w(x)=\pi_\ell(x)/q_{T_\ell}(x)$. We can evaluate
this ratio up to a constant without inverting the map. Indeed, for
$x=T_\ell v$, the change of variables formula gives
\[
 q_{T_\ell}(T_\ell v)=\frac{\pi_{\ell-1}(v)}
 {|\det\nabla T_\ell(v)|},\qquad
 \bar w(T_\ell v)=\frac{\pi_\ell(T_\ell v)}{\pi_{\ell-1}(v)}
                    |\det\nabla T_\ell(v)|.
\]
Substituting the two posterior densities from
\eqref{eq:posterior} and~\eqref{eq:lift} separates the unknown
ratio of evidences from the part we can compute. We call the latter
the unnormalized weight of the coarse draw $v$ and denote it by $\omega(v)$.
Thus
\begin{equation}\label{eq:weight}
 \omega(v):=\frac{\exp[-U_\ell(T_\ell v)]}{\exp[-U_{\ell-1}(v)]}
             |\det\nabla T_\ell(v)|,\qquad
 \bar w(T_\ell v)=\frac{Z_{\ell-1}}{Z_\ell}\,\omega(v).
\end{equation}
The Jacobian accounts for the change in volume under transport.
For the identity map, $\omega(v)$ reduces to the ratio of the fine
and coarse likelihoods at $v$. For a fixed map and a stored coarse
potential, evaluating~\eqref{eq:weight} requires one fine potential
evaluation and no fine gradient.

Write $m_{\rm f}=\E_{\pi_\ell}[\varphi]$ and
$m_{\rm c}=\E_{\pi_{\ell-1}}[\varphi]$ for the two means. Since
$\bar w$ integrates to one under $q_{T_\ell}$, taking the coarse
expectation in~\eqref{eq:weight} gives
$\E_{\pi_{\ell-1}}[\omega]=Z_\ell/Z_{\ell-1}$. We can therefore
express the fine mean using only expectations under the coarse law,
\[
 m_{\rm f}
 =\E_{q_{T_\ell}}[\bar w\,\varphi]
 =\E_{\pi_{\ell-1}}[\bar w(T_\ell V)\varphi(T_\ell V)]
 =\frac{\E_{\pi_{\ell-1}}[\omega(V)\varphi(T_\ell V)]}
        {\E_{\pi_{\ell-1}}[\omega(V)]}.
\]
Let $Y^1,\ldots,Y^N$ be the first $N$ states of an ergodic Markov
chain with transition kernel $P_{\ell-1}$ and invariant law
$\pi_{\ell-1}$. Replacing both expectations in this ratio by averages
over the chain and subtracting the average of $\varphi$ on the
\emph{same} states gives the transported SNIS estimator
$\hat\Delta_\ell$ of $m_{\rm f}-m_{\rm c}$,
\begin{equation}\label{eq:snis}
  \hat\Delta_\ell :=
  \underbrace{\frac{\sum_{n=1}^N\omega(Y^n)\,\varphi(T_\ell Y^n)}
    {\sum_{n=1}^N\omega(Y^n)}}_{\text{transported fine mean}}
   -\underbrace{\frac1N\sum_{n=1}^N\varphi(Y^n)}_{\text{coarse mean}}.
\end{equation}
The normalization removes the unknown evidence ratio. It also makes
the fine estimate a ratio of random averages, so the correction can
be biased for finite $N$.

\subsection{Residual transport in multilevel MCMC}\label{sec:multi}

We can now assemble the estimator in~\eqref{eq:telescoping}. At level
zero we estimate the mean directly. For each subsequent correction we
run a chain targeting the preceding posterior. Each state serves twice.
It supplies the coarse value and, after the residual step~\eqref{eq:map},
the fine value and its weight. Only the fine value is reweighted. We require each fitted map to be a
diffeomorphism as in \cref{sec:weighted}.

Let $N_0$ be the number of retained base states $Y_0^n$, and let
$N_\ell$ be the number retained for correction $\ell$. We write
$\widehat m_0$ for the base average and $g_\ell$ for the field chosen
at that correction. Within each level, $v_n$ denotes the lifted
coarse state, $x_n$ its image and $w_n$ its unnormalized weight.
We display both level indices on the observables to allow their
discretizations to differ.

\begin{algorithm}[H]
\caption{Multilevel MCMC with residual transport and self-normalized importance sampling}\label{alg:multi}
\begin{algorithmic}[1]
\small
\STATE \textbf{Input} posterior hierarchy, observables, step sizes $\varepsilon_1,\ldots,\varepsilon_L$, sample counts $N_0,\ldots,N_L$ and a rule for fitting or reusing fields.
\STATE Run a chain targeting $\pi_0$ and set $\widehat m_0\gets N_0^{-1}\sum_{n=1}^{N_0}\varphi_0(Y_0^n)$.
\FOR{$\ell=1,\ldots,L$}
  \STATE Start a separate chain targeting $\pi_{\ell-1}$.
  \STATE Fit $g_\ell$ on an initial segment or reuse a previously fitted field (\cref{alg:online}). Freeze it before estimation.
  \FOR{$n=1,\ldots,N_\ell$}
    \STATE Advance the chain and lift the new draw to $v_n$ by~\eqref{eq:lift}.
    \STATE Apply~\eqref{eq:map} to get $x_n\gets v_n+\varepsilon_\ell g_\ell(v_n)$ and compute $w_n\gets\omega(v_n)$ by~\eqref{eq:weight}.
    \STATE Evaluate $\widetilde\varphi_{\ell-1}(v_n)$ and $\varphi_\ell(x_n)$.
  \ENDFOR
  \STATE $\displaystyle\hat\Delta_\ell\gets
    \frac{\sum_{n=1}^{N_\ell}w_n\varphi_\ell(x_n)}{\sum_{n=1}^{N_\ell}w_n}
    -\frac{1}{N_\ell}\sum_{n=1}^{N_\ell}\widetilde\varphi_{\ell-1}(v_n)$.
\ENDFOR
\STATE \textbf{Return} $\displaystyle\widehat m_0+\sum_{\ell=1}^L\hat\Delta_\ell$ as the estimate of $\E_{\pi_L}[\varphi_L]$.
\end{algorithmic}
\end{algorithm}

The finest posterior enters through likelihood evaluations in the
last correction. We never need to run a chain targeting $\pi_L$.
Even when we reuse a field, we recompute the weights on each level
and normalize them within that level. The choice left open in
\cref{alg:multi} is how to learn the field. To make that choice we
need to know which fluctuations in the two averages cancel.

\subsection{Sampling error of one correction}\label{sec:sampling}
We return to a single level with a common observable and write
$N=N_\ell$. To see what determines the sampling error, subtract $m_{\rm f}$ from
the first term of~\eqref{eq:snis} and $m_{\rm c}$ from the second.
Write $\bar\omega_N=N^{-1}\sum_{n=1}^N\omega(Y^n)$ for the sample
mean of the weights. Bringing $m_{\rm f}$ inside the numerator gives
the exact identity
\[
 \hat\Delta_\ell-\Delta_\ell
 =\frac1N\sum_{n=1}^N
 \left[
 \frac{\omega(Y^n)}{\bar\omega_N}
       \bigl(\varphi(T_\ell Y^n)-m_{\rm f}\bigr)
 -\bigl(\varphi(Y^n)-m_{\rm c}\bigr)\right].
\]
Under the coarse law, $\omega(V)(\varphi(T_\ell V)-m_{\rm f})$
has mean zero by the ratio formula above. Under the central limit theorem (CLT) conditions of \cref{prop:validity}, its
sample average fluctuates on the scale $N^{-1/2}$. Replacing
$\bar\omega_N$ by its almost sure limit $\E_{\pi_{\ell-1}}[\omega]$
therefore changes the error by a term negligible on that scale.

By~\eqref{eq:weight}, the resulting coefficient of the centered fine
observable is $\bar w(T_\ell v)$. We call the contribution of a
single state $v$ to this first-order approximation the \emph{influence
function} and denote it by $\infl$,
\begin{equation}\label{eq:influence}
 \infl(v)=\bar w(T_\ell v)\bigl(\varphi(T_\ell v)-m_{\rm f}\bigr)
                    -\bigl(\varphi(v)-m_{\rm c}\bigr).
\end{equation}
In particular, $\E_{\pi_{\ell-1}}[\infl]=0$. Writing
$o_{\Prob}(N^{-1/2})$ for a term that converges to zero in probability
after multiplication by $\sqrt N$, we have
\[
 \hat\Delta_\ell-\Delta_\ell
 =\frac1N\sum_{n=1}^N\infl(Y^n)+o_{\Prob}(N^{-1/2}).
\]
For independent draws, the asymptotic variance of the estimator is
therefore the variance of $\infl$ under $\pi_{\ell-1}$. For a Markov
chain, we must also account for dependence between draws.
We write $\infl_{T_\ell}$ when comparing different maps.

For a chain started in stationarity, denote its path law by
$\Prob_{\pi_{\ell-1},P_{\ell-1}}$ and covariance under that law by
$\mathrm{Cov}_{\pi_{\ell-1},P_{\ell-1}}$. For a square-integrable
function $f$, define its long-run variance $\Sigma_{P_{\ell-1}}(f)$
by the following series whenever it converges,
\begin{equation}\label{eq:longrun}
 \Sigma_{P_{\ell-1}}(f)=\V_{\pi_{\ell-1}}[f]+2\sum_{t=1}^\infty
 \mathrm{Cov}_{\pi_{\ell-1},P_{\ell-1}}(f(Y^1),f(Y^{1+t})).
\end{equation}
The random denominator in~\eqref{eq:snis} can introduce bias at
finite $N$. With independent coarse draws we can instead use the
weight in an IMH acceptance test (\cref{alg:imh}). At step $n$,
propose the image of a fresh coarse draw $V^n$ and accept with
probability equal to its weight divided by the stored weight of the
current state, capped at one. Pair the resulting fine state
$X_{\rm f}^n$ with $V^n$ even on rejection. Denote the stationary
pair law by $\nu_\ell$ and the variance of the paired difference
under this law by $\sigma_\ell^2$.

\begin{proposition}[Validity of the two corrections]\label[proposition]{prop:validity}
Fix a $C^1$ diffeomorphism $T_\ell$ and an observable integrable
under both laws. For independent coarse proposals the IMH pair at
stationarity has marginals $\pi_\ell$ and $\pi_{\ell-1}$, hence
$\E_{\nu_\ell}[\varphi(X_{\rm f}^n)-\varphi(V^n)]=\Delta_\ell$.

For an ergodic coarse chain, \eqref{eq:snis} converges almost surely
to $\Delta_\ell$. If the chain is geometrically ergodic and
$\omega$, $\omega(\varphi\circ T_\ell)$ and $\varphi$ have finite
moments of order $2+\delta$ under $\pi_{\ell-1}$ for some $\delta>0$,
then
\[
 \sqrt N(\hat\Delta_\ell-\Delta_\ell)
 \Rightarrow\mathcal N(0,\Sigma_{P_{\ell-1}}(\infl)).
\]
The SNIS conclusions hold conditionally on a fixed finite training
segment if the map fitted on it is frozen, these conditions hold
for almost every fit and the continuing chain converges in total
variation from almost every training endpoint.
\end{proposition}
\begin{proof}
The IMH acceptance ratio follows from~\eqref{eq:weight} because
the evidence ratio cancels. For SNIS the ergodic theorem applies
to both sample averages in the ratio and to the coarse mean.
The joint CLT and the expansion leading to~\eqref{eq:influence}
give the stated variance. \Cref{prop:exact,prop:snis} give the
stationarity and conditioning arguments and single-draw bounds.
\end{proof}

For fixed maps and independent chains the variances in
\cref{alg:multi} add. Correction $\ell$ contributes approximately
$\Sigma_{P_{\ell-1}}(\infl_{T_\ell})/N_\ell$ to the sampling variance.
Improving a correction has little effect if the base chain already
accounts for most of the error.

\subsection{How the field changes the training loss}\label{sec:stein}

Both corrections benefit from weights close to one. How can we
train the field $g$ in~\eqref{eq:map} when the normalized weights
are unavailable? One approach is to minimize the reverse
Kullback--Leibler divergence $\Lkl_\ell(T_\ell)$ from the proposal
to the fine posterior. Writing $\KL$ for this divergence, we obtain
\begin{equation}\label{eq:kl}
\begin{aligned}
 \Lkl_\ell(T_\ell)&:=\KL(q_{T_\ell}\,\|\,\pi_\ell)
 =\int_{\R^d}q_{T_\ell}(x)\log\frac{q_{T_\ell}(x)}{\pi_\ell(x)}\,\mathrm{d}x\\
 &=-\E_{\pi_{\ell-1}}[\log\omega(V)]+\log(Z_\ell/Z_{\ell-1}).
\end{aligned}
\end{equation}
Indeed, the logarithm in the integral is $-\log\bar w(x)$.
Setting $x=T_\ell v$ and applying~\eqref{eq:weight} gives the second
line. The unknown constant is independent of $g$. Thus we can train
on coarse draws by averaging the following loss, denoted by
$\mathcal J_g$,
\phantomsection\label{def:loss}
\[
 \mathcal J_g(v):=-\log\omega(v)
 =U_\ell(T_\ell v)-U_{\ell-1}(v)-\log|\det\nabla T_\ell(v)|.
\]

Two fields can have very similar expected losses yet give quite
different losses on the same training draw. For small steps, the
leading difference comes from a term whose coarse expectation is
zero under the conditions below. Removing it makes it easier to
compare fields on a finite training set.

\phantomsection\label{ass:map}
\begin{mapassumption}
The functions $U_{\ell-1}$ and $\Phi_\ell$ belong to $C^2(\R^d)$.
The field $g\in C^1(\R^d;\R^d)$ is globally Lipschitz with Lipschitz
constant $\operatorname{Lip}(g)$ satisfying
$\varepsilon_\ell\operatorname{Lip}(g)\le\tfrac12$.
\end{mapassumption}
This step bound makes $T_\ell$ a global diffeomorphism
\citep{behrmann2019invertible}. To identify the linear term, split
the fine potential into the coarse potential and the likelihood
increment. Moving $v$ by $\varepsilon_\ell g(v)$ changes the coarse
potential to first order by
$\varepsilon_\ell\nabla U_{\ell-1}(v)\cdot g(v)$. The corresponding
term in the log determinant is $\varepsilon_\ell\nabla\cdot g(v)$,
where $\nabla\cdot g$ denotes the divergence of $g$.

The coarse Langevin Stein operator $\A_{\ell-1}$ collects these two
derivatives. Writing $(\pi_{\ell-1}g)(v):=\pi_{\ell-1}(v)g(v)$ for the pointwise
product of the coarse density and the field, we have
\begin{equation}\label{eq:stein}
 \A_{\ell-1}g(v):=\nabla\cdot g(v)-\nabla U_{\ell-1}(v)\cdot g(v)
 =\frac{\nabla\cdot(\pi_{\ell-1}g)(v)}{\pi_{\ell-1}(v)} .
\end{equation}
The last equality follows from the product rule. Since the log
determinant is subtracted in the loss, the two linear terms combine
to give $-\varepsilon_\ell\A_{\ell-1}g(v)$. Taking a coarse
expectation cancels the denominator,
\[
 \E_{\pi_{\ell-1}}[\A_{\ell-1}g]
 =\int_{\R^d}\nabla\cdot(\pi_{\ell-1}g)(v)\,\mathrm{d}v.
\] This integral vanishes when the product field belongs
to $W^{1,1}(\R^d;\R^d)$, meaning that its components and their first
weak derivatives are Lebesgue integrable. We therefore add the
zero-mean control $\varepsilon_\ell\A_{\ell-1}g(V)$ to the sample
loss and denote the adjusted loss by $\mathcal J_g^{\rm cv}$,
\phantomsection\label{def:adjusted}
\[
 \mathcal J_g^{\rm cv}(v):=\mathcal J_g(v)+\varepsilon_\ell\A_{\ell-1}g(v).
\]

To see what remains, compare this loss with the loss for the identity
map. The prior terms cancel at the same point $v$. Denoting the
scaled likelihood increment by $\psi_\ell$, we have
\begin{equation}\label{eq:psi}
 \psi_\ell(v):=\frac{\Phi_\ell(v)-\Phi_{\ell-1}(v)}{\varepsilon_\ell},
 \qquad \mathcal J_0(v)=\varepsilon_\ell\psi_\ell(v).
\end{equation}
By Taylor expansion the adjusted loss differs from the identity
loss only at second order. We denote by $Q(v)$ the sum of the
directional curvature, likelihood-gradient and Jacobian bounds
derived in~\eqref{eq:curvature}. In particular, \cref{prop:stein_cv}
gives
\[
 |\mathcal J_g^{\rm cv}(v)-\varepsilon_\ell\psi_\ell(v)|
 \le\varepsilon_\ell^2Q(v).
\]
The first-order term is independent of the field and drops out
of the training gradient. This makes reverse KL easier to optimize.
Does minimizing it also minimize the variance of the correction?

\section{Choosing a field for the multilevel correction}\label{sec:theory}

A map that matches the fine posterior gives constant weights.
To see what remains random, add and subtract the unweighted fine
evaluation in~\eqref{eq:influence}. This gives
\[
 \infl(v)=
 \underbrace{\varphi(T_\ell v)-\varphi(v)}_{\text{change due to transport}}
 +\underbrace{(\bar w(T_\ell v)-1)(\varphi(T_\ell v)-m_{\rm f})}_{\text{change due to weighting}}
 -\Delta_\ell .
\]
Matching the posteriors eliminates the second term. For a given
observable, however, a better choice may be to leave enough variation
in the weights to offset the first term. To find such a field we need
to know how \emph{both} terms change when we vary $g$.

For a small step the observable changes by its directional derivative
times the step size. To obtain the corresponding change in the weight
we take logarithms and use the training loss in \cref{sec:stein}.

\subsection{Which part of the weight can the field remove?}\label{sec:weight_error}

Return to the normal distributions in the introduction. Let the coarse
law be $\mathcal N(0,1)$ and the fine law $\mathcal N(\varepsilon_\ell,1)$.
A constant field $g(v)=c$ shifts every draw by $c\varepsilon_\ell$.
Write $r(v)=\log\bar w(T_\ell v)$ for the log density ratio at the
transported draw. Dividing the two normal densities gives
\[
 r(v)=-\tfrac12\bigl(v-(1-c)\varepsilon_\ell\bigr)^2+\tfrac12v^2
     =\varepsilon_\ell(1-c)v-\tfrac12\varepsilon_\ell^2(1-c)^2 .
\]
Only the first term varies across draws. The second cancels from
the normalized weights in~\eqref{eq:snis}. Choosing $c=1$ removes all
weight variation. What plays the role of $(1-c)v$ for a general
posterior and a nonconstant field?

In general, $r(v)=-\mathcal J_g(v)-\log(Z_\ell/Z_{\ell-1})$
by~\eqref{eq:weight}. Write $e_g(v)$ for the difference between the identity and
adjusted losses divided by $\varepsilon_\ell^2$, so that $|e_g(v)|\le Q(v)$.
Substituting $\mathcal J_g=\mathcal J_g^{\rm cv}-\varepsilon_\ell\A_{\ell-1}g$
gives
\begin{equation}\label{eq:logratio}
 r(v)=\varepsilon_\ell\bigl(\A_{\ell-1}g(v)-\psi_\ell(v)\bigr)
 +\varepsilon_\ell^2 e_g(v)-\log(Z_\ell/Z_{\ell-1}).
\end{equation}

As in the normal example, adding a constant to all log weights leaves
\eqref{eq:snis} unchanged. We remove constants by subtracting the
coarse mean, writing $f^\circ=f-\E_{\pi_{\ell-1}}[f]$ for any
integrable $f$. With the identity map, the first-order coefficient
after centering is $-\psi_\ell^\circ$. Its root mean square
$\eta_\ell=\|\psi_\ell^\circ\|_{L^2(\pi_{\ell-1})}$ gives a baseline
against which to judge a learned field. For $0<\eta_\ell<\infty$,
denote the remaining coefficient by $a_g$, the \emph{Stein defect},
and its relative size by $\rho_\ell(g)$,
\begin{equation}\label{eq:defect}
 a_g=(\A_{\ell-1}g-\psi_\ell)^\circ,\qquad
 \rho_\ell(g)=\|a_g\|_{L^2(\pi_{\ell-1})}/\eta_\ell .
\end{equation}
In the normal example $a_g(v)=(1-c)v$ and $\rho_\ell(g)=|1-c|$.
In general, reducing weight variation to first order amounts to
regressing $\psi_\ell^\circ$ on $(\A_{\ell-1}g)^\circ$. Both can be
evaluated on coarse draws without knowing either evidence.

To quantify the error in this linear approximation, let $R=r^\circ$
be the centered log weight and write $S_g=R/\varepsilon_\ell$.
Centering~\eqref{eq:logratio} gives
\begin{equation}\label{eq:centerlog}
 S_g=a_g+\varepsilon_\ell e_g^\circ,\qquad R=\varepsilon_\ell S_g .
\end{equation}
If the second term
in~\eqref{eq:centerlog} is small relative to the first, the regression
accurately predicts the variation of the log weights. To predict the
variation of the weights themselves we must also control rare large
values, since exponentiation can magnify a small number of errors.

\begin{assumption}[Scale, curvature and tails]\label[assumption]{ass:standing}
We use the following \hyperref[app:conditions]{conditions, specified in Appendix~A}.
The \hyperref[ass:A1]{scale condition (A1)} requires a smooth invertible residual
step and a likelihood increment whose centered root mean square
is of order $\varepsilon_\ell$. The \hyperref[ass:A2]{curvature condition (A2)}
requires the bound $Q$ in~\eqref{eq:curvature} to be square integrable
under the coarse law. For the positive tail of the log weight we require either
\hyperref[ass:A3a]{moment bounds (A3a)} or
\hyperref[ass:A3b]{an upper bound (A3b)}.
\end{assumption}

\subsection{What does matching the posterior achieve?}\label{sec:distribution}

In the normal
example, halving $|1-c|$ divides the reverse KL divergence by four.
To understand when this prediction applies more generally, recall
that $\Lkl_\ell(T_\ell)=-\E_{\pi_{\ell-1}}[r]$ by~\eqref{eq:kl}.
Since the normalized weights integrate to one,
\[
 1=\E_{\pi_{\ell-1}}[e^r]
 =e^{-\Lkl_\ell(T_\ell)}\E_{\pi_{\ell-1}}[e^R],
 \qquad
 \Lkl_\ell(T_\ell)=\log\E_{\pi_{\ell-1}}[e^R].
\]
The variance of the normalized weight under the proposal is the
Pearson divergence $\chi^2(\pi_\ell\|q_{T_\ell})=\E_{q_{T_\ell}}[(\bar w-1)^2]$.
The linear term in the expansion of $e^R$ averages to zero.
The quadratic term is half the variance of $R$, which by
\eqref{eq:centerlog} is governed to first order by the regression
error. In particular, both reverse KL and the variance of the weights
depend to leading order on the same mean squared regression error.

\begin{theorem}[Second-order KL and $\chi^2$ expansions; {\hyperref[proof:expansion]{proof in Appendix~A}}]\label{thm:expansion}
Under \cref{ass:standing}, the reverse KL divergence is half the
variance of the log weight up to the
\hyperref[app:finite]{finite-step remainder in Appendix~A}.
Let $R_+=\max(R,0)$. If $\|Q\|_{L^2(\pi_{\ell-1})}$ and
$\E_{\pi_{\ell-1}}[(1+|S_g|^3)e^{2R_+}]$ are uniformly bounded
along a refinement sequence, then
\[
 \begin{aligned}
  2\Lkl_\ell(T_\ell)
  &=\varepsilon_\ell^2\|a_g\|_{L^2(\pi_{\ell-1})}^2+O(\varepsilon_\ell^3),\\
  \chi^2(\pi_\ell\|q_{T_\ell})
  &=\varepsilon_\ell^2\|a_g\|_{L^2(\pi_{\ell-1})}^2+O(\varepsilon_\ell^3).
 \end{aligned}
\]
\end{theorem}

\begin{corollary}[Gain under refinement]\label[corollary]{cor:regimes}
Under the \hyperref[app:uniform]{uniform conditions in Appendix~A}
for the fitted and identity maps, the following hold.
\begin{enumerate}[label=(\roman*),leftmargin=1.8em,itemsep=1pt,topsep=2pt]
\item If $\rho_\ell(g_\ell)\to\rho_\infty>0$, the ratio of fitted to
identity reverse KL tends to $\rho_\infty^2$.
\item If $\|a_{g_\ell}\|_{L^4(\pi_{\ell-1})}=O(\varepsilon_\ell)$ under
(A3a), or $\|a_{g_\ell}\|_{L^2(\pi_{\ell-1})}=O(\varepsilon_\ell)$ under
(A3b), then $\Lkl_\ell(T_\ell)=O(\varepsilon_\ell^4)$, compared with
$\Lkl_\ell(\Id)\asymp\varepsilon_\ell^2$.
\end{enumerate}
\end{corollary}

We can estimate the size of the constant-factor gain before using
the field in a correction. Let $\mathcal R_\ell^2$ denote the fraction
of the variance of $\psi_\ell$ explained by its least-squares
projection on the centered Stein features of the chosen basis.
The unexplained fraction is precisely $\rho_\ell(g)^2$ for the
population fit (\cref{cor:stein_ls}). A fit explaining $90\%$ of
the variance therefore predicts a tenfold reduction in reverse KL
in the small-step limit. Does it also predict a tenfold reduction
in the variance of the quantity we average?

\subsection{Does a better fit reduce the correction variance?}\label{sec:variance}

The distribution fit would choose $c=1$ in the Gaussian example
for every observable. To see what it misses, return to the two
terms at the start of \cref{sec:theory}. Exponentiating the centered
log weight and dividing by its coarse mean gives the normalized
weight. Since $a_g$ has mean zero, this normalization leaves its
first-order coefficient unchanged. The two contributions to the
sampling error, after division by the step size, are therefore
\[
 \nabla\varphi\cdot g
 \qquad\text{and}\qquad
 a_g\,\varphi^\circ .
\]
When $a_g=0$, every fluctuation of the directional derivative remains.
When $a_g$ is nonzero, the covariance between these contributions
can be negative. The second part of \cref{thm:est_var} makes this
calculation precise for the chain used by \cref{alg:multi}.

The same reasoning cannot be applied to the acceptance test.
For IMH, the size of a rejection matters as much as its probability.
Consider two independent coarse draws $X,X'$. Their defect difference
sets the first-order scale of the rejection probability. Their squared
observable difference measures the cost of that rejection. For a square-integrable function $a$, let $J_\varphi(a)$ denote half
the expected product. Whenever $J_\varphi(-\psi_\ell^\circ)>0$, denote
the ratio of the transported and identity coefficients by
$\rho_{\mathrm{IMH},\varphi}(g)$. Thus
\begin{equation}\label{eq:imhfunctional}
 J_\varphi(a)=\tfrac12\E_{\pi_{\ell-1}^{\otimes 2}}
 \!\left[(\varphi(X)-\varphi(X'))^2 |a(X)-a(X')|\right],
 \qquad
 \rho_{\mathrm{IMH},\varphi}(g)=
 \frac{J_\varphi(a_g)}{J_\varphi(-\psi_\ell^\circ)} .
\end{equation}
This functional is homogeneous of degree one in $a$. It depends on
the joint law of $a$ and $\varphi$, so knowledge of the norm of
the defect alone does not determine the IMH variance.

\begin{theorem}[Leading-order IMH and SNIS variances; {\hyperref[proof:est_var]{proof in Appendix~A}}]\label{thm:est_var}
Suppose \cref{ass:standing}~\textup{\hyperref[ass:A1]{\textbf{(A1)}}} holds.
Along refinement sequences assume uniform bounds on the stated moments,
tail constants and observable Lipschitz constants. Let $L^2_0(\pi_{\ell-1})$ denote the subspace of centered
square-integrable functions. We write $\gamma_{\mathrm{gap},\ell}$
for the absolute spectral gap, i.e., one minus the operator norm of
$P_{\ell-1}$ on this subspace.
\begin{enumerate}[label=(\roman*),leftmargin=1.8em,itemsep=2pt,topsep=3pt]
  \item \phantomsection\label{part:imh}\emph{IMH.} Suppose
    $M_S,M_Q$ are finite bounds on $|S_g|,Q$, respectively, almost surely under $\pi_{\ell-1}$,
    $\varphi$ is $L_\varphi$-Lipschitz, and
    $\varphi,\|g\|_2\in L^4(\pi_{\ell-1})$. Denote the observable
    difference at stationarity by $D^n=\varphi(X_{\rm f}^n)-\varphi(V^n)$.
    With covariance taken along the stationary pair process, let
    $\sigma_{\mathrm{IMH},\ell}^2=\sigma_\ell^2+
    2\sum_{t=1}^\infty\mathrm{Cov}_{\nu_\ell}(D^0,D^t)$ be its long-run
    variance. The single-pair and long-run variances satisfy
    \begin{equation}\label{eq:imh_exact_var}
      \sigma_\ell^2=\varepsilon_\ell J_\varphi(a_g)+O(\varepsilon_\ell^2),
      \qquad \sigma_{\mathrm{IMH},\ell}^2=\varepsilon_\ell J_\varphi(a_g)+O(\varepsilon_\ell^2).
    \end{equation}
    If identity also satisfies (i) and both coefficients are positive,
    their ratio (identity over transport) is
    $\rho_{\mathrm{IMH},\varphi}(g)^{-1}$, and by Cauchy--Schwarz
    ($J_\varphi(a_g) \leq 4\nrm{\varphi}_{L^4(\pi_{\ell-1})}^2\nrm{a_g}_{L^2(\pi_{\ell-1})}$),
    $\nrm{a_{g_\ell}}_{L^2(\pi_{\ell-1})} = O(\varepsilon_\ell)$ is sufficient
    for $\sigma_{\mathrm{IMH},\ell}^2 = O(\varepsilon_\ell^2)$.
  \item \phantomsection\label{part:snis}\emph{SNIS influence function~\eqref{eq:snis}.}  Suppose
    $\varphi\in C^2(\R^d)$ and the
    \hyperref[app:snisbounds]{fourth-moment and weight-tail conditions}
    in Appendix~A hold. Denote the centered
    first-order coefficient of~\eqref{eq:influence} by $H_{\varphi,g}$.
    More precisely,
    \begin{equation}\label{eq:snis_inf}
      \infl = \varepsilon_\ell\,H_{\varphi, g} + O_{L^2(\pi_{\ell-1})}(\varepsilon_\ell^2),
      \qquad
      H_{\varphi, g} := \bigl(\nabla\varphi\cdot g + a_g\,\varphi^\circ\bigr)^\circ,
    \end{equation}
    so $\V_{\pi_{\ell-1}}[\infl] = \varepsilon_\ell^2\,\V_{\pi_{\ell-1}}[H_{\varphi, g}] + O(\varepsilon_\ell^3)$.
    If $P_{\ell-1}$ is $\pi_{\ell-1}$-reversible with spectral gap
    $\gamma_{\mathrm{gap},\ell} > 0$, then
    $\Sigma_{P_{\ell-1}}(\infl) = \varepsilon_\ell^2\,\Sigma_{P_{\ell-1}}(H_{\varphi, g}) + O(\varepsilon_\ell^3/\gamma_{\mathrm{gap},\ell})$
    (and $O(\varepsilon_\ell^3)$ uniformly along a refinement sequence whenever
    the moment/tail bounds are uniform in $\ell$ and
    $\inf_\ell \gamma_{\mathrm{gap},\ell} > 0$).
\end{enumerate}
\end{theorem}

Setting $a_g=0$ removes the order-$\varepsilon_\ell$ IMH term. For SNIS,
\eqref{eq:snis_inf} then reduces to
$H_{\varphi,g}=(\nabla\varphi\cdot g)^\circ$. Thus a perfect first-order
fit still leaves variance whenever the change in the observable varies
across draws. Conversely, a nonzero weight term can offset this change.
The following example shows why this changes the choice of field.

\phantomsection\label{ex:shift}
Return to the shift in \cref{sec:weight_error}. Let $X\sim\mathcal N(0,1)$.
Inserting $g=c$ and $a_g(X)=(1-c)X$ in~\eqref{eq:snis_inf} gives
\[
 H_{\varphi,c}(X)
 =\bigl(c\,\varphi'(X)+(1-c)X\varphi^\circ(X)\bigr)^\circ .
\]
For $\varphi(x)=x$ this is $(1-c)(X^2-1)$. The exact shift $c=1$
eliminates the variance. Now take $\varphi_\zeta(x)=\sin(\zeta x)$
with frequency $\zeta>0$. The exact shift leaves the centered
derivative $\zeta\cos(\zeta X)-\zeta e^{-\zeta^2/2}$, whereas the
identity leaves centered $X\sin(\zeta X)$. Using
$\E_{\pi_{\ell-1}}[\cos(tX)]=e^{-t^2/2}$ for real $t$ gives
\[
 \V_{\pi_{\ell-1}}[H_{\varphi_\zeta,1}]
 =\zeta^2\left(\tfrac{1+e^{-2\zeta^2}}2-e^{-\zeta^2}\right)
 \sim \tfrac12\zeta^2,\qquad
 \V_{\pi_{\ell-1}}[H_{\varphi_\zeta,0}]
 \le \E_{\pi_{\ell-1}}[X^2]=1.
\]
Thus the same exact transport that eliminates the error for one
mean can be arbitrarily worse than identity weighting in the leading
variance for another.

\subsection{Can several observables share one transport?}\label{sec:hybrid}

The Gaussian example suggests fitting a different field for each
observable. For the permeability problem this would mean solving the
fine pressure equation twice per draw just to estimate the mean at
two locations. We can avoid the second solve if we can reproduce
the effect of changing fields with a function of the coarse draw.

The product rule gives exactly such a function. Applying~\eqref{eq:stein}
to the field $v\mapsto\varphi^\circ(v)g(v)$ yields
\[
 \A_{\ell-1}(\varphi^\circ g)
 =\nabla\varphi\cdot g+\varphi^\circ\A_{\ell-1}g .
\]
The right-hand side contains exactly the two terms in
\eqref{eq:snis_inf} that depend on the field, provided the Stein
terms have mean zero. Thus we can change the leading influence
by adding a control evaluated at the coarse draw. In particular,
we can transport once with a common field and adjust the result
separately for each observable. This connects the pathwise and
score-function derivatives of Monte Carlo estimators
\citep{ruiz2016generalized,jankowiak2018pathwise,mohamed2020monte}
to Stein control variates
\citep{oates2017control,south2023regularized,li2023multilevel}.

Let $g_D$ be a field fitted to the distributions and $g_O$ a field
fitted to the observable. Denote~\eqref{eq:snis} with map
$T_{\ell,g_D}=\Id+\varepsilon_\ell g_D$ by $\hat\Delta_{T_{\ell,g_D}}$.
To retain the weights of the first fit and recover the leading
influence of the second, define the hybrid estimator
$\hat\Delta_{\rm hyb}$ by
\begin{equation}\label{eq:hybrid}
 \hat\Delta_{\rm hyb}=\hat\Delta_{T_{\ell,g_D}}+
 \frac{\varepsilon_\ell}{N}\sum_{n=1}^N
 \A_{\ell-1}\bigl(\varphi^\circ(g_O-g_D)\bigr)(Y^n).
\end{equation}
Taking $g_D=0$ and $g_O=g$ gives identity weighting with a Stein
control, denoted by $\hat\Delta_{\rm CV}$.

\begin{theorem}[Transport and Stein controls, {\hyperref[proof:cv_equiv]{proof in Appendix~A}}]\label{thm:cv_equiv}
Assume \cref{thm:est_var}\hyperref[part:snis]{(ii)} for each field
used below, including zero, and suppose the product fields
$\pi_{\ell-1}g$ and $\pi_{\ell-1}\varphi^\circ g$ belong to
$W^{1,1}(\R^d;\R^d)$. For long-run variances assume reversibility
and a uniformly positive absolute spectral gap.
\begin{enumerate}[label=(\roman*),leftmargin=1.8em,itemsep=3pt,topsep=3pt]
\item The leading influence coefficient satisfies
\begin{equation}\label{eq:cv_equiv}
 H_{\varphi,g}
 =H_{\varphi,0}+\A_{\ell-1}(\varphi^\circ g)
 =\A_{\ell-1}(\varphi^\circ g)-(\psi_\ell^\circ\varphi^\circ)^\circ .
\end{equation}
Thus $\hat\Delta_{\rm CV}$ has the same first-order influence as
transport by $g$, and~\eqref{eq:hybrid} has coefficient $H_{\varphi,g_O}$.
\item The additive control preserves the weights of its underlying
map. For the hybrid, the weight variance is therefore
$\varepsilon_\ell^2\|a_{g_D}\|_{L^2(\pi_{\ell-1})}^2+O(\varepsilon_\ell^3)$.
It is smaller than for identity weighting at sufficiently small steps
if $\eta_\ell^2-\|a_{g_D}\|_{L^2(\pi_{\ell-1})}^2$ stays bounded
away from zero on the positive side under uniform moment bounds.
\item Under the uniform bounds of \cref{thm:est_var}\hyperref[part:snis]{(ii)},
if $\|H_{\varphi,g_\ell}\|_{L^2(\pi_{\ell-1})}=O(\varepsilon_\ell)$,
then the marginal and long-run variances of the SNIS influence
are $O(\varepsilon_\ell^4)$.
\end{enumerate}
\end{theorem}

In practice we freeze an estimate of the coarse mean from the
training sample when forming the control. This keeps the control
centered under the coarse law. To retain the second-order remainder
in the influence expansion, it suffices that the centering error be
$O(\varepsilon_\ell)$ and the Stein term be uniformly bounded in
$L^2(\pi_{\ell-1})$ (\hyperref[proof:cv_equiv]{Appendix~A}).

Equation~\eqref{eq:cv_equiv} also tells us what limits cancellation.
The product $\varphi^\circ g$ must vanish wherever the centered
observable does, for every locally bounded field. In one dimension
we can integrate the Stein equation and check this constraint
directly. For a standard normal coarse law and a suitable likelihood
increment, $g(x)=e^{-x^2}$ cancels the entire leading fluctuation
for the linear observable. For a shift of the same normal law and
the observable $x^2$, the squared residual has a strictly positive
infimum of about $2.95$ in the class of \cref{prop:rate_obstruction}.
This is why we seek the best attainable cancellation within a
chosen family. \Cref{tab:three_laws} summarizes the three criteria.

\begin{table}[H]
\centering\small
\setlength{\tabcolsep}{6pt}
\begin{tabular}{@{}llll@{}}
\toprule
Quantity & Leading term & Sufficient condition & Improved order\\
\midrule
$2\Lkl_\ell$ and $\chi^2$ & $\varepsilon_\ell^2\|a_g\|_{L^2(\pi_{\ell-1})}^2$ &
$\|a_g\|_{L^2(\pi_{\ell-1})}=O(\varepsilon_\ell)$ & $O(\varepsilon_\ell^4)$\\
IMH variance & $\varepsilon_\ell J_\varphi(a_g)$ &
$\|a_g\|_{L^2(\pi_{\ell-1})}=O(\varepsilon_\ell)$ & $O(\varepsilon_\ell^2)$\\
SNIS variance & $\varepsilon_\ell^2\Sigma_{P_{\ell-1}}(H_{\varphi,g})$ &
$\|H_{\varphi,g}\|_{L^2(\pi_{\ell-1})}=O(\varepsilon_\ell)$ & $O(\varepsilon_\ell^4)$\\
\bottomrule
\end{tabular}
\caption{Three consequences of a residual map. Each row assumes the corresponding uniform bounds
in \cref{thm:expansion,thm:est_var,thm:cv_equiv}, including a uniform
absolute gap for SNIS. For the first row we use \hyperref[ass:A3b]{\textbf{(A3b)}} with
uniform third moments of $S_g$. The improved Pearson bound follows from
$\chi^2\leq\E_{\pi_{\ell-1}}[(e^R-1)^2]\leq e^{2b_+}\E_{\pi_{\ell-1}}[R^2]$.}
\label{tab:three_laws}
\end{table}
\section{Closed-form learning and cross-level reuse}\label{sec:regression}

We now turn the leading variance in \cref{thm:est_var} into the
fitting rule required by \cref{alg:multi}.

\subsection{From correction variance to least squares}

Start with the identity map, for which $g=0$. Its leading influence in
\eqref{eq:snis_inf} is $-(\varphi^\circ\psi_\ell^\circ)^\circ$.
This is the fluctuation we want to cancel. Substituting the defect
from~\eqref{eq:defect} into the same equation gives
\[
 H_{\varphi,g}
 =\underbrace{\bigl(\nabla\varphi\cdot g+
       \varphi^\circ(\A_{\ell-1}g)^\circ\bigr)^\circ}_{\text{change produced by the field}}
  -\underbrace{(\varphi^\circ\psi_\ell^\circ)^\circ}_{\text{regression target}} .
\]
The first term is linear in $g$. Evaluating it on each basis field
gives the columns of a design matrix. We center each quantity using
its training average. Once we have the matrix and response, trying
different coefficients requires no further fine solves. For several
means we combine their losses, writing $\varphi^{[i]}$ for observable
$i$ among $m$.

\begin{proposition}[Penalized regression for the SNIS correction]\label[proposition]{prop:obs_aware}
Let $b_1,\ldots,b_{n_b}$ be continuously differentiable fields on
$\R^d$ and let $\mathcal G$ be their span. For a coefficient vector
$\vartheta\in\R^{n_b}$, write $g_\vartheta=\sum_{j=1}^{n_b}\vartheta_j b_j$.
Assign a weight $\varpi_i>0$ to each observable $\varphi^{[i]}$.
For brevity write $f_i=(\varphi^{[i]})^\circ$. Define the feature
row $M_i$ and scalar response $y_i$ by
\begin{equation}\label{eq:features}
  M_{i,j}=\bigl(\nabla\varphi^{[i]}\cdot b_j+
  f_i(\A_{\ell-1}b_j)^\circ\bigr)^\circ,\qquad
  y_i=(f_i\psi_\ell^\circ)^\circ .
\end{equation}
Then $H_{\varphi^{[i]},g_\vartheta}=M_i\vartheta-y_i$.
Let $\alpha\ge0$ penalize the squared Stein defect and
$\lambda>0$ penalize the squared coefficient norm. Suppose that
the features and responses are square integrable and their long-run
covariances are finite. The problem
\begin{equation}\label{eq:obs_aware}
  \min_{\vartheta\in\R^{n_b}}\;
  \sum_{i=1}^m\varpi_i\,\Sigma_{P_{\ell-1}}(M_i\vartheta-y_i)
  +\alpha\|a_{g_\vartheta}\|_{L^2(\pi_{\ell-1})}^2
  +\lambda\|\vartheta\|_2^2
\end{equation}
is strictly convex and requires one $n_b\times n_b$ linear solve.
The same conclusion holds when, for $0\le\beta\le1$, we combine
the sample covariance of $(M_i,y_i)$ and a positive semidefinite
Bartlett estimate with weights $1-\beta$ and $\beta$, respectively.
\end{proposition}

\begin{proof}
Write $F$ for the feature row in the distribution fit, with entries
$F_j=(\A_{\ell-1}b_j)^\circ$. Denote the joint long-run covariance
of $(M_i,y_i)$ by $\Gamma_i$ and the marginal covariance of
$(F,\psi_\ell^\circ)$ by $G$. We use the subscripts $MM$ and $FF$
for feature covariance blocks and $My$ and $F\psi$ for the respective
cross-covariance columns. The two losses in~\eqref{eq:obs_aware} are
quadratic forms in $(\vartheta,-1)$. Their matrices are positive
semidefinite, also for the stated covariance mixture. The Hessian
is thus bounded below by $2\lambda I_{n_b}$. Differentiating gives
the unique minimizer $\vartheta_*$,
\begin{equation}\label{eq:solve}
 \vartheta_*=\Bigl(\sum_{i=1}^m\varpi_i\Gamma_{i,MM}+\alpha G_{FF}+\lambda I_{n_b}\Bigr)^{-1}
 \Bigl(\sum_{i=1}^m\varpi_i\Gamma_{i,My}+\alpha G_{F\psi}\Bigr).
\end{equation}
As $\alpha\to\infty$, comparison with any Stein least-squares minimizer
bounds the remaining objective and forces the excess Stein loss to zero.
Coercivity and strict convexity select the unique minimizer of the
remaining objective among those fits.
\end{proof}

In~\eqref{eq:obs_aware}, $\lambda$ penalizes large coefficients, while
$\alpha$ controls how much weight variation we tolerate in pursuit of
lower correction variance. With $\alpha=0$ the fit targets the chosen
observables alone, subject to ridge regularization. As $\alpha$ grows,
the fit approaches a least-squares solution for the Stein defect.
If several fields minimize that defect, the variance and ridge terms
select among them.

For the hybrid, we use this limiting distribution fit as the common
map and solve~\eqref{eq:obs_aware} separately for each observable
to obtain its control in \cref{thm:cv_equiv}. We assess the common
map on held-out draws using $1-\rho_\ell(\hat g)^2$, where $\hat g$
is the fitted field. This empirical version of the projection score
in \cref{sec:distribution} can be negative if the fit performs worse
than the identity. We suppress the level index on $\mathcal R^2$
in the experiments.

\subsection{Choosing a low-rank affine basis}
The remaining choice is the basis. A general affine field in
$d$ dimensions has $d+d^2$ coefficients. Fitting all of them would
make the linear solve expensive on the very levels where we hope
to save work. We therefore look for directions along which the
likelihood increment changes most rapidly.
For a rank $1\le k\le d$, we restrict an affine field to $k$ directions,
reducing the coefficient count from $d+d^2$ to $n_b=k+k^2$.
Let $V_{\rm tr}^1,\ldots,V_{\rm tr}^{N_{\rm tr}}$ be the $N_{\rm tr}$ training states. Write $\bar v$ for their empirical
mean and $W$ for the symmetric positive definite square root of their
empirical covariance, regularized if necessary. For the scaled
increment~\eqref{eq:psi}, form the empirical second moment
$\widehat\Sigma_{\nabla\psi}$ of its gradients in whitened coordinates,
\[
  \widehat\Sigma_{\nabla\psi}=
  \frac{1}{N_{\mathrm{tr}}}\sum_{i=1}^{N_{\mathrm{tr}}}
  W\nabla\psi_\ell(V_{\rm tr}^i)\nabla\psi_\ell(V_{\rm tr}^i)^\top W .
\]
Let $\mathbf V_k$ have as columns $k$ orthonormal eigenvectors corresponding
to the largest eigenvalues. For observable-aware fits we can augment
this basis with directions $W\nabla\varphi^{[i]}$.
Denote the projected coordinates by $z(v)$, the translation by
$b_{\rm aff}\in\R^k$ and the linear coefficient by $B\in\R^{k\times k}$.
The entries of $b_{\rm aff}$ and $B$ form $\vartheta$ in~\eqref{eq:obs_aware}.
Thus
\begin{equation}\label{eq:affine}
 z(v)=\mathbf V_k^\top W^{-1}(v-\bar v),\qquad
 g(v)=W\mathbf V_k\bigl(b_{\rm aff}+Bz(v)\bigr).
\end{equation}
Sylvester's identity gives $\det\nabla T_\ell=\det(I_k+\varepsilon_\ell B)$.
A positive determinant ensures invertibility here. The perturbative
bounds additionally require the tail conditions and
$\varepsilon_\ell\|W\mathbf V_kB\mathbf V_k^\top W^{-1}\|_{\rm op}\leq 1/2$
in \hyperref[ass:A1]{\textbf{(A1)}}.

\subsection{Reusing a fitted field on finer grids}\label{sec:reuse}

The gradients used to choose the basis require the fine model at
every training draw. Repeating this calculation on the finest grid
can cost more than all the subsequent sampling. Equation~\eqref{eq:map}
suggests a way to avoid it. If refinement changes mainly the size of
the likelihood increment, we can keep the directions and coefficients
and update only the step size.

To see when a single field can remain accurate across levels, suppose
all levels have the same prior.
Let $\Phi$ and $\psi$ denote the limiting negative log-likelihood and
scaled increment, $\pi$ the limiting posterior and $\A$ its Stein
operator. If a field $g_*$ solves $\A g_*=\psi-\E_\pi\psi$, then
subtracting this equation from~\eqref{eq:defect} gives
\[
 a_{g_*}=(\psi-\psi_\ell-\nabla(\Phi_{\ell-1}-\Phi)\cdot g_*)^\circ.
\]
Both terms can decrease with refinement even though the field is
fixed. If they are $O(\varepsilon_\ell)$ in the norm required by
\cref{cor:regimes}(ii), the same field gives fourth-order reverse KL.
A fitted field may also have approximation error, so we measure how
much variance reduction survives transfer.

Let $j$ be a fitted level in common coordinates. Freeze $(\bar v,W,\mathbf V_k,b_{\rm aff},B)$ at that level.
For $\ell>j$, we keep the field and change its scale. For example,
with second-order discretization error, each grid doubling divides the
displacement by four. In general, we evaluate
\[
 T_\ell(v)=v+(\varepsilon_\ell/\varepsilon_j)\bigl(T_j(v)-v\bigr).
\]
Only the field is shared. We sample the new coarse posterior, recompute
the determinant at $\varepsilon_\ell$ and evaluate the new fine potential.
This removes the need for fine gradients on the transferred levels.
The weights still correct for the actual proposal. Whether the frozen
field retains its variance reduction is an empirical question that
we test in \cref{sec:darcy_exp}.

For nested spaces we leave new coordinates unchanged
(\cref{app:transfer}).
\Cref{alg:online} supplies the field required by \cref{alg:multi}.
The tuning grid lists candidate penalties for a fresh fit. On a
transfer level the routine skips the training chain segment entirely.

\begin{algorithm}[H]
\caption{Fitting or reusing the residual field in \cref{alg:multi}}\label{alg:online}
\begin{algorithmic}[1]
\small
\STATE \textbf{Input} coarse chain, scale $\varepsilon_\ell$, rank $k$, training size $N_{\rm tr}$, objective, tuning grid and an optional frozen affine field.
\IF{no frozen field is supplied}
  \STATE Lift $N_{\rm tr}$ training draws by~\eqref{eq:lift}. Evaluate $\psi_\ell$, the coarse score and the gradients needed for the basis and objective.
  \STATE Construct the affine basis in~\eqref{eq:affine} from the training draws.
  \IF{fitting for the observable}
    \STATE Assemble~\eqref{eq:features} and solve~\eqref{eq:obs_aware} using~\eqref{eq:solve}.
  \ELSE
    \STATE Regress $\psi_\ell^\circ$ on the centered Stein features of the basis (\cref{cor:stein_ls}).
  \ENDIF
  \STATE Select penalties on held-out training draws and refit on the full training sample.
\ELSE
  \STATE Load $(\bar v,W,\mathbf V_k,b_{\rm aff},B)$ and extend the field by zero on any new coordinates.
\ENDIF
\STATE Check $\det(I_k+\varepsilon_\ell B)>0$ at the current scale and apply any problem-specific weight check (\hyperref[sec:guard]{GP example}).
\STATE \textbf{Return} the frozen field and the current log determinant, or the zero field and zero log determinant if the checks fail.
\end{algorithmic}
\end{algorithm}

\section{Experiments}\label{sec:exp}

We test whether a field chosen for one correction improves the full
estimate once we charge for learning it. The distinction matters
because the base chain in \cref{alg:multi} is unaffected by transport.
We first check the variance predictions and count the fine solves
needed to learn a field. We then compare transport with additive
controls on the same draws. Finally, we measure root mean squared
error (RMSE) at fixed elapsed times and measure the time saved by reuse. Each timed job pays for startup,
model construction, tuning, burn-in, training, sampling and aggregation.
We score against independent references. For variance and RMSE comparisons, brackets give paired
$95\%$ bootstrap intervals, with reference uncertainty included in
the RMSE comparisons (\cref{app:exp_supp}). Except in
\cref{tab:osc_reuse}, we report RMSE as a percentage of a fixed
pilot standard deviation (SD).

We ran all experiments on a Mac Studio with an Apple M5 Max and
128\,GB of unified memory. Code, results and verification scripts are available at
\par\noindent\url{https://anonymous.4open.science/r/residual-transport-reproducibility-DD24/}.

\subsection{Models and quantities of interest}

In both inverse problems we infer the log permeability $u$ from
noisy pressure observations. We first use a two-parameter elliptic
problem where quadrature lets us check the predicted rates directly.
For the sampling experiments we use 64 coefficients and 15 sensors
in one dimension and 256 coefficients and 49 sensors for Darcy flow
in two dimensions. We double the number of cells in each direction
at each refinement, from 32 to 512 in one dimension and from
$16^2$ to $256^2$ in two. Both discretizations are second order.

We estimate the field at a point $x_*$, taking $x_*=0.3$ in one
dimension and $x_*=(0.3,0.6)$ in two. Write $U=u(x_*)$, let
$\mu_0$ and $\mathrm{sd}_0$ be its coarse mean and standard deviation,
and set $\sigma(t)=(1+e^{-t})^{-1}$. Alongside the point value
$\varphi_{\rm pt}=U$ and squared deviation
$\varphi_{\rm var}=(U-\mu_0)^2$, we consider a smooth exceedance
indicator and an oscillatory response,
\[
 \varphi_{\rm exc}=\sigma\bigl(6((U-\mu_0)/\mathrm{sd}_0-1)\bigr),
 \qquad
 \varphi_{\rm osc}=\sin(6U/\mathrm{sd}_0).
\]
The latter changes rapidly over the range of likely field values,
making the choice of displacement particularly important.

For GP classification we keep the 32 latent coefficients and 400
observations fixed. Refinement increases the number of inducing
points through $32,44,60,80,108$. At $x_*=(0.55,-0.45)$ let $p_*$
be the class probability obtained by applying $\sigma$ to the
latent logit. We estimate its binary entropy $\varphi_{\rm ent}$
and the smoothed decision risk $\varphi_{\rm fail}=\sigma(6(0.5-p_*))$.
This hierarchy tests whether the regression remains useful when the
size of the likelihood change must itself be estimated from draws
(\cref{sec:exp_setup}).

\subsection{When does moving the draw help?}

We start with the shift from $\mathcal N(0,1)$ to
$\mathcal N(\varepsilon_\ell,1)$ and the observable
$\varphi_\zeta(x)=\sin(\zeta x)$ from
\cref{sec:variance}. For a rapidly oscillating observable, exact
transport should produce \emph{more} variation than leaving the
draw in place. At $\ell=1$, $\varepsilon_1=0.05$ and $\zeta=8$,
the estimated $\V_{\pi_0}[\infl]/\varepsilon_1^2$ is $31.45$ for
exact transport and $0.51$ for identity weighting, close to the
Gaussian integrals $31.576$ and $0.501$. We need not choose either
extreme. Fitting a field in the span of $1,x,\cos(\zeta x)$ and
$\sin(\zeta x)$ improves on both at all four frequencies
$\zeta\in\{1,2,4,8\}$. At $\zeta=1$ the fitted field reduces the
variance by a factor of $26$ relative to exact transport.

\begin{figure}[!ht]
  \centering
  \includegraphics[width=1.00\textwidth]{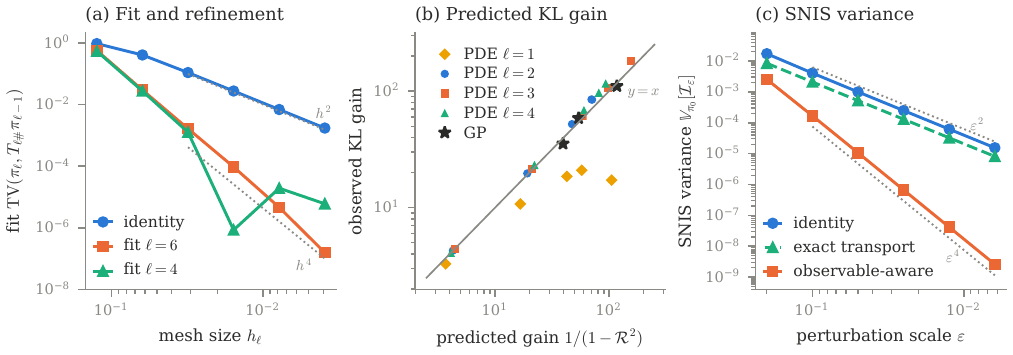}
  \caption{Three predictions under refinement. (a) A cubic field fitted
    on level 6 sustains faster decay of total variation over the observed
    grids. The level-4 fit eventually recovers the slope of identity.
    (b) The projection predicts the reverse-KL gain across ranks for
    the elliptic problem and GP classification. (c) For the linear
    observable in \cref{prop:rate_obstruction}(ii), canceling the leading
    influence gives fourth-order variance decay. Exact quantile transport
    and identity weighting both give second order.}
  \label{fig:main}
\end{figure}

Does the improvement persist as we refine the grid? On the
two-parameter elliptic problem, a cubic field fitted at level 6 gives
empirical total variation decay orders of $4.1$--$4.9$, compared
with $2.0$ for the identity. The level-4 fit eventually returns to
order two, although it still improves the constant by a factor of
about $300$ (\cref{fig:main}a).

For SNIS we can test the predicted change in variance order directly.
In the example of \cref{prop:rate_obstruction}(ii), write $\varepsilon$
for the step size and $\infl_\varepsilon$ for the resulting influence
function under the standard normal law $\pi_0$. The field
$g(x)=e^{-x^2}$ cancels the entire first-order fluctuation.
Over $\varepsilon\in[0.00625,0.2]$, the fitted log-log slope of
the influence variance is $3.998$, compared with $2.003$ for
identity weighting and $2.000$ for exact quantile transport
(\cref{fig:main}c). At the smallest step this amounts to a
$3120$-fold reduction relative to exact transport. In contrast,
for the quadratic observable in \cref{prop:rate_obstruction}(iii),
increasing the polynomial degree from 1 to 15 leaves the leading
variance above $3.29$, consistent with the lower bound $2.9523$
and an identity value of $10$.

\subsection{How much does it cost to learn the field?}

The practical attraction of the regression is that every candidate
uses the same fine evaluations. We compare it with direct reverse-KL
optimization in the same affine family, so that the difference in
cost reflects how we fit the coefficients. We use the limited-memory
Broyden--Fletcher--Goldfarb--Shanno algorithm (L-BFGS) with and without the Stein control variate (CV)
and compare both with Stein least squares (LS). We measure the
KL gain by dividing the reverse KL at identity by its fitted value.

\begin{table}[!htb]
\centering
\small
\setlength{\tabcolsep}{7pt}
\begin{tabular}{@{}lccc@{}}
\toprule
\multicolumn{4}{@{}l}{\emph{(a) $d=64$ PDE reverse-KL fit ($k=16$, $N_{\mathrm{tr}}=4000$; fine solves in brackets)}} \\
Method & $\ell=1$ & $\ell=2$ & $\ell=3$ \\
\midrule
Identity ($T_\ell = \Id$) & $6.65{\times}10^{-2}$ $[0]$ & $4.66{\times}10^{-4}$ $[0]$ & $2.42{\times}10^{-5}$ $[0]$ \\
L-BFGS (no CV) & $1.91{\times}10^{-2}$ $[148\text{k}]$ & $4.66{\times}10^{-4}$ $[128\text{k}]$ & $2.42{\times}10^{-5}$ $[36\text{k}]$ \\
L-BFGS (+ Stein CV) & $\mathbf{2.12{\times}10^{-3}}$ $[364\text{k}]$ & $1.23{\times}10^{-5}$ $[344\text{k}]$ & $5.58{\times}10^{-7}$ $[484\text{k}]$ \\
Stein LS (closed-form) & $3.59{\times}10^{-3}$ $[4\text{k}]$ & $\mathbf{8.63{\times}10^{-6}}$ $[4\text{k}]$ & $\mathbf{3.94{\times}10^{-7}}$ $[4\text{k}]$ \\
Stein LS + L-BFGS polish & $\mathbf{2.12{\times}10^{-3}}$ $[188\text{k}]$ & $1.23{\times}10^{-5}$ $[188\text{k}]$ & $5.58{\times}10^{-7}$ $[364\text{k}]$ \\
\midrule
\multicolumn{4}{@{}l}{\emph{(b) Non-Gaussian PDE \& GP KL gain: observed [predicted $1/(1-\mathcal R^2)$]}} \\
Problem (rank $k$) & $\ell=2$ & $\ell=3$ & $\ell=4$ \\
\midrule
PDE skewed ($k=16$) & $11.1\;[11.2]$ & $10.5\;[10.5]$ & $12.2\;[12.1]$ \\
PDE bimodal ($k=32$) & $21.6\;[23.3]$ & $22.4\;[21.9]$ & $25.6\;[24.0]$ \\
GP classification ($d=32, k=16$) & $35.4\;[39.4]$ & $110.2\;[116.8]$ & $58.5\;[54.0]$ \\
\bottomrule
\end{tabular}
\caption{Fitting a distribution map. (a) On the second and third
elliptic corrections, L-BFGS with the control requires $86$ and $121$
times as many fine solves as least squares. (b) The projection
predicts the KL gains to within about $10\%$.}
\label{tab:d64_diag}
\end{table}

On the 64-dimensional elliptic problem, the choice of solver
depends on how far apart the posteriors are. At the coarsest
correction, direct L-BFGS optimization with the Stein control achieves
a lower reverse KL than the linear approximation. On the next two
corrections, least squares achieves a lower KL with only 4,000 fine
solves per level, compared with 344,000 and 484,000 for L-BFGS
with the control (\cref{tab:d64_diag}a). Without the control,
L-BFGS stays close to the identity on both levels.

Increasing the flexibility of the map did not close this gap.
For a two-layer width-256 residual network (ResNet) trained with Adam, the Stein
control lowers reverse KL from $(1.89,4.91,0.665)$ to
$(5.20\times10^{-3},3.92\times10^{-5},1.67\times10^{-4})$
on the same three pairs. The affine regression gives smaller
values on all three. The fine-solve counts above compare only
the two affine solvers.

Can we anticipate these gains before evaluating the fitted map?
The choice of basis matters. At Darcy level 2,
directions learned from gradients of the likelihood increment
give a $36.6$-fold KL gain, compared with $9.8$ for prior modes
and $0.9$ for coarse principal components. On the 64-dimensional
elliptic problem the gains at levels 2--4 range from $54$ to $70$
at rank 16 and from $85$ to $181$ at rank 64. The projection
prediction $1/(1-\mathcal R^2)$ tracks the GP and non-Gaussian
elliptic results to within about $10\%$ (\cref{fig:main}b and
\cref{tab:d64_diag}b). For GP with a smooth radial cutoff,
the ratios of observed to predicted IMH variance are
$1.015$, $1.003$ and $1.000$ on levels 2--4. These checks establish
how well we can predict distribution fit and rejection costs. The
SNIS calculation requires a separate test of the observable itself.

\subsection{What does the learning objective change?}\label{sec:validation}
\phantomsection\label{study:B}
The largest gain from changing the objective occurs on the finest
elliptic grid, for the oscillatory observable. On this correction,
fitting the field to the observable reduces variance by a factor of
$12.45$ $[11.54,13.37]$ relative to matching the distributions in
the same basis. For the coarsest Darcy point correction, changing the objective
in the same basis raises the gain only from $23.1$ to $25.3$. To
understand the difference we separate the effects of the basis,
the objective and the use of a transport map.

\Cref{tab:cv_sep} reports reductions in marginal influence variance
relative to identity SNIS. Read the first three columns from left to
right. We first fit the distributions using the gradient basis (Dist),
then replace its last direction by the whitened observable direction
(Aug). Keeping this augmented basis fixed, we finally change the
objective to~\eqref{eq:obs_aware} (Obs). The ratio of the Obs and
Aug gains isolates the effect of the objective. All ratios use the
means of the held-out variances over 30 independent fits, with common
draws from Hamiltonian Monte Carlo (HMC) within a repetition (\cref{app:paired}). They measure the
improvement per draw before accounting for serial dependence or
the time spent training.

To isolate the contribution of the map we give the same control
class to identity SNIS (Id + CV) and to Dist (Hybrid). For an
affine basis field $b_j$ and training mean $\bar\varphi_{\rm tr}$,
the matched controls (M) are
$\A_{\ell-1}((\varphi-\bar\varphi_{\rm tr})b_j)$, while the
unrestricted class (U) also includes $\A_{\ell-1}b_j$.

\begin{table}[!ht]
\centering\small
\renewcommand{\arraystretch}{1.08}
\setlength{\tabcolsep}{4.5pt}
\begin{tabular}{@{}llrrrrrrrc@{}}
\toprule
 & & \multicolumn{3}{c}{Transport} & \multicolumn{2}{c}{Id + CV} &
 \multicolumn{2}{c}{Hybrid} & Hybrid vs.\ Id + CV \\
\cmidrule(lr){3-5}\cmidrule(lr){6-7}\cmidrule(lr){8-9}
Model $\ell$ & $\varphi$ & Dist & Aug & Obs & M & U & M & U & M [95\% CI]\\
\midrule
\csname @@input\endcsname variance_rows.tex
\bottomrule
\end{tabular}
\caption{Marginal variance gains over 30 independent fits. The seven
method columns use identity SNIS as the baseline. The last column
divides matched identity-control variance by matched hybrid variance
using unrounded values. M and U denote matched and unrestricted controls.
Ranks are 16 for the PDE and GP and 32 for Darcy. GP level 1 uses the
independent confirmation series.}\label{tab:cv_sep}
\end{table}

\subsubsection*{What does transport add to a control variate?}

For the oscillatory elliptic example the answer depends on the
baseline. On the finest correction, Obs improves on Dist by a factor
of $11.04$ $[10.31,11.82]$, yet improves on identity SNIS with
matched controls by only $1.06$ $[1.05,1.07]$. This is precisely
where the first-order equivalence in \cref{thm:cv_equiv} matters.
A control evaluated at the original draw can already cancel much
of the fluctuation that moving the draw would remove. The coarse
Darcy point estimate shows the opposite pattern. Obs and Dist have
a variance ratio of $1.00$ $[0.97,1.03]$, yet Obs improves on matched
identity controls by a factor of $7.10$ $[6.18,8.21]$.

The final column of \cref{tab:cv_sep} compares the two estimators
with matched controls. The paired interval favors the hybrid in
11 of the 12 cases. The exception is the finest oscillatory elliptic
correction, where the controls alone already work well.

\phantomsection\label{sec:guard}\subsubsection*{A weight check for GP classification}
In GP classification an invertible map can still give weights with
infinite variance. The Gaussian prior lets us detect this problem
before running the estimator.
Let $v$ be a coarse draw in prior coordinates and $J$ the Jacobian
of the affine transport. Write $\sigma_{\min}(J)$ for its smallest
singular value. The logistic loss grows at most linearly, so the
second weight moment has an integrand proportional to
\begin{equation}\label{eq:guard}
 \exp\{-v^\top(2J^\top J-I_d)v/2+O(1+\|v\|_2)\}.
\end{equation}
A negative eigenvalue of $2J^\top J-I_d$ implies divergence on a cone.
Positive definiteness suffices for integrability. In the GP level-1
confirmation study we multiply the displacement by the first factor
in $1,0.95,0.95^2,\ldots$ giving $\sigma_{\min}(J)\geq0.75$,
then fit the hybrid controls. This leaves a margin above $1/\sqrt2$.
The argument relies on the Gaussian tails and the growth of the loss.

On the first GP correction the unconstrained matrix $2J^\top J-I_d$
had a negative eigenvalue in one of 30 Dist fits, six entropy Obs
fits and eight risk Obs fits. We fixed the safeguard before repeating
the experiment on 30 independent training and test sets.
\Cref{tab:cv_sep} reports only this confirmation series for GP level 1.
The matched hybrid improved on matched identity controls in every
repetition for both observables. Across fits the variance reductions
were $12.94$ $[11.61,14.47]$ for entropy and $11.37$ $[10.02,12.96]$
for decision risk.

\subsection{End-to-end error on the elliptic hierarchy}\label{sec:timing}
\phantomsection\label{study:A}
The finest oscillatory correction is where changing the objective
helped most. It is also only one term in the multilevel sum. To see
how much that term matters, we ask each method to return both the
point and oscillatory means on the 512-cell grid and measure the
error of the complete estimate at four elapsed times.

We score the estimates against independent Metropolis-corrected HMC
runs on the finest grid. They give means of $0.332251$ and $-0.000081$
with Monte Carlo standard errors $0.000051$ and $0.000327$, respectively.
Independent Metropolis-adjusted Langevin algorithm (MALA) estimates agree within $0.65$ combined standard errors
(\cref{app:reference}). Using a direct fine-grid reference matters here.
Incomplete equilibration of the base chain accounted for $96.2\%$ of
the discrepancy between a short multilevel run and the point reference.

\phantomsection\label{study:C}
Sharing a map changes the cost of returning two means. Dist fits once
per correction, Obs fits separately for each observable, and Hybrid
adds two matched controls to the shared Dist map. We charge every
job for the entire calculation from process launch through aggregation,
including tuning, burn-in, training and sample allocation. Only the
independent reference is excluded. Each of 32 blocks runs all six
methods in random order (\cref{app:paired}).

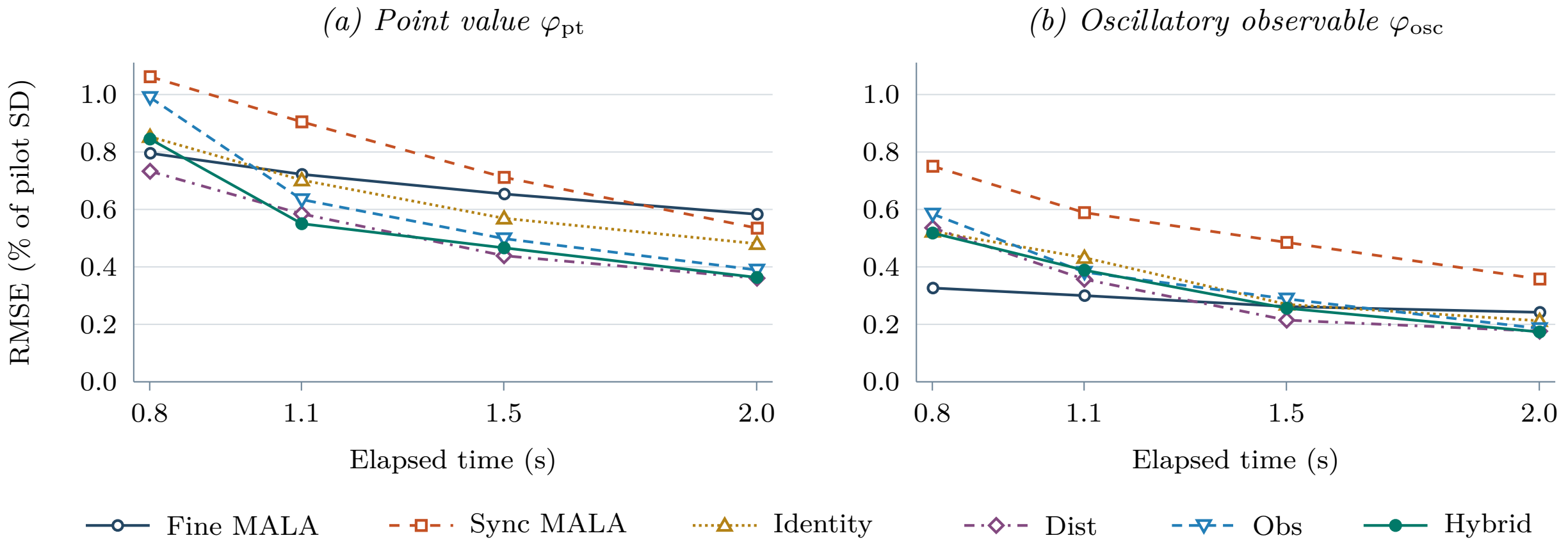
\begin{figure}[!ht]
\centering
\begingroup
\definecolor{ink}{HTML}{244663}
\definecolor{jade}{HTML}{007968}
\definecolor{rust}{HTML}{C45124}
\definecolor{sky}{HTML}{227EB7}
\definecolor{plum}{HTML}{834980}
\definecolor{gold}{HTML}{B38216}
\begin{tikzpicture}[x=.01\linewidth,y=.01\linewidth,font=\footnotesize,
every node/.style={inner sep=0pt},gridline/.style={draw=ink!18,thin},
axis/.style={draw=ink!65,thin},panel/.style={font=\small\itshape}]
\draw[ink,thick,solid] (5.0000,-9.0000) -- (9.0000,-9.0000);
\draw[thick,ink,fill=white] (7.0000,-9.0000) circle[radius=1.45pt];
\node[anchor=west] at (10.0000,-9.0000) {Fine MALA};
\draw[rust,thick,dashed] (24.0000,-9.0000) -- (28.0000,-9.0000);
\draw[thick,rust,fill=white] (26.0000,-9.0000) ++(-.32,-.32) rectangle ++(.64,.64);
\node[anchor=west] at (29.0000,-9.0000) {Sync MALA};
\draw[gold,thick,densely dotted] (43.0000,-9.0000) -- (47.0000,-9.0000);
\draw[thick,gold,fill=white] (45.0000,-9.0000) ++(0,.42)--++(.42,-.73)--++(-.84,0)--cycle;
\node[anchor=west] at (48.0000,-9.0000) {Identity};
\draw[plum,thick,dash dot] (60.0000,-9.0000) -- (64.0000,-9.0000);
\draw[thick,plum,fill=white] (62.0000,-9.0000) ++(0,.44)--++(.44,-.44)--++(-.44,-.44)--++(-.44,.44)--cycle;
\node[anchor=west] at (65.0000,-9.0000) {Dist};
\draw[sky,thick,shorten >=0pt,densely dashed] (73.0000,-9.0000) -- (77.0000,-9.0000);
\draw[thick,sky,fill=white] (75.0000,-9.0000) ++(0,-.42)--++(.42,.73)--++(-.84,0)--cycle;
\node[anchor=west] at (78.0000,-9.0000) {Obs};
\draw[jade,thick,solid] (85.0000,-9.0000) -- (89.0000,-9.0000);
\draw[thick,jade,fill=jade] (87.0000,-9.0000) circle[radius=1.5pt];
\node[anchor=west] at (90.0000,-9.0000) {Hybrid};
\node[rotate=90] at (1.0000,10.0000) {RMSE (\% of pilot SD)};
\node[panel] at (28.0000,22.5000) {(a) Point value $\varphi_{\rm pt}$};
\draw[gridline] (8.0000,0.0000) -- (48.0000,0.0000);
\node[anchor=east] at (7.0000,0.0000) {0.0};
\draw[gridline] (8.0000,3.6000) -- (48.0000,3.6000);
\node[anchor=east] at (7.0000,3.6000) {0.2};
\draw[gridline] (8.0000,7.2000) -- (48.0000,7.2000);
\node[anchor=east] at (7.0000,7.2000) {0.4};
\draw[gridline] (8.0000,10.8000) -- (48.0000,10.8000);
\node[anchor=east] at (7.0000,10.8000) {0.6};
\draw[gridline] (8.0000,14.4000) -- (48.0000,14.4000);
\node[anchor=east] at (7.0000,14.4000) {0.8};
\draw[gridline] (8.0000,18.0000) -- (48.0000,18.0000);
\node[anchor=east] at (7.0000,18.0000) {1.0};
\draw[axis] (8.0000,0.0000) -- (8.0000,20.0000);
\draw[axis] (8.0000,0.0000) -- (48.0000,0.0000);
\draw[axis] (9.0000,0.0000) -- (9.0000,-0.5500);
\node[] at (9.0000,-1.9500) {0.8};
\draw[axis] (18.5000,0.0000) -- (18.5000,-0.5500);
\node[] at (18.5000,-1.9500) {1.1};
\draw[axis] (31.1667,0.0000) -- (31.1667,-0.5500);
\node[] at (31.1667,-1.9500) {1.5};
\draw[axis] (47.0000,0.0000) -- (47.0000,-0.5500);
\node[] at (47.0000,-1.9500) {2.0};
\node[] at (28.0000,-5.0000) {Elapsed time (s)};
\draw[thick,ink,solid] (9.0412,14.3200) -- (18.5380,12.9991) -- (31.2099,11.7651) -- (47.0436,10.4972);
\draw[thick,ink,fill=white] (9.0412,14.3200) circle[radius=1.45pt];
\draw[thick,ink,fill=white] (18.5380,12.9991) circle[radius=1.45pt];
\draw[thick,ink,fill=white] (31.2099,11.7651) circle[radius=1.45pt];
\draw[thick,ink,fill=white] (47.0436,10.4972) circle[radius=1.45pt];
\draw[thick,rust,dashed] (9.0326,19.1155) -- (18.5258,16.2872) -- (31.1963,12.8089) -- (47.0376,9.6271);
\draw[thick,rust,fill=white] (9.0326,19.1155) ++(-.32,-.32) rectangle ++(.64,.64);
\draw[thick,rust,fill=white] (18.5258,16.2872) ++(-.32,-.32) rectangle ++(.64,.64);
\draw[thick,rust,fill=white] (31.1963,12.8089) ++(-.32,-.32) rectangle ++(.64,.64);
\draw[thick,rust,fill=white] (47.0376,9.6271) ++(-.32,-.32) rectangle ++(.64,.64);
\draw[thick,gold,densely dotted] (9.0202,15.3581) -- (18.5211,12.6380) -- (31.1877,10.2454) -- (47.0232,8.6518);
\draw[thick,gold,fill=white] (9.0202,15.3581) ++(0,.42)--++(.42,-.73)--++(-.84,0)--cycle;
\draw[thick,gold,fill=white] (18.5211,12.6380) ++(0,.42)--++(.42,-.73)--++(-.84,0)--cycle;
\draw[thick,gold,fill=white] (31.1877,10.2454) ++(0,.42)--++(.42,-.73)--++(-.84,0)--cycle;
\draw[thick,gold,fill=white] (47.0232,8.6518) ++(0,.42)--++(.42,-.73)--++(-.84,0)--cycle;
\draw[thick,plum,dash dot] (9.0223,13.1910) -- (18.5172,10.5216) -- (31.1851,7.8987) -- (47.0220,6.4909);
\draw[thick,plum,fill=white] (9.0223,13.1910) ++(0,.44)--++(.44,-.44)--++(-.44,-.44)--++(-.44,.44)--cycle;
\draw[thick,plum,fill=white] (18.5172,10.5216) ++(0,.44)--++(.44,-.44)--++(-.44,-.44)--++(-.44,.44)--cycle;
\draw[thick,plum,fill=white] (31.1851,7.8987) ++(0,.44)--++(.44,-.44)--++(-.44,-.44)--++(-.44,.44)--cycle;
\draw[thick,plum,fill=white] (47.0220,6.4909) ++(0,.44)--++(.44,-.44)--++(-.44,-.44)--++(-.44,.44)--cycle;
\draw[thick,sky,shorten >=0pt,densely dashed] (9.0203,17.8195) -- (18.5252,11.4172) -- (31.1884,8.9690) -- (47.0213,7.0077);
\draw[thick,sky,fill=white] (9.0203,17.8195) ++(0,-.42)--++(.42,.73)--++(-.84,0)--cycle;
\draw[thick,sky,fill=white] (18.5252,11.4172) ++(0,-.42)--++(.42,.73)--++(-.84,0)--cycle;
\draw[thick,sky,fill=white] (31.1884,8.9690) ++(0,-.42)--++(.42,.73)--++(-.84,0)--cycle;
\draw[thick,sky,fill=white] (47.0213,7.0077) ++(0,-.42)--++(.42,.73)--++(-.84,0)--cycle;
\draw[thick,jade,solid] (9.0196,15.2122) -- (18.5213,9.9057) -- (31.1905,8.3926) -- (47.0229,6.5394);
\draw[thick,jade,fill=jade] (9.0196,15.2122) circle[radius=1.5pt];
\draw[thick,jade,fill=jade] (18.5213,9.9057) circle[radius=1.5pt];
\draw[thick,jade,fill=jade] (31.1905,8.3926) circle[radius=1.5pt];
\draw[thick,jade,fill=jade] (47.0229,6.5394) circle[radius=1.5pt];
\node[panel] at (77.0000,22.5000) {(b) Oscillatory observable $\varphi_{\rm osc}$};
\draw[gridline] (57.0000,0.0000) -- (97.0000,0.0000);
\node[anchor=east] at (56.0000,0.0000) {0.0};
\draw[gridline] (57.0000,3.6000) -- (97.0000,3.6000);
\node[anchor=east] at (56.0000,3.6000) {0.2};
\draw[gridline] (57.0000,7.2000) -- (97.0000,7.2000);
\node[anchor=east] at (56.0000,7.2000) {0.4};
\draw[gridline] (57.0000,10.8000) -- (97.0000,10.8000);
\node[anchor=east] at (56.0000,10.8000) {0.6};
\draw[gridline] (57.0000,14.4000) -- (97.0000,14.4000);
\node[anchor=east] at (56.0000,14.4000) {0.8};
\draw[gridline] (57.0000,18.0000) -- (97.0000,18.0000);
\node[anchor=east] at (56.0000,18.0000) {1.0};
\draw[axis] (57.0000,0.0000) -- (57.0000,20.0000);
\draw[axis] (57.0000,0.0000) -- (97.0000,0.0000);
\draw[axis] (58.0000,0.0000) -- (58.0000,-0.5500);
\node[] at (58.0000,-1.9500) {0.8};
\draw[axis] (67.5000,0.0000) -- (67.5000,-0.5500);
\node[] at (67.5000,-1.9500) {1.1};
\draw[axis] (80.1667,0.0000) -- (80.1667,-0.5500);
\node[] at (80.1667,-1.9500) {1.5};
\draw[axis] (96.0000,0.0000) -- (96.0000,-0.5500);
\node[] at (96.0000,-1.9500) {2.0};
\node[] at (77.0000,-5.0000) {Elapsed time (s)};
\draw[thick,ink,solid] (58.0412,5.8750) -- (67.5380,5.3993) -- (80.2099,4.7145) -- (96.0436,4.3541);
\draw[thick,ink,fill=white] (58.0412,5.8750) circle[radius=1.45pt];
\draw[thick,ink,fill=white] (67.5380,5.3993) circle[radius=1.45pt];
\draw[thick,ink,fill=white] (80.2099,4.7145) circle[radius=1.45pt];
\draw[thick,ink,fill=white] (96.0436,4.3541) circle[radius=1.45pt];
\draw[thick,rust,dashed] (58.0326,13.5066) -- (67.5258,10.5994) -- (80.1963,8.7331) -- (96.0376,6.4383);
\draw[thick,rust,fill=white] (58.0326,13.5066) ++(-.32,-.32) rectangle ++(.64,.64);
\draw[thick,rust,fill=white] (67.5258,10.5994) ++(-.32,-.32) rectangle ++(.64,.64);
\draw[thick,rust,fill=white] (80.1963,8.7331) ++(-.32,-.32) rectangle ++(.64,.64);
\draw[thick,rust,fill=white] (96.0376,6.4383) ++(-.32,-.32) rectangle ++(.64,.64);
\draw[thick,gold,densely dotted] (58.0202,9.4224) -- (67.5211,7.7796) -- (80.1877,4.8505) -- (96.0232,3.8231);
\draw[thick,gold,fill=white] (58.0202,9.4224) ++(0,.42)--++(.42,-.73)--++(-.84,0)--cycle;
\draw[thick,gold,fill=white] (67.5211,7.7796) ++(0,.42)--++(.42,-.73)--++(-.84,0)--cycle;
\draw[thick,gold,fill=white] (80.1877,4.8505) ++(0,.42)--++(.42,-.73)--++(-.84,0)--cycle;
\draw[thick,gold,fill=white] (96.0232,3.8231) ++(0,.42)--++(.42,-.73)--++(-.84,0)--cycle;
\draw[thick,plum,dash dot] (58.0223,9.6506) -- (67.5172,6.4259) -- (80.1851,3.8643) -- (96.0220,3.1701);
\draw[thick,plum,fill=white] (58.0223,9.6506) ++(0,.44)--++(.44,-.44)--++(-.44,-.44)--++(-.44,.44)--cycle;
\draw[thick,plum,fill=white] (67.5172,6.4259) ++(0,.44)--++(.44,-.44)--++(-.44,-.44)--++(-.44,.44)--cycle;
\draw[thick,plum,fill=white] (80.1851,3.8643) ++(0,.44)--++(.44,-.44)--++(-.44,-.44)--++(-.44,.44)--cycle;
\draw[thick,plum,fill=white] (96.0220,3.1701) ++(0,.44)--++(.44,-.44)--++(-.44,-.44)--++(-.44,.44)--cycle;
\draw[thick,sky,shorten >=0pt,densely dashed] (58.0203,10.5138) -- (67.5252,6.8703) -- (80.1884,5.1946) -- (96.0213,3.3391);
\draw[thick,sky,fill=white] (58.0203,10.5138) ++(0,-.42)--++(.42,.73)--++(-.84,0)--cycle;
\draw[thick,sky,fill=white] (67.5252,6.8703) ++(0,-.42)--++(.42,.73)--++(-.84,0)--cycle;
\draw[thick,sky,fill=white] (80.1884,5.1946) ++(0,-.42)--++(.42,.73)--++(-.84,0)--cycle;
\draw[thick,sky,fill=white] (96.0213,3.3391) ++(0,-.42)--++(.42,.73)--++(-.84,0)--cycle;
\draw[thick,jade,solid] (58.0196,9.3206) -- (67.5213,6.9961) -- (80.1905,4.6089) -- (96.0229,3.1251);
\draw[thick,jade,fill=jade] (58.0196,9.3206) circle[radius=1.5pt];
\draw[thick,jade,fill=jade] (67.5213,6.9961) circle[radius=1.5pt];
\draw[thick,jade,fill=jade] (80.1905,4.6089) circle[radius=1.5pt];
\draw[thick,jade,fill=jade] (96.0229,3.1251) circle[radius=1.5pt];
\end{tikzpicture}\endgroup
\caption{Full RMSE against the independent finest-grid
reference at four checkpoints of each job. Fine MALA runs directly on
the 512-cell grid. Sync MALA uses common proposals and acceptance uniforms
on adjacent levels. The other methods use multilevel SNIS.}
\label{fig:pde_time}
\end{figure}

At the shortest deadline, the cost of getting started favors direct
sampling. Fine-grid MALA spends a median $0.188$ seconds on preparation
against $0.454$ for Hybrid and has the smallest oscillatory RMSE
at $0.8$ seconds ($0.326\%$). By two seconds Hybrid reaches
$0.363\%$ point and $0.174\%$ oscillatory RMSE, compared with
$0.535\%$ and $0.358\%$ for synchronous MALA. The corresponding
paired ratios of synchronous to hybrid RMSE are $1.47$ $[1.11,1.90]$
and $2.06$ $[1.36,3.01]$ (\cref{fig:pde_time}).

Most of this improvement is already present in the shared map.
At two seconds, moving from identity SNIS to Dist lowers point RMSE
from $0.481\%$ to $0.361\%$ and oscillatory RMSE from $0.212\%$
to $0.176\%$. Adding controls changes little at this budget.
The Dist-to-Hybrid RMSE ratios are $0.99$ $[0.90,1.09]$ and
$1.01$ $[0.83,1.30]$. The allocation explains why even a large gain
on one correction has limited effect here. The base chain alone
takes a median $88.2\%$ of the hybrid's production time, and every
field in \cref{alg:multi} acts on a correction above that base.

\subsection{Cross-level reuse on two-dimensional Darcy flow}\label{sec:darcy_exp}
\phantomsection\label{study:D}
On Darcy flow the most expensive part of the calculation is one we
can change. Fitting the map from the $128^2$ to the $256^2$ grid
alone takes $8.31$ seconds. If the field learned on the $32^2$ to
$64^2$ correction remains useful after rescaling, we can omit this
fit and the preceding one. We test that possibility by estimating
mean log permeability $\E_{\pi_4}[u(0.3,0.6)]$ on the $256^2$ grid.

We hold the production draws fixed so that a difference in time
measures the cost of fitting. Refit learns a rank-32 distribution
map on each of the four corrections, using 3,000 training states
per fit. Reuse learns the same first two maps and applies the second
field with one quarter and one sixteenth of its original displacement
on levels 3 and 4. Both strategies draw from the actual coarse
posterior at each level and recompute the weights there
(\cref{app:paired}). Identity dispenses with training entirely.
To distinguish savings on a single estimate from savings when fits
are shared, we record the cumulative time and RMSE as we average
the first $n_{\rm est}$ complete estimates in each block.

\begin{figure}[!ht]
\centering
\input{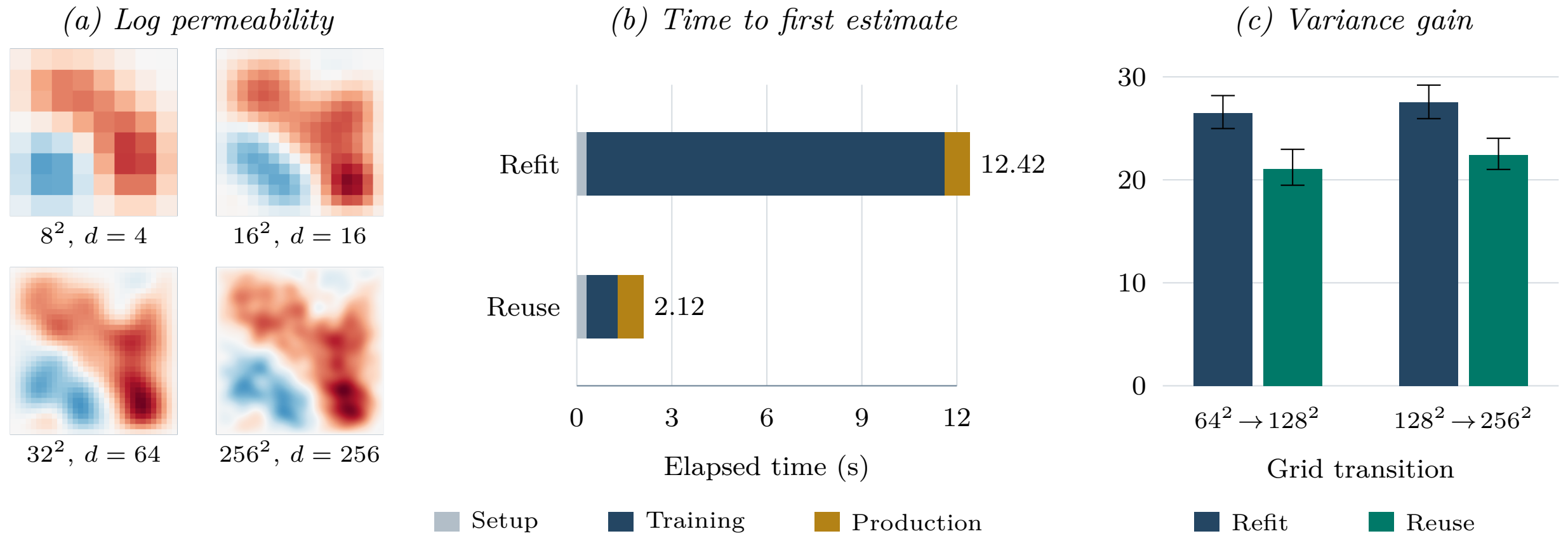}
\caption{Darcy flow. (a) One log-permeability draw at four grid sizes
and truncation dimensions, on a common color scale. This illustration
varies $d$ while the timed runs fix $d=256$. (b) Mean time to the first
estimate. Setup includes startup. (c) Marginal influence variance
of identity SNIS divided by that of each fitted method. Error bars show
paired 95\% intervals over 20 blocks.}\label{fig:darcy}
\end{figure}

\begin{table}[H]
\centering\small
\setlength{\tabcolsep}{3.8pt}
\renewcommand{\arraystretch}{1.12}
\begin{tabular}{@{}crrrcrrrc@{}}
\toprule
&\multicolumn{3}{c}{Total time (s)}& Speedup
 &\multicolumn{3}{c}{RMSE (\% SD)}& RMSE ratio\\
\cmidrule(lr){2-4}\cmidrule(lr){6-8}
$n_{\rm est}$ & Id & Refit & Reuse & Refit / Reuse & Id & Refit & Reuse & Reuse / Refit\\
\midrule
\csname @@input\endcsname darcy_rows.tex
\bottomrule
\end{tabular}
\caption{Each job pays for setup and training once.
Row $n_{\rm est}$ reports the cumulative time and error of averaging the first $n_{\rm est}$
estimates. Brackets give paired 95\% intervals across 20 blocks.
A speedup above one favors reuse. An RMSE ratio of one means equal error.}\label{tab:darcy}
\end{table}

\subsubsection*{The cost of refitting}

Reusing the field cuts mean training time from $11.31$ to $0.99$
seconds, a factor of $11.45$ $[11.35,11.54]$. Once we include startup
and sampling, the first estimate takes $2.12$ seconds instead of
$12.42$ (\cref{tab:darcy}). The saving stays close to ten seconds
per job because neither strategy trains again. Consequently the
speedup falls from $5.87$ for one estimate to $3.28$ for four,
even as the cost per estimate with reuse falls to $1.13$ seconds.

The two fields differ on the fine corrections but
give nearly the same error in the first complete estimate. Relative
to identity weighting, the transferred field reduces marginal
variance by factors of $21.08$ $[19.48,22.96]$ and $22.42$
$[21.01,24.04]$ on levels 3 and 4 (\cref{fig:darcy}). These are
$79.6\%$ and $81.4\%$ of the corresponding variance ratios for refitting.
Both corrections are small enough that the first full estimate has
a reuse-to-refit RMSE ratio of $0.999$ $[0.988,1.041]$. Pooling all
80 individual estimates per strategy and resampling whole blocks
gives $0.992$ $[0.986,1.001]$.

\subsubsection*{What if we spend the training time on more draws?}

Identity can finish more estimates in the same time. We therefore
compared the averages available at three and four seconds, choosing
these cutoffs after the runs. Only recorded complete estimates
counted, with at most four per job. Refit had finished none at
either cutoff. At three seconds Reuse averaged two estimates and
Identity three, giving a Reuse-to-Identity RMSE ratio of $0.838$
$[0.540,1.191]$.

At four seconds every block contained three Reuse estimates and
four Identity estimates. Their average completion times were $3.71$
and $3.53$ seconds, and their RMSEs were $1.097\%$ and $1.499\%$
of the pilot SD. The ratio of $0.732$ $[0.430,1.079]$ still leaves
uncertainty about which strategy is preferable at equal time.
The $5.87$-fold speedup answers the narrower question of how much
time reuse saves over refitting at fixed draw counts.

\subsection{Learning and reusing a field for an oscillatory mean}\label{sec:osc_reuse}
For the point mean we could save most of the fitting time by
rescaling a distribution map. The oscillatory mean poses a harder
test because even a small displacement can change the sign of the
observable. We therefore repeat the five-level Darcy calculation
with two changes. We train a field specifically for
$\varphi_{\mathrm{osc}}$, and we fix a four-second deadline before
running the comparison. We use the same chain lengths and grids as
in \cref{sec:darcy_exp}, with the base-grid point SD fixed at
$0.1266252$.

The primary comparison holds the rank-32 augmented basis fixed and
changes only the criterion, from the Stein defect (Aug) to the
variance in~\eqref{eq:obs_aware} (Obs). Dist keeps the original
gradient basis. To isolate the cost and benefit of an additional
control in the augmented basis, Hybrid here adds a matched control
to Aug. Each learned method trains on the first two corrections
and rescales the second field on the last two. Hybrid also rescales
the control coefficients and evaluates the current coarse score.

In each of 20 independent blocks the five methods run in random
order in fresh processes, sharing draws for common training and
production steps. Each job pays for startup, proposal construction, burn-in,
fitting, all gradient evaluations and aggregation. We average only
complete five-level estimates returned before the deadline.
Independent importance sampling gives a reference mean of $-0.000271$
with standard error $0.001180$ (\cref{app:osc_reference}). Separate
20-chain checks give a potential scale reduction factor $\widehat R<1.001$ for the observable on every
coarse grid.

\begin{table}[H]
\centering\small
\setlength{\tabcolsep}{5pt}
\begin{tabular}{@{}lrrrrc@{}}
\toprule
Method & Fit (s) & First (s) & Estimates & RMSE ($10^{-3}$) & RMSE / Id [95\% CI]\\
\midrule
\csname @@input\endcsname osc_rows.tex
\bottomrule
\end{tabular}
\caption{Oscillatory Darcy mean with a four-second budget.
The first three numeric columns give mean training time, mean elapsed
time to the first estimate and mean number of estimates completed.
RMSE is in absolute observable units. The final column compares
each method with identity SNIS using paired blocks.}
\label{tab:osc_reuse}
\end{table}

The advantage of fitting the observable survives transfer.
On the first complete estimate the ratios of Obs to Aug marginal
influence variance are $0.283$ and $0.261$ on the two levels where
we fit the field, then $0.257$ $[0.220,0.301]$ and $0.253$
$[0.221,0.291]$ on the two levels where we reuse it. Thus the
change of objective removes about three quarters of the variance
on both fine corrections without any fine-grid training.

Whether this translates into a more accurate estimate at four
seconds depends on the comparison (\cref{tab:osc_reuse}). Obs
finishes three estimates in 19 blocks and two in one block, while
Identity finishes five in every block. Despite this difference,
Obs has the smallest measured RMSE, with an Obs-to-Identity ratio
of $0.526$ $[0.389,0.781]$. The difference between learned maps
is less certain. The primary Obs-to-Aug ratio is $0.793$
$[0.653,1.006]$, and the Obs-to-Dist ratio is $0.903$ $[0.751,1.212]$.

The hybrid illustrates how a gain on one estimate can disappear
at a deadline. Its first complete estimate has lower RMSE than
Aug, with a ratio of $0.779$ $[0.609,0.985]$. Computing the controls
allows time for two estimates while Aug completes three. After
averaging the estimates available at four seconds, the ratio is
$1.048$ $[0.836,1.371]$.

\section{Conclusions}\label{sec:discussion}

We introduced a residual transport coupling for multilevel MCMC
that separates the learned field from the step size on each grid.
We learn a field from coarse posterior draws, rescale it as the
grid changes and correct the transported samples with the likelihood
on each new grid. This lets us reuse a fit while still targeting
the posterior at each level.

The choice of field depends on how we use the transported draw.
With independent Metropolis--Hastings, a rejection is particularly
costly when the two values of the observable are far apart. With
self-normalized importance sampling, a change in weight can offset
the change in the observable. We showed how to exploit this cancellation
by least squares and how to share one fine solve across several
observables using Stein controls.

The comparison with controls isolates what moving the draw adds.
On the finest oscillatory elliptic correction a matched control at
the original draw already recovered most of the gain. On the first
GP correction, adding transport to the same control class reduced
variance by factors of $12.94$ for entropy and $11.37$ for decision risk.

The timing experiments show where that flexibility pays off.
On the elliptic problem a twelvefold variance reduction on one
correction had limited scope to improve the full estimate because
the base chain dominated sampling. On Darcy flow, reusing a field
on two finer grids cut the time to the first estimate of mean log
permeability from $12.42$ to $2.12$ seconds at fixed sample counts,
with nearly unchanged error. For the oscillatory mean,
the transferred field trained for that observable roughly halved
the root mean squared error relative to identity weighting at a four-second deadline.
Its advantage over the reused distribution fit was less certain.

When is another fit worth paying for? We chose the last training
level in advance. A short pilot could instead compare the anticipated
reduction in error from refitting with that from spending the same
time on additional samples. Evaluating this rule would require
charging for the pilot itself.

A second question concerns hierarchies that add parameters on finer
grids. The Darcy study kept the dimension fixed. When new coordinates
appear, we could reuse the field on the existing coordinates and
train an update only for the new ones. Such a rule would need a check
on weight variability. In GP classification some invertible fits
gave infinite weight variance, which we could detect using the Gaussian
prior via~\eqref{eq:guard}. An analogous check for
more general priors would help decide when to shorten the step.

\bibliography{refs}
\bibliographystyle{tmlr}

\appendix
\crefalias{section}{appendix}

\section{Technical conditions, proofs and examples}\label{app:proofs}\label{app:lemmas}

\begin{center}
\begin{minipage}{\linewidth}\centering
\phantomsection\label{sec:symbols}
\textbf{Index of notation}\par\smallskip
\small
\begin{tabular}{@{}lll@{}}
\toprule
Notation & Meaning & Definition\\
\midrule
$\pi_\ell,\widetilde\pi_{\ell-1}$ & Fine posterior and lifted coarse posterior & \eqref{eq:posterior}, \eqref{eq:lift}\\
$\varepsilon_\ell,g,T_\ell$ & Step scale, displacement field and transport map & \eqref{eq:map}\\
$\omega,\bar w$ & Unnormalized weight and normalized density ratio & \eqref{eq:weight}\\
$\hat\Delta_\ell,\infl$ & SNIS correction and its influence function & \eqref{eq:snis}, \eqref{eq:influence}\\
$\Sigma_{P_{\ell-1}}$ & Long-run variance along the coarse chain & \eqref{eq:longrun}\\
$\mathcal J_g,\mathcal J_g^{\rm cv}$ & Original and adjusted sample losses & \hyperref[def:loss]{Original}, \hyperref[def:adjusted]{adjusted}\\
$\A_{\ell-1},\psi_\ell$ & Stein operator and scaled likelihood increment & \eqref{eq:stein}, \eqref{eq:psi}\\
$a_g,\rho_\ell(g)$ & First-order defect and its relative size & \eqref{eq:defect}\\
$R,S_g$ & Centered log weight and its scaled version & \eqref{eq:centerlog}\\
$J_\varphi(a_g)$ & Leading coefficient of the IMH variance & \eqref{eq:imhfunctional}, \eqref{eq:imh_exact_var}\\
$H_{\varphi,g}$ & Leading coefficient of the SNIS influence function & \eqref{eq:snis_inf}, \eqref{eq:cv_equiv}\\
$M_i,y_i$ & Feature row and response for observable $i$ & \eqref{eq:features}\\
$\vartheta,\vartheta_*$ & Regression coefficients and their fitted values & \eqref{eq:obs_aware}, \eqref{eq:solve}\\
\bottomrule
\end{tabular}
\end{minipage}
\end{center}

Following the \hyperref[sec:notation]{notation in \cref*{sec:lift}}, $\nrm{\cdot}_2$ denotes the Euclidean norm on $\R^d$,
$\nrm{\cdot}_{L^p(\pi_{\ell-1})}$ denotes the norm on $L^p(\R^d, \pi_{\ell-1})$,
$f^\circ := f - \E_{\pi_{\ell-1}}[f]$, and $\bar w := \mathrm{d}\pi_\ell/\mathrm{d}q_{T_\ell}$, so
that $\E_{q_{T_\ell}}[\bar w] = 1$.

To compare the two single-draw variance bounds, we
measure how far the map moves the sample and how much the normalized
weight varies. Denote the mean squared displacement by $D_\ell(T_\ell)$
and the Pearson divergence by $\chi^2(\pi_\ell\|q_{T_\ell})$. They are
\[
 D_\ell(T_\ell)=\E_{\pi_{\ell-1}}[\|T_\ell V-V\|_2^2],\qquad
 \chi^2(\pi_\ell\|q_{T_\ell})=\E_{q_{T_\ell}}[(\bar w-1)^2].
\]
\subsection{Transported IMH Coupling Preliminaries}

\begin{algorithm}[!htb]
\caption{Learned-transport IMH coupling at level $\ell$}\label{alg:imh}
\begin{algorithmic}[1]
\small
\STATE {\bfseries Input:} map $T_\ell$; independent draws $V^0, \dots, V^{N_\ell} \sim \pi_{\ell-1}$; $X_{\rm f}^0 = T_\ell(V^0)$, $\omega^0 = \omega(V^0)$
\FOR{$n = 0, 1, \dots, N_\ell - 1$}
  \STATE $X_{\rm f}' \gets T_\ell(V^{n+1})$, $\omega' \gets \omega(V^{n+1})$ \hfill (one fine solve)
  \STATE with prob.\ $\min(1, \omega'/\omega^n)$ set $(X_{\rm f}^{n+1}, \omega^{n+1}) \gets (X_{\rm f}', \omega')$; else keep $(X_{\rm f}^n, \omega^n)$
  \STATE record the pair $(X_{\rm f}^{n+1}, V^{n+1})$
\ENDFOR
\end{algorithmic}
\end{algorithm}

Let $\tau_\ell(T_\ell) := \TV(\pi_\ell, q_{T_\ell}) := \tfrac12\E_{q_{T_\ell}}[\abs{\bar w - 1}]$
denote the total variation distance. We use a uniform random variable
$\upsilon$ on $(0,1)$, independent of the fine state and the new proposal,
for the acceptance test. At stationarity, the law $\mathbf{P}_\ell$
of $(X_{\rm f}^n,V^{n+1},\upsilon)$ is
$\pi_\ell\otimes\pi_{\ell-1}\otimes\mathcal{U}(0,1)$.
Initialization in \cref{alg:imh} uses the proposal distribution.
The stationary assertions below apply once the fine chain has its target law.

We denote a generic stationary pair by $(X_{\rm f},V)$.
\begin{proposition}[IMH exactness and stationary variance bound; {\hyperref[proof:imh_prelim]{proof}}]\label[proposition]{prop:exact}
If $V^0, V^1, \dots, V^{N_\ell}$ are independent with common law $\pi_{\ell-1}$,
then $(X_{\rm f}^n)_{n=0}^{N_\ell}$ in \cref{alg:imh} is a $\pi_\ell$-reversible IMH Markov
chain with proposal measure $q_{T_\ell}$.  At stationarity, every recorded pair
$(X_{\rm f}^n, V^n)$ follows a coupling measure $\nu_\ell$ on
$(\R^d\times\R^d, \B(\R^d\times\R^d))$ with exact marginals $\pi_\ell$ and
$\pi_{\ell-1}$, so $\varphi(X_{\rm f}^n) - \varphi(V^n)$ is unbiased for $\Delta_\ell$;
if $\bar w \leq B_\ell$ $q_{T_\ell}$-almost surely ($B_\ell \geq 1$), the chain
is uniformly ergodic with total-variation convergence bound
$(1 - B_\ell^{-1})^n$ \citep{mengersen1996rates}.  Moreover, for any
$L_\varphi$-Lipschitz function $\varphi : \R^d \to \R$, the single-pair
variance $\sigma_\ell^2 := \V_{\nu_\ell}[\varphi(X_{\rm f}) - \varphi(V)]$ satisfies
\[
  \sigma_\ell^2 \leq
  \begin{cases}
    L_\varphi^2 D_\ell(T_\ell) + 8\nrm{\varphi}_{L^\infty(\pi_\ell)}^2\,\tau_\ell(T_\ell),
    & \text{if } \nrm{\varphi}_{L^\infty(\pi_\ell)} < \infty, \\[4pt]
    L_\varphi^2 D_\ell(T_\ell) +
    \bigl(\nrm{\varphi}_{L^4(\pi_\ell)} + \nrm{\varphi}_{L^4(\pi_{\ell-1})}\bigr)^2
    \bigl(2\tau_\ell(T_\ell)\bigr)^{1/2},
    & \text{if } \varphi \in L^4(\R^d, \pi_\ell)\cap L^4(\R^d, \pi_{\ell-1}).
  \end{cases}
\]
\end{proposition}

\phantomsection\label{proof:imh_prelim}
\begin{proof}[Proof of \cref{prop:exact}]
Because $V^{n+1} \sim \pi_{\ell-1}$ is independent of $(X_{\rm f}^0, \dots, X_{\rm f}^n)$ and
$T_\ell$ is a $C^1$ diffeomorphism, the proposals $X_{\rm f}' = T_\ell(V^{n+1})$ are
independent with common strictly positive Lebesgue density $q_{T_\ell}$.  Since
$\omega^n$ equals the unnormalized weight of the proposal that produced $X_{\rm f}^n$,
we have $\min(1, \omega'/\omega^n) = \min(1, \bar w(X_{\rm f}')/\bar w(X_{\rm f}^n))$, so
$(X_{\rm f}^n)$ is a $\pi_\ell$-reversible IMH chain with proposal $q_{T_\ell}$,
uniform ergodicity under $\bar w \leq B_\ell$ follows from
\citet{mengersen1996rates}, and at stationarity $X_{\rm f}^{n+1} \sim \pi_\ell$ and
$V' := V^{n+1} \sim \pi_{\ell-1}$.  Integrating out $\upsilon \sim \mathcal{U}(0, 1)$
and changing measure in $X_{\rm f}^n$ from $\pi_\ell = \bar w\,q_{T_\ell}$ to $q_{T_\ell}$
gives the exact stationary rejection probability
\begin{align*}
  \Prob_{\mathbf{P}_\ell}(\mathrm{Rej})
  &= 1 - \E_{q_{T_\ell}\otimes q_{T_\ell}}\!\bigl[\bar w(X)\min\bigl(1, \bar w(X')/\bar w(X)\bigr)\bigr] \\
  &= 1 - \E_{q_{T_\ell}\otimes q_{T_\ell}}\!\bigl[\min\bigl(\bar w(X), \bar w(X')\bigr)\bigr]
  = \tfrac{1}{2}\,\E_{q_{T_\ell}\otimes q_{T_\ell}}\!\bigl[\abs{\bar w(X) - \bar w(X')}\bigr]
  \leq 2\tau_\ell(T_\ell).
\end{align*}
Partitioning the second moment into acceptance ($\mathrm{Acc}$, where
$X_{\rm f}^{n+1} = T_\ell(V')$) and rejection ($\mathrm{Rej}$, where $X_{\rm f}^{n+1} = X_{\rm f}^n$)
yields
\[
  \sigma_\ell^2
  \leq \E_{\mathbf{P}_\ell}\!\bigl[(\varphi(T_\ell V') - \varphi(V'))^2\mathbf{1}_{\mathrm{Acc}}\bigr]
  + \E_{\mathbf{P}_\ell}\!\bigl[(\varphi(X_{\rm f}^n) - \varphi(V'))^2\mathbf{1}_{\mathrm{Rej}}\bigr].
\]
The first term is at most $L_\varphi^2 D_\ell(T_\ell)$, while the second is
bounded by $4\nrm{\varphi}_{L^\infty(\pi_\ell)}^2\Prob_{\mathbf{P}_\ell}(\mathrm{Rej}) \leq 8\nrm{\varphi}_{L^\infty(\pi_\ell)}^2\tau_\ell(T_\ell)$
when $\varphi$ is bounded, or by
$\nrm{\varphi(X_{\rm f}^n) - \varphi(V')}_{L^4(\mathbf{P}_\ell)}^2\Prob_{\mathbf{P}_\ell}(\mathrm{Rej})^{1/2}$
via Cauchy--Schwarz and Minkowski's inequality when
$\varphi \in L^4(\R^d, \pi_\ell)\cap L^4(\R^d, \pi_{\ell-1})$.
\end{proof}

\subsection{Auxiliary Analytical Lemmas}

\begin{lemma}[Invertibility, Jacobian determinant, and log-weight Taylor remainder]\label[lemma]{lem:taylor_jac}
Under the \hyperref[ass:map]{residual map assumption},
$T_\ell = \Id + \varepsilon_\ell g$ is a global $C^1$ diffeomorphism on $\R^d$
with $\det\nabla T_\ell(v) > 0$,
\begin{equation}\label{eq:jac_bound}
  \bigl\lvert\log\det\nabla T_\ell(v) - \varepsilon_\ell\nabla\cdot g(v)\bigr\rvert
  \leq \varepsilon_\ell^2\nrm{\nabla g(v)}_F^2,
\end{equation}
and the log weight $r$ admits the expansion~\eqref{eq:logratio} with remainder $e_g$ bounded by $Q$ in~\eqref{eq:curvature}, namely
\[
  r(v) = \varepsilon_\ell\bigl(\A_{\ell-1} g(v) - \psi_\ell(v)\bigr)
  + \varepsilon_\ell^2 e_g(v) - \log(Z_\ell/Z_{\ell-1}),
  \qquad \abs{e_g(v)} \leq Q(v),
\]
as claimed in \cref{sec:theory}.
\end{lemma}

\begin{proof}
Because $\varepsilon_\ell\operatorname{Lip}(g) \leq \tfrac12$, for every
$u \in \R^d$ the fixed-point map $v \mapsto u - \varepsilon_\ell g(v)$ is a
$\tfrac12$-contraction on $\R^d$, so $T_\ell$ is bijective; moreover, every
eigenvalue $\lambda_i$ of $\varepsilon_\ell\nabla g(v)$ satisfies
$\abs{\lambda_i} \leq \tfrac12$, whence $\det\nabla T_\ell(v) = \prod_{i=1}^d(1 + \lambda_i) > 0$
and $T_\ell$ is a global $C^1$ diffeomorphism by the inverse function theorem
\citep{behrmann2019invertible}.  Using $\abs{\log(1 + z) - z} \leq \abs{z}^2$
for all $z \in \mathbb{C}$ with $\abs{z} \leq \tfrac12$ together with Schur's
inequality $\sum_{i=1}^d\abs{\lambda_i}^2 \leq \varepsilon_\ell^2\nrm{\nabla g(v)}_F^2$
yields~\eqref{eq:jac_bound}.  Finally, writing
$U_\ell(T_\ell v) - U_{\ell-1}(v) = U_{\ell-1}(T_\ell v) - U_{\ell-1}(v) + \varepsilon_\ell\psi_\ell(T_\ell v)$
and expanding $U_{\ell-1}$ to second order and $\psi_\ell$ to first order along
the segment $[v, T_\ell v]$ gives
\[
  -U_\ell(T_\ell v) + U_{\ell-1}(v) + \log\det\nabla T_\ell(v)
  = \varepsilon_\ell\bigl(\nabla\cdot g(v) - \nabla U_{\ell-1}(v)\cdot g(v) - \psi_\ell(v)\bigr)
  + \varepsilon_\ell^2 e_g(v),
\]
with $\abs{e_g(v)} \leq Q(v)$ by~\eqref{eq:jac_bound} and Lagrange's remainder
formula.
\end{proof}

\begin{lemma}[Cumulant generating function bound]\label[lemma]{lem:cumulant}
Let $(\mathcal X, \mathcal{F}, \Prob)$ be a probability space and let
$Y \in L^2(\mathcal X, \Prob)$ satisfy $\E_\Prob[Y] = 0$.
\begin{enumerate}[label=(\alph*),leftmargin=1.8em,itemsep=2pt,topsep=3pt]
  \item If $\mu_3 := \tfrac16\E_\Prob[\abs{Y}^3 e^{Y_+}] < \infty$, then
    \[
      \Bigl\lvert\log\E_\Prob[e^Y] - \tfrac12\E_\Prob[Y^2]\Bigr\rvert
      \leq \mu_3 + \tfrac12\Bigl(\tfrac12\E_\Prob[Y^2] + \mu_3\Bigr)^2.
    \]
  \item If $Y \leq b$ $\Prob$-almost surely for a constant $b \in \R$, set
    $C_b=\max(e^b,4)$ and $\mu_b := C_b\,\E_\Prob[Y^2\min(\abs{Y}, 1)]$.
    The same inequality holds with $\mu_b$ in place of $\mu_3$.
\end{enumerate}
\end{lemma}

\begin{proof}
Let $y_0$ be the excess of the exponential moment over one and
$\tilde r$ the remainder after the quadratic term. Since $\E_\Prob[Y]=0$, we have
\[
  y_0 := \E_\Prob[e^Y] - 1 = \tfrac12\E_\Prob[Y^2] + \tilde r,
  \qquad
  \tilde r := \E_\Prob\bigl[e^Y - 1 - Y - \tfrac12 Y^2\bigr].
\]
In~(a), Taylor's theorem gives
$\abs{e^y - 1 - y - \tfrac12 y^2} \leq \tfrac16\abs{y}^3 e^{y_+}$ for all
$y \in \R$, so $\abs{\tilde r} \leq \mu_3$.  In~(b), for $y \leq b$, the scalar
residual $\abs{e^y - 1 - y - \tfrac12 y^2}$ is bounded by
$\tfrac{e}{6}\abs{y}^3$ on $\abs{y} \leq 1$, by $\tfrac72 y^2$ on $y < -1$, and
by $e^b y^2$ on $1 < y \leq b$; hence it never exceeds
$C_b y^2\min(\abs{y}, 1)$, giving $\abs{\tilde r} \leq \mu_b$.  By Jensen's
inequality, $y_0 \geq 0$, and applying the elementary inequality
$y_0 - \tfrac12 y_0^2 \leq \log(1 + y_0) \leq y_0$ completes both bounds.
\end{proof}

\subsection{Proofs for the weighted estimator and the training loss}

The result below allows the map to be learned from an initial segment of the chain.

\begin{proposition}[Weighted level estimator]\label[proposition]{prop:snis}
For a fixed $C^1$ diffeomorphism $T_\ell$ and a $\pi_{\ell-1}$-ergodic
chain, $\hat\Delta_\ell\to\Delta_\ell$ almost surely whenever $\varphi$
is integrable under both posteriors. If the chain is geometrically
ergodic and $(\omega,\omega(\varphi\circ T_\ell),\varphi)$ has finite
moments of order $2+\delta$ under $\pi_{\ell-1}$ for some $\delta>0$,
then
\[
 \sqrt N(\hat\Delta_\ell-\Delta_\ell)
 \Rightarrow\mathcal N(0,\Sigma_{P_{\ell-1}}(\infl)).
\]

For a bounded $L_\varphi$-Lipschitz observable, the marginal variance satisfies
\[
 \V_{\pi_{\ell-1}}[\infl]\le
 2L_\varphi^2 D_\ell(T_\ell)+
 8\|\varphi\|_{L^\infty(\pi_\ell)}^2\,\chi^2(\pi_\ell\|q_{T_\ell}).
\]
For an $L_\varphi$-Lipschitz observable in $L^4(q_{T_\ell})$, the
same bound holds with the second term replaced by
$2\|\varphi-m_{\rm f}\|_{L^4(q_{T_\ell})}^2
\|\bar w-1\|_{L^4(q_{T_\ell})}^2$.

Finally, let $\mathcal F_{\rm tr}$ denote the information in a fixed
finite training segment. Fit an $\mathcal F_{\rm tr}$-measurable
diffeomorphism $\hat T_\ell$ and hold it fixed for the next $N$ states
(\cref{alg:multi}). Assume the CLT conditions above for almost every
fit and convergence of the continuing chain to $\pi_{\ell-1}$ in total
variation from almost every training endpoint. Then the estimator
remains strongly consistent. Conditional on $\mathcal F_{\rm tr}$,
the CLT holds with $\infl_{\hat T_\ell}$ in place of $\infl$.
Unconditionally, the limit is the corresponding mixture of normal laws.
\end{proposition}

\phantomsection\label{proof:snis}
\begin{proof}[Proof of \cref{prop:snis}]
Let $c_Z=Z_\ell/Z_{\ell-1}>0$ denote the evidence ratio. By~\eqref{eq:weight}, $\omega(v)=c_Z\,\bar w(T_\ell v)$, so change of measure from $\pi_{\ell-1}$ to
$q_{T_\ell} = T_{\ell\#}\pi_{\ell-1}$ gives
\[
  \E_{\pi_{\ell-1}}\!\bigl[\omega\,(\varphi\circ T_\ell)\bigr]
  = c_Z\,\E_{q_{T_\ell}}[\bar w\,\varphi]
  = c_Z\,\E_{\pi_\ell}[\varphi],
  \qquad
  \E_{\pi_{\ell-1}}[\omega] = c_Z\,\E_{q_{T_\ell}}[\bar w] = c_Z.
\]
By Birkhoff's ergodic theorem under $\Prob_{\pi_{\ell-1}, P_{\ell-1}}$, the
empirical averages of the weighted fine observable, the weights
and the coarse observable, denoted by $\bar A$, $\bar B$ and $\bar C$, respectively,
satisfy
\[
  \bar A := \frac{1}{N}\sum_{n=1}^{N}\omega(Y^n)\varphi(T_\ell Y^n) \to c_Z\,\E_{\pi_\ell}[\varphi],
  \qquad
  \bar B := \frac{1}{N}\sum_{n=1}^{N}\omega(Y^n) \to c_Z,
  \qquad
  \bar C := \frac{1}{N}\sum_{n=1}^{N}\varphi(Y^n) \to \E_{\pi_{\ell-1}}[\varphi]
\]
almost surely as $N \to \infty$, whence
$\hat\Delta_\ell = \bar A/\bar B - \bar C \to \Delta_\ell$ almost surely.  Under
geometric ergodicity of $P_{\ell-1}$ and finite $(2+\delta)$-th moments, the
triple $(\bar A, \bar B, \bar C)$ satisfies a joint multivariate central limit
theorem \citep{jones2004markov}.  Applying the multivariate delta method to the
smooth map $(a, b, c') \mapsto a/b - c'$ at
$(c_Z\,\E_{\pi_\ell}[\varphi], c_Z, \E_{\pi_{\ell-1}}[\varphi])$ yields
\[
  \hat\Delta_\ell - \Delta_\ell
  = \frac{1}{N}\sum_{n=1}^{N} \infl(Y^n) + o_{\Prob}(N^{-1/2}),
  \qquad
  \sqrt{N}(\hat\Delta_\ell - \Delta_\ell) \Rightarrow
  \mathcal{N}\bigl(0, \Sigma_{P_{\ell-1}}(\infl)\bigr).
\]
To bound $\V_{\pi_{\ell-1}}[\infl]$, decompose
\[
  \infl = (\varphi\circ T_\ell - \varphi)^\circ
  + \bigl[(\bar w\circ T_\ell - 1)\bigl(\varphi\circ T_\ell - \E_{\pi_\ell}[\varphi]\bigr)\bigr]^\circ.
\]
Applying $(a + b)^2 \leq 2a^2 + 2b^2$, Lipschitz continuity of $\varphi$ on the
first term, and either $\abs{\varphi - \E_{\pi_\ell}[\varphi]} \leq 2\nrm{\varphi}_{L^\infty(\pi_\ell)}$
or Cauchy--Schwarz under $q_{T_\ell}$ on the second term establishes both
variance bounds. Conditional on training, the map and terminal state $x$
are fixed. By the Markov property, after deleting $n_{\rm skip}$ further steps
the conditional path law differs from stationarity in total variation by at most
$\TV(P_{\ell-1}^{n_{\rm skip}}(x,\cdot),\pi_{\ell-1})$. The strong law is unchanged
by finite deletions, so its conditional failure probability vanishes as
$n_{\rm skip}\to\infty$. In the joint CLT the deleted centered terms divided by
$\sqrt N$ vanish for fixed $n_{\rm skip}$. Testing against bounded Lipschitz functions,
first let $N\to\infty$ and then $n_{\rm skip}\to\infty$ to recover the stationary
joint limit conditionally. The delta method and integration over training
give the claims.
\end{proof}

\subsubsection*{The remainder in the adjusted loss}
To bound the adjusted loss,
substitute $U_\ell=U_{\ell-1}+\varepsilon_\ell\psi_\ell$ to obtain
\[
\begin{aligned}
 \mathcal J_g^{\rm cv}(v)-\varepsilon_\ell\psi_\ell(v)
 &=U_{\ell-1}(T_\ell v)-U_{\ell-1}(v)
 -\varepsilon_\ell\nabla U_{\ell-1}(v)\cdot g(v)\\
 &\quad+\varepsilon_\ell[\psi_\ell(T_\ell v)-\psi_\ell(v)]\\
 &\quad-\big[\log\det\nabla T_\ell(v)-\varepsilon_\ell\nabla\cdot g(v)\big].
\end{aligned}
\]
Each line can be bounded by a multiple of $\varepsilon_\ell^2$. To bound the
first two, follow the segment $v_t=v+t\varepsilon_\ell g(v)$ for
$0\le t\le1$. Taylor's theorem bounds the first line by half the
squared step size times the largest directional curvature. The
second already contains one factor of $\varepsilon_\ell$ and gains
another from the mean value theorem. For the third, the step bound
allows us to bound the log determinant remainder by
$\varepsilon_\ell^2\|\nabla g(v)\|_F^2$ (\cref{lem:taylor_jac}).
Adding these bounds and factoring out $\varepsilon_\ell^2$ gives
the following coefficient $Q(v)$, with both suprema over $[0,1]$,
\begin{equation}\label{eq:curvature}
 Q(v)=\tfrac12\sup_t|g(v)^\top\nabla^2 U_{\ell-1}(v_t)g(v)|
 +\sup_t|\nabla\psi_\ell(v_t)\cdot g(v)|+\|\nabla g(v)\|_F^2.
\end{equation}

\begin{proposition}[Stein control variate]\label[proposition]{prop:stein_cv}
Under the \hyperref[ass:map]{residual map assumption}, suppose the field
$v\mapsto\pi_{\ell-1}(v)g(v)$ belongs to $W^{1,1}(\R^d;\R^d)$. Then
$\E_{\pi_{\ell-1}}[\A_{\ell-1}g]=0$, so the adjusted and original
losses have the same coarse expectation whenever finite. Moreover,
\[
 \big|\mathcal J_g^{\rm cv}(v)-\varepsilon_\ell\psi_\ell(v)\big|
 \le \varepsilon_\ell^2 Q(v).
\]
\end{proposition}

\phantomsection\label{proof:stein_cv}
\begin{proof}[Proof of \cref{prop:stein_cv}]
Multiplying~\eqref{eq:stein} by the coarse density and integrating
gives zero because each weak derivative of an integrable field in
$W^{1,1}(\R^d;\R^d)$ integrates to zero. The decomposition preceding~\eqref{eq:curvature}
and the determinant bound~\eqref{eq:jac_bound} give the pointwise
estimate, independently of the integrability of the product field.

Let $g$ depend differentiably on a scalar parameter $\xi$.
Write $\dot g=\partial_\xi g$ for its derivative and
$J=I_d+\varepsilon_\ell\nabla g$ for the Jacobian of $T_\ell$.
We use $\operatorname{tr}$ for the trace and assume that spatial and
parameter derivatives commute. The derivative of the adjusted loss is
\[
 \varepsilon_\ell[\nabla U_\ell(T_\ell v)-\nabla U_{\ell-1}(v)]\cdot \dot g
 +\varepsilon_\ell\operatorname{tr}[(I_d-J^{-1})\nabla \dot g].
\]
Assume that $v\mapsto\pi_{\ell-1}(v)\dot g(v)$ belongs to $W^{1,1}(\R^d;\R^d)$,
and that we have uniform $L^2(\pi_{\ell-1})$ bounds on
$\sup_{t\in[0,1]}\abs{\dot g^\top\nabla^2 U_{\ell-1}(v+t\varepsilon_\ell g)g}$,
$\abs{\nabla\psi_\ell(T_\ell v)\cdot \dot g}$, $\nrm{\nabla g}_F\nrm{\nabla \dot g}_F$
and $\A_{\ell-1}\dot g$. Since $I_d-J^{-1}=\varepsilon_\ell J^{-1}\nabla g$
and $\nrm{J^{-1}}_{\rm op}\le2$, both terms are $O_{L^2(\pi_{\ell-1})}(\varepsilon_\ell^2)$.
The unadjusted derivative also contains $-\varepsilon_\ell\A_{\ell-1}\dot g$,
which has mean zero.
\end{proof}

\subsection{Conditions and error bounds for the residual expansion}\label{app:conditions}

We write $x_+=\max(x,0)$. The following are the precise conditions
in \cref{ass:standing}.

At level $\ell \geq 1$, consider the following conditions:
\begin{enumerate}[label=\textbf{(A\arabic*)},leftmargin=2.4em,itemsep=2pt,topsep=3pt]
  \item \phantomsection\label{ass:A1}\emph{Smoothness, invertibility, and likelihood scaling:}
    The \hyperref[ass:map]{residual map assumption} holds and
    $\psi_\ell \in L^2(\R^d, \pi_{\ell-1})$ satisfies
    $\eta_\ell := \nrm{\psi_\ell^\circ}_{L^2(\pi_{\ell-1})} \in (0, \infty)$
    (equivalently, $\nrm{(\Phi_\ell - \Phi_{\ell-1})^\circ}_{L^2(\pi_{\ell-1})} = \eta_\ell\varepsilon_\ell$).
    Along a refinement sequence $\ell \to \infty$ ($\varepsilon_\ell \to 0$),
    we require $\eta_\ell \to \eta \in (0, \infty)$, so that
    $\nrm{(\Phi_\ell - \Phi_{\ell-1})^\circ}_{L^2(\pi_{\ell-1})} = \Theta(\varepsilon_\ell)$.
  \item \phantomsection\label{ass:A2}\emph{Curvature integrability:} $\kappa := \nrm{Q}_{L^2(\pi_{\ell-1})} < \infty$.
  \item \phantomsection\label{ass:A3}\emph{Log-weight tail control:} either
    \phantomsection\label{ass:A3a}\textbf{(A3a)}~$S_g \in L^6(\R^d, \pi_{\ell-1})$ and
    $M_{\rm tail} := \E_{\pi_{\ell-1}}[e^{2R_+}] < \infty$; or
    \phantomsection\label{ass:A3b}\textbf{(A3b)}~$R \leq b$ $\pi_{\ell-1}$-almost surely for a constant
    $b \in \R$.
\end{enumerate}
The two alternatives in \hyperref[ass:A3]{\textbf{(A3)}} let us
treat unbounded weights with controlled moments and weights with an
upper bound separately.
For bounded $\psi_\ell$, a smooth compact cutoff on $g$ gives an upper
log-weight bound at each level. Outside the cutoff experiment we monitor
sample maxima of $\abs{S_g}$ as diagnostics only.

\subsubsection*{Finite-step bounds for the distribution fit}\phantomsection\label{app:finite}
Suppose \cref{ass:standing}~\textup{\hyperref[ass:A1]{\textbf{(A1)}}}--\textup{\hyperref[ass:A3]{\textbf{(A3)}}} hold.  Set
$\Omega := \tfrac16\varepsilon_\ell\nrm{S_g}_{L^6(\pi_{\ell-1})}^3 M_{\rm tail}^{1/2}$
under~\textup{\hyperref[ass:A3a]{\textbf{(A3a)}}} or
with $C_b=\max(e^b,4)$, $\Omega := C_b\,\E_{\pi_{\ell-1}}[S_g^2\min(\varepsilon_\ell\abs{S_g}, 1)]$
under~\textup{\hyperref[ass:A3b]{\textbf{(A3b)}}}, and let
$E := \varepsilon_\ell^2\Omega +
\tfrac12\varepsilon_\ell^4(\tfrac12\nrm{S_g}_{L^2(\pi_{\ell-1})}^2 + \Omega)^2$.
Then
$\abs{\Lkl_\ell(T_\ell) - \tfrac12\varepsilon_\ell^2\nrm{a_g + \varepsilon_\ell e_g^\circ}_{L^2(\pi_{\ell-1})}^2} \leq E$,
and consequently
\[
  \tfrac12\varepsilon_\ell^2\bigl(\nrm{a_g}_{L^2(\pi_{\ell-1})} - 2\varepsilon_\ell\kappa\bigr)_+^2 - E
  \;\leq\; \Lkl_\ell(T_\ell) \;\leq\;
  \tfrac12\varepsilon_\ell^2\bigl(\nrm{a_g}_{L^2(\pi_{\ell-1})} + 2\varepsilon_\ell\kappa\bigr)^2 + E.
\]
Moreover, if either $\E_{\pi_{\ell-1}}[(1 + \abs{S_g}^3)e^{2R_+}] < \infty$
(e.g.\ $S_g \in L^6(\R^d,\pi_{\ell-1})$ and $\E_{\pi_{\ell-1}}[e^{4R_+}] < \infty$)
or~\textup{\hyperref[ass:A3b]{\textbf{(A3b)}}} holds with $S_g \in L^3(\R^d, \pi_{\ell-1})$, then
$\chi^2(\pi_\ell \,\|\, q_{T_\ell}) = \varepsilon_\ell^2\nrm{a_g + \varepsilon_\ell e_g^\circ}_{L^2(\pi_{\ell-1})}^2 + O(\varepsilon_\ell^3)$,
with implied constants depending only on the stated moment and tail bounds
(hence uniform along a sequence $\ell \to \infty$ whenever those bounds are
uniform in $\ell$).

\phantomsection\label{proof:expansion}
\begin{proof}[Proof of \cref{thm:expansion}]
We first establish the \hyperref[app:finite]{finite-step bounds}.
By \cref{lem:taylor_jac}, $T_\ell$ is a global $C^1$ diffeomorphism and the
centered log-weight satisfies
$R = r^\circ = \varepsilon_\ell S_g = \varepsilon_\ell(a_g + \varepsilon_\ell e_g^\circ)$
with $\nrm{e_g^\circ}_{L^2(\pi_{\ell-1})} \leq 2\nrm{Q}_{L^2(\pi_{\ell-1})} = 2\kappa$.
Applying \cref{lem:cumulant} to $Y = R$ under $\Prob = \pi_{\ell-1}$ and
bounding the cubic exponential moment under~\hyperref[ass:A3a]{\textbf{(A3a)}} via Cauchy--Schwarz,
\[
  \tfrac16\E_{\pi_{\ell-1}}\!\bigl[\abs{R}^3 e^{R_+}\bigr]
  \leq \tfrac16\varepsilon_\ell^3\nrm{S_g}_{L^6(\pi_{\ell-1})}^3
  \bigl(\E_{\pi_{\ell-1}}[e^{2R_+}]\bigr)^{1/2}
  = \varepsilon_\ell^2\Omega,
\]
yields
$\abs{\Lkl_\ell(T_\ell) - \tfrac12\varepsilon_\ell^2\nrm{S_g}_{L^2(\pi_{\ell-1})}^2} \leq E$;
the two-sided bound follows from
$\abs{\nrm{S_g}_{L^2(\pi_{\ell-1})} - \nrm{a_g}_{L^2(\pi_{\ell-1})}} \leq 2\varepsilon_\ell\kappa$.
For the Pearson $\chi^2$ expansion, change of measure gives
\[
  \chi^2(\pi_\ell \,\|\, q_{T_\ell})
  = \frac{\E_{\pi_{\ell-1}}[e^{2R}]}{\bigl(\E_{\pi_{\ell-1}}[e^R]\bigr)^2} - 1.
\]
Using $\abs{e^{2y} - 1 - 2y - 2y^2} \leq \tfrac43\abs{y}^3 e^{2y_+}$ together
with $\E_{\pi_{\ell-1}}[R] = 0$, we obtain
\[
  \Bigl\lvert\E_{\pi_{\ell-1}}[e^{2R}] - 1 - 2\E_{\pi_{\ell-1}}[R^2]\Bigr\rvert
  \leq \tfrac43\varepsilon_\ell^3\E_{\pi_{\ell-1}}\!\bigl[\abs{S_g}^3 e^{2R_+}\bigr]
  = O(\varepsilon_\ell^3)
\]
under either $\E_{\pi_{\ell-1}}[(1 + \abs{S_g}^3)e^{2R_+}] < \infty$
or~\hyperref[ass:A3b]{\textbf{(A3b)}} with $S_g \in L^3(\R^d, \pi_{\ell-1})$ (since
$e^{2R_+} \leq e^{2b_+}$).  Combining with
$\E_{\pi_{\ell-1}}[e^R] = 1 + \tfrac12\E_{\pi_{\ell-1}}[R^2] + O(\varepsilon_\ell^3)$
gives
$\chi^2(\pi_\ell \,\|\, q_{T_\ell}) = \E_{\pi_{\ell-1}}[R^2] + O(\varepsilon_\ell^3)
= \varepsilon_\ell^2\nrm{a_g + \varepsilon_\ell e_g^\circ}_{L^2(\pi_{\ell-1})}^2 + O(\varepsilon_\ell^3)$.
For the displayed asymptotics in the theorem, the uniform weighted
third moment gives a uniform second moment of $S_g$ and bounds
$\E_{\pi_{\ell-1}}[|R|^3e^{R_+}]$ by $O(\varepsilon_\ell^3)$.
Thus the cumulant remainder is $O(\varepsilon_\ell^3)$ directly.
Since $\|S_g-a_g\|_{L^2(\pi_{\ell-1})}\le 2\varepsilon_\ell\kappa$,
replacing $S_g$ by $a_g$ in either quadratic term costs at most
$O(\varepsilon_\ell^3)$.
\end{proof}

\phantomsection\label{app:uniform}
For \cref{cor:regimes} we impose the following uniformity conditions.
Suppose \cref{ass:standing}~\textup{\hyperref[ass:A1]{\textbf{(A1)}}}--\textup{\hyperref[ass:A3]{\textbf{(A3)}}} hold along a refinement
sequence $\ell \to \infty$ for $g = g_\ell$ and $g = 0$, with the quantities
in~\textup{\hyperref[ass:A2]{\textbf{(A2)}}} and~\textup{\hyperref[ass:A3]{\textbf{(A3)}}} (together with $\nrm{Q}_{L^4(\pi_{\ell-1})}$
under~\textup{\hyperref[ass:A3a]{\textbf{(A3a)}}}) uniformly bounded in $\ell$, and for both maps with $S_g^2$
uniformly $\pi_{\ell-1}$-integrable under~\textup{\hyperref[ass:A3b]{\textbf{(A3b)}}}.

\phantomsection\label{proof:regimes}
\begin{proof}[Proof of \cref{cor:regimes}]
Under~\hyperref[ass:A3a]{\textbf{(A3a)}}, $\Omega = O(\varepsilon_\ell)$; under~\hyperref[ass:A3b]{\textbf{(A3b)}},
$\E_{\pi_{\ell-1}}[S_{g_\ell}^2\min(\varepsilon_\ell\abs{S_{g_\ell}}, 1)] \to 0$
by uniform integrability of $S_{g_\ell}^2$.  Applying \cref{thm:expansion} to
$g = 0$ ($\rho_\ell(0) = 1$, $e_g = 0$) and $g = g_\ell$ gives
\[
  \Lkl_\ell(\Id) = \tfrac12\varepsilon_\ell^2\eta_\ell^2\bigl(1 + o(1)\bigr),
  \qquad
  \Lkl_\ell(T_\ell) = \tfrac12\varepsilon_\ell^2\bigl(\rho_\ell(g_\ell)\eta_\ell + O(\varepsilon_\ell)\bigr)^2
  + \varepsilon_\ell^2 o(1),
\]
which yields~(i) since $\eta_\ell \to \eta > 0$.  For~(ii), using
$\log(1 + y_0) \leq y_0$ with
$y_0 := \E_{\pi_{\ell-1}}[e^R - 1 - R] \leq \tfrac12\E_{\pi_{\ell-1}}[R^2 e^{R_+}]$,
we obtain
\[
  \Lkl_\ell(T_\ell) \leq
  \begin{cases}
    \tfrac12\nrm{R}_{L^4(\pi_{\ell-1})}^2 M_{\rm tail}^{1/2} = O(\varepsilon_\ell^4),
    & \text{under~\hyperref[ass:A3a]{\textbf{(A3a)}} when } \nrm{a_{g_\ell}}_{L^4(\pi_{\ell-1})} = O(\varepsilon_\ell), \\[4pt]
    \tfrac12 e^{b_+}\E_{\pi_{\ell-1}}[R^2] = O(\varepsilon_\ell^4),
    & \text{under~\hyperref[ass:A3b]{\textbf{(A3b)}} when } \nrm{a_{g_\ell}}_{L^2(\pi_{\ell-1})} = O(\varepsilon_\ell).
  \end{cases}
\]
\end{proof}

\subsection{Variance expansions for the two corrections}
\phantomsection\label{app:snisbounds}
For \cref{thm:est_var}\hyperref[part:snis]{(ii)}, assume
    $\varphi \in C^2(\R^d)$ with
    directional curvature bound
    $K_\varphi(v)=\sup_{0\le t\le1}|g(v)^\top\nabla^2\varphi(v+t\varepsilon_\ell g(v))g(v)|$.
    Assume $\varphi,\nabla\varphi\cdot g,K_\varphi\in L^4(\pi_{\ell-1})$,
    $Q \in L^4(\R^d, \pi_{\ell-1})$, and either
    $\E_{\pi_{\ell-1}}[S_g^8 e^{4R_+}] < \infty$ or~\textup{\hyperref[ass:A3b]{\textbf{(A3b)}}} holds with
    $S_g \in L^8(\R^d, \pi_{\ell-1})$.

\phantomsection\label{proof:est_var}
\begin{proof}[Proof of \cref{thm:est_var}]
\emph{Part~(i) (IMH Markov-chain variance).}  Since $\abs{S_g} \leq M_S$ and
$\abs{Q} \leq M_Q$ $\pi_{\ell-1}$-almost surely, we have $\abs{e_g^\circ} \leq 2M_Q$
and the normalized density ratio expands uniformly in $v$:
\[
  \bar w(T_\ell v)
  = \frac{e^{\varepsilon_\ell S_g(v)}}{\E_{\pi_{\ell-1}}[e^{\varepsilon_\ell S_g}]}
  = 1 + \varepsilon_\ell a_g(v) + O(\varepsilon_\ell^2),
  \qquad
  B_\ell := \sup_v \bar w(T_\ell v) \leq e^{2M_S\varepsilon_\ell}.
\]
For the calculation below, write $V'=V^{n+1}$, and denote the
acceptance and rejection events by $\mathrm{Acc}$ and $\mathrm{Rej}$.
Recall the stationary one-step law $\mathbf P_\ell$ defined just before \cref{prop:exact}.
We use $\mathbf 1_E$ for the indicator of an event $E$.
In the stationary second moment
$\E_{\mathbf{P}_\ell}[(\varphi(X_{\rm f}^{n+1}) - \varphi(V'))^2]$ (noting that
$(\Delta_\ell)^2 = O(\varepsilon_\ell^2)$), the accepted contribution satisfies
$\E_{\mathbf{P}_\ell}[(\varphi(T_\ell V') - \varphi(V'))^2\mathbf{1}_{\mathrm{Acc}}]
\leq L_\varphi^2\varepsilon_\ell^2\E_{\pi_{\ell-1}}[\nrm{g}_2^2] = O(\varepsilon_\ell^2)$.
On the rejection event, writing $X_{\rm f}^n = T_\ell(X)$ and changing measure from
$\pi_\ell = \bar w\,q_{T_\ell}$ to $\pi_{\ell-1}$ in $X$ gives
\[
  \E_{\mathbf{P}_\ell}\!\bigl[(\varphi(X_{\rm f}^n) - \varphi(V'))^2\mathbf{1}_{\mathrm{Rej}}\bigr]
  = \E_{\pi_{\ell-1}^{\otimes 2}}\!\bigl[(\varphi(T_\ell X) - \varphi(V'))^2
  \bigl(\bar w(T_\ell X) - \bar w(T_\ell V')\bigr)_+\bigr].
\]
Replacing $\varphi(T_\ell X)$ by $\varphi(X)$ incurs $O(\varepsilon_\ell^2)$
error by H\"older's inequality since $\varphi, \nrm{g}_2 \in L^4(\R^d, \pi_{\ell-1})$
and $\abs{\bar w(T_\ell X) - \bar w(T_\ell V')} = O(\varepsilon_\ell)$ uniformly.
Symmetrizing over $(X, V') \sim \pi_{\ell-1}^{\otimes 2}$ via
$(a - b)_+ + (b - a)_+ = \abs{a - b}$ and substituting
$\abs{\bar w(T_\ell X) - \bar w(T_\ell V')} = \varepsilon_\ell\abs{a_g(X) - a_g(V')} + O(\varepsilon_\ell^2)$
yields $\sigma_\ell^2 = \varepsilon_\ell J_\varphi(a_g) + O(\varepsilon_\ell^2)$.

Write $\mu=\pi_{\ell-1}$, $\pi=\pi_\ell$, $K$ for the fine IMH kernel and
$\delta_K=1-B_\ell^{-1}=O(\varepsilon_\ell)$. Since $K(u,\mathrm{d}y)\ge B_\ell^{-1}\pi(\mathrm{d}y)$,
subtracting this common component and normalizing gives a $\pi$-invariant
kernel when $\delta_K>0$. By Jensen's inequality, for $f=\varphi-\E_\pi\varphi$,
$\nrm{K^tf}_{L^2(\pi)}\le \delta_K^t\nrm{f}_{L^2(\pi)}$ for $t\ge1$, also when $\delta_K=0$.
The weight bound and Lipschitz displacement give $\nrm{\varphi}_{L^2(\pi)}=O(1)$.

Set $m_D(u)=\E[D^0\mid X_{\rm f}^0=u]$ for a stationary transition.
By conditional Jensen, the accepted contribution to $m_D$ has $L^2(\pi)$ norm
at most $\varepsilon_\ell L_\varphi\nrm{g}_{L^2(\mu)}$.
On rejection the chain retains its current state, whose law is $\pi$.
Denote this contribution by $m_{\rm rej}$. Then
\[
 m_{\rm rej}(u)=\int(\varphi(u)-\varphi(v))
 \left[1-\min\{1,\bar w(T_\ell v)/\bar w(u)\}\right]\,\mu(\mathrm{d}v).
\]
The bracket is bounded by $1-e^{-2M_S\varepsilon_\ell}$ since the common
normalizer cancels. Hence $\nrm{m_D}_{L^2(\pi)}=O(\varepsilon_\ell)$.
Fresh proposals give $\E[D^t-\Delta_\ell\mid X_{\rm f}^0,V^0]=K^tf(X_{\rm f}^0)$ for $t\ge1$.
Writing $\langle\cdot,\cdot\rangle_\pi$ for the $L^2(\pi)$ inner
product and $C$ for a level-independent constant, we obtain
\[
 \abs{\mathrm{Cov}(D^0,D^t)}
 =\abs{\langle m_D-\Delta_\ell,K^tf\rangle_\pi}
 \le C\varepsilon_\ell \delta_K^t,\qquad
 \sum_{t\ge1}\abs{\mathrm{Cov}(D^0,D^t)}
 \le C\varepsilon_\ell \delta_K/(1-\delta_K)=O(\varepsilon_\ell^2).
\]
Finally, Cauchy--Schwarz on $\pi_{\ell-1}^{\otimes 2}$ gives
\[
  J_\varphi(a_g)
  \leq \tfrac12\nrm{(\varphi(X)-\varphi(X'))^2}_{L^2(\pi_{\ell-1}^{\otimes 2})}
  \nrm{a_g(X)-a_g(X')}_{L^2(\pi_{\ell-1}^{\otimes 2})}
  \leq 4\nrm{\varphi}_{L^4(\pi_{\ell-1})}^2\nrm{a_g}_{L^2(\pi_{\ell-1})}.
\]

\emph{Part~(ii) (SNIS influence function).}
Write $\epsilon=\varepsilon_\ell$, $\mu=\pi_{\ell-1}$ and
$D=(e^R-1-R)/\epsilon^2$. Then $0\le D\le S_g^2e^{R_+}/2$,
so $\nrm{D}_{L^4(\mu)}=O(1)$ by the tail hypothesis. Since
$Z_R=\E_\mu[e^R]=1+\epsilon^2\E_\mu D\ge1$ and
$a_g=S_g-\epsilon e_g^\circ$ has bounded fourth moment,
\[
 \bar w(T_\ell v)-1-\epsilon a_g(v)
 =\frac{\epsilon^2}{Z_R}
 \bigl(e_g^\circ(v)+D(v)-\E_\mu D-\epsilon a_g(v)\E_\mu D\bigr)
 =O_{L^4(\mu)}(\epsilon^2).
\]
Denote the second-order Taylor remainder after scaling by $E_{\rm Tay}$. Expanding $\varphi(T_\ell v) - \varphi(v) = \varepsilon_\ell\nabla\varphi(v)\cdot g(v) + \varepsilon_\ell^2E_{\rm Tay}(v)$
with $\abs{E_{\rm Tay}} \leq \tfrac12 K_\varphi \in L^4(\R^d, \pi_{\ell-1})$ yields
$\Delta_\ell = \varepsilon_\ell\E_{\pi_{\ell-1}}[\nabla\varphi\cdot g + a_g\varphi^\circ] + O(\varepsilon_\ell^2)$;
substituting both expansions into $\infl(v)$ and applying Cauchy--Schwarz in
$L^4(\R^d, \pi_{\ell-1})$ establishes~\eqref{eq:snis_inf}.  When $P_{\ell-1}$ is
$\pi_{\ell-1}$-reversible with absolute gap $\gamma_{\mathrm{gap},\ell}>0$,
let $I$ be the identity on $L^2_0(\pi_{\ell-1})$. For square-integrable
$f$, the covariance series~\eqref{eq:longrun} gives
\[
  \Sigma_{P_{\ell-1}}(f)
  = \bigl\langle f^\circ, (I + P_{\ell-1})(I - P_{\ell-1})^{-1} f^\circ\bigr\rangle_{L^2(\pi_{\ell-1})}
  \leq \frac{2}{\gamma_{\mathrm{gap},\ell}}\,\nrm{f^\circ}_{L^2(\pi_{\ell-1})}^2,
\]
and the operator in this quadratic form has norm at most
$2/\gamma_{\mathrm{gap},\ell}$. Expanding with
$\infl=\varepsilon_\ell H_{\varphi,g}+O_{L^2(\pi_{\ell-1})}(\varepsilon_\ell^2)$ gives
$\Sigma_{P_{\ell-1}}(\infl) = \varepsilon_\ell^2\Sigma_{P_{\ell-1}}(H_{\varphi, g}) + O(\varepsilon_\ell^3/\gamma_{\mathrm{gap},\ell})$.
\end{proof}

\phantomsection\label{sec:levelobs}\subsubsection*{Level-dependent observables}
Let $\varphi=\widetilde\varphi_{\ell-1}$ and denote the first-order
change in the observable due to refinement alone by $\delta_\varphi$.
If $\varphi_\ell\circ T_\ell=\varphi+\varepsilon_\ell(\nabla\varphi\cdot g+
\delta_\varphi)+O_{L^4(\pi_{\ell-1})}(\varepsilon_\ell^2)$ with uniformly
bounded fourth moments of the coefficients, the same expansion adds
$\delta_\varphi^\circ$ to $H_{\varphi,g}$.

\subsection{Proof of the transport and control identity}
\phantomsection\label{proof:cv_equiv}
\begin{proof}[Proof of \cref{thm:cv_equiv}]
By the product rule for $\A_{\ell-1}$,
\[
  \A_{\ell-1}(\varphi^\circ g)
  = \nabla\cdot(\varphi^\circ g) - \nabla U_{\ell-1}\cdot(\varphi^\circ g)
  = \nabla\varphi\cdot g + \varphi^\circ\A_{\ell-1} g.
\]
Since $\pi_{\ell-1}\varphi^\circ g \in W^{1,1}(\R^d; \R^d)$, we have
$\E_{\pi_{\ell-1}}[\A_{\ell-1}(\varphi^\circ g)] = 0$, and when
$\E_{\pi_{\ell-1}}[\A_{\ell-1} g] = 0$ (e.g.\ $\pi_{\ell-1} g \in W^{1,1}(\R^d; \R^d)$),
$a_g = \A_{\ell-1} g - \psi_\ell^\circ$.  Substituting both identities
into~\eqref{eq:snis_inf} yields
\[
  H_{\varphi, g}
  = \bigl(\nabla\varphi\cdot g + \varphi^\circ\A_{\ell-1} g - \varphi^\circ\psi_\ell^\circ\bigr)^\circ
  = \A_{\ell-1}(\varphi^\circ g) - (\psi_\ell^\circ\varphi^\circ)^\circ
  = H_{\varphi, 0} + \A_{\ell-1}(\varphi^\circ g).
\]
Consequently, the influence functions of $\hat\Delta_{\mathrm{CV}}$ and
$\hat\Delta_{\mathrm{hyb}}$ satisfy
\begin{align*}
  \infl_{\Id} + \varepsilon_\ell\A_{\ell-1}(\varphi^\circ g)
  &= \varepsilon_\ell H_{\varphi, g} + O_{L^2(\pi_{\ell-1})}(\varepsilon_\ell^2), \\
  \infl_{T_{\ell, g_D}} + \varepsilon_\ell\A_{\ell-1}\bigl(\varphi^\circ(g_O - g_D)\bigr)
  &= \varepsilon_\ell\bigl(H_{\varphi, g_D} + \A_{\ell-1}(\varphi^\circ(g_O - g_D))\bigr)
  + O_{L^2(\pi_{\ell-1})}(\varepsilon_\ell^2) \\
  &= \varepsilon_\ell H_{\varphi, g_O} + O_{L^2(\pi_{\ell-1})}(\varepsilon_\ell^2),
\end{align*}
proving (i). A frozen pilot center $\bar\varphi_{\rm tr}$ in place of $\E_{\pi_{\ell-1}}\varphi$
adds $\varepsilon_\ell(\E_{\pi_{\ell-1}}\varphi-\bar\varphi_{\rm tr})\A_{\ell-1}g$ to the control
term. It is centered, and preserves the second-order remainder if the
centering error is $O(\varepsilon_\ell)$ and $\A_{\ell-1}g$ is bounded in $L^2(\pi_{\ell-1})$.
Part (ii) follows by squaring the normalized weight expansion above and
integrating. For (iii), denote the scaled influence remainder by $E_{\rm inf,\ell}$. Then \cref{thm:est_var}\hyperref[part:snis]{(ii)} gives
$\infl_{T_\ell} = \varepsilon_\ell H_{\varphi, g_\ell} + \varepsilon_\ell^2E_{\rm inf,\ell}$
with $\sup_\ell\nrm{E_{\rm inf,\ell}}_{L^2(\pi_{\ell-1})} < \infty$; if
$\nrm{H_{\varphi, g_\ell}}_{L^2(\pi_{\ell-1})} = O(\varepsilon_\ell)$, then
$\nrm{\infl_{T_\ell}}_{L^2(\pi_{\ell-1})} = O(\varepsilon_\ell^2)$, so
$\V_{\pi_{\ell-1}}[\infl_{T_\ell}] = O(\varepsilon_\ell^4)$ and
$\Sigma_{P_{\ell-1}}(\infl_{T_\ell}) \leq 2\gamma_{\mathrm{gap},\ell}^{-1}\V_{\pi_{\ell-1}}[\infl_{T_\ell}] = O(\varepsilon_\ell^4)$
under $\inf_\ell \gamma_{\mathrm{gap},\ell} > 0$.
\end{proof}

\subsection{When the leading SNIS variance can vanish}
\begin{proposition}[Attainability and zero-set obstruction]\label[proposition]{prop:rate_obstruction}
Let $\pi_0$ have a positive $C^1$ density $p_0$ on $\R$, let $\varphi$ be
continuous, let $\psi$ be an integrable perturbation and set $b_\varphi=(\psi^\circ\varphi^\circ)^\circ\in L^1(\pi_0)$.
Here centering is under $\pi_0$. For a scalar perturbation size
$\varepsilon>0$ and potential increment $\psi$, denote the perturbed
law by $\pi_\varepsilon$, the map by $T_\varepsilon=\Id+\varepsilon g$
and its influence function by $\infl_\varepsilon$. In the examples $\pi_\varepsilon\propto e^{-\varepsilon\psi}\pi_0$.
\begin{enumerate}[label=(\roman*),leftmargin=1.8em,itemsep=2pt,topsep=3pt]
  \item \emph{Compatibility:} a locally bounded $g$ with
    $\A_0(\varphi^\circ g) = b_\varphi$ and $\pi_0\varphi^\circ g \in W^{1,1}(\R)$
    exists only if $\int_{-\infty}^{x_0} b_\varphi(t)\,\pi_0(\mathrm{d}t) = 0$ at every zero
    $x_0$ of $\varphi^\circ$.
  \item \emph{Attainability ($O(\varepsilon^4)$):} for $\pi_0 = \mathcal{N}(0, 1)$,
    $\varphi(x) = x$, and smooth bounded
    $\psi(x) = ((1-3x^2)e^{-x^2} - 1)/x$ ($\psi(0) = 0$), the globally
    Lipschitz field $g(x) = e^{-x^2}$ gives $H_{\varphi, g} \equiv 0$, so
    $T_\varepsilon = \Id + \varepsilon g$ is globally invertible for
    $\varepsilon < \sqrt{e/2}$ with $\V_{\pi_0}[\infl_\varepsilon] = O(\varepsilon^4)$,
    whereas identity and exact quantile transport remain $\Theta(\varepsilon^2)$.
  \item \emph{$H^1$ obstruction:} for $\pi_0 = \mathcal{N}(0, 1)$,
    $\psi(x) = -x$, and $\varphi(x) = x^2$ ($\varphi^\circ = x^2 - 1$), the
    unique $W^{1,1}$-weighted solution of $\A_0 f = x - x^3$ is
    $f(x)=x^2+1$. Write $H^1(\pi_0)$ for functions whose values and first weak derivatives are square integrable under $\pi_0$. Let $\mathcal D$ consist of smooth $g$ with
    $u=(x^2-1)g\in H^1(\pi_0)$ and $p_0 g\in W^{1,1}(\R)$.
    Writing $\Phi_{\rm N}$ for the standard Gaussian CDF, we have
    \[
      \inf_{g\in\mathcal D}\nrm{H_{\varphi,g}}_{L^2(\pi_0)}^2
      =\frac{8p_0(1)^2}{1-\Phi_{\rm N}(1)}\approx 2.9523 .
    \]
\end{enumerate}
\end{proposition}

\phantomsection\label{proof:rate_obstruction}
\begin{proof}[Proof of \cref{prop:rate_obstruction}]
For~(i), put $f=\varphi^\circ g$. Writing $\A_0 f = \pi_0^{-1}(\pi_0 f)' = b_\varphi$ with $\pi_0 f \in W^{1,1}(\R)$
and using $\pi_0(x)f(x) \to 0$ as $x \to -\infty$ yields
\[
  \pi_0(x)f(x) = \int_{-\infty}^{x} b_\varphi(t)\,\pi_0(\mathrm{d}t), \qquad x \in \R.
\]
Continuity of $p_0,\varphi$ and local boundedness of $g$ force the continuous representative of $p_0\varphi^\circ g$ to vanish at
every zero $x_0$ of $\varphi^\circ$.  For~(ii), under $\pi_0 = \mathcal{N}(0, 1)$,
$\A_0(x e^{-x^2}) = (1 - 3x^2)e^{-x^2}$, so
\[
  \psi(x) = \frac{(1 - 3x^2)e^{-x^2} - 1}{x} = -4x + O(x^3)
\]
is smooth, odd, and bounded ($\E_{\pi_0}[\psi] = 0$), and satisfies
$x\psi(x) = \A_0(x e^{-x^2}) - 1$.  Taking expectations gives
$\E_{\pi_0}[x\psi(x)] = -1$, whence $(\psi^\circ\varphi^\circ)^\circ = \A_0(x e^{-x^2})$
and $H_{\varphi, g} \equiv 0$.  Since $\operatorname{Lip}(g) = \sqrt{2/e}$,
$T_\varepsilon$ is a global diffeomorphism for $\varepsilon < \sqrt{e/2}$ and
\cref{thm:cv_equiv}(iii) gives $\V_{\pi_0}[\infl_\varepsilon] = O(\varepsilon^4)$;
here the small-step hypotheses hold since $g,g',xg,\psi,\psi'$ are bounded
and Gaussian moments are finite. Identity has $H_{\varphi,0}=-\A_0(xg)$
nonconstant. For exact quantile transport, let $\tau$ denote a scalar perturbation and let $\pi_\tau$ have density $p_\tau\propto p_0 e^{-\tau\psi}$
with CDF $F_\tau$ and set $T_{\tau}^*=F_\tau^{-1}\circ F_0$. Write $v_\tau$ for the velocity of this map in the target coordinates. Differentiating
$F_\tau(T_{\tau}^*(x))=F_0(x)$ gives
\[
 \partial_\tau T_{\tau}^*(x)=v_\tau(T_{\tau}^*(x)),\qquad
 v_\tau(y)=\frac{\int_{-\infty}^y(\psi(t)-\E_{\pi_\tau}\psi)p_\tau(t)\,\mathrm{d}t}{p_\tau(y)}.
\]
Bounded $\psi$ gives $p_\tau\asymp p_0$ uniformly near zero. Integrating from
either tail bounds the numerator by $C\min(F_0(y),1-F_0(y))$, whose ratio
to $p_0(y)$ is bounded by the Gaussian tail estimate. Dominated convergence
therefore gives $(T_\varepsilon^*-\Id)/\varepsilon\to v_0$ in $L^2(\pi_0)$.
Since $\A_0v_0=\psi$ is nonlinear, $v_0$ is nonconstant. Exact weights
give $\infl_\varepsilon=(T_\varepsilon^*-\Id)^\circ$, proving the claim.

For (iii), $(p_0 f)'=p_0 b_\varphi$ for $f=x^2+1$. The homogeneous term $C/p_0$ is
excluded by $p_0 f\in W^{1,1}$. For $g\in\mathcal D$, $p_0 u\in W^{1,1}$
by Cauchy--Schwarz and $(p_0 u)'=p_0(u'-xu)$. The Gaussian identity
$\nrm{\A_0u}_{L^2(\pi_0)}^2=\nrm{u}_{H^1(\pi_0)}^2$ follows by integrating
the cross term $-2xuu' p_0$ by parts for compactly supported smooth functions
and passing to the limit by density. Since $p_0 u$ vanishes at $\pm1$ and
at infinity, $\int_I\A_0u\,\mathrm{d}\pi_0=0$ on each component $I$ of
$\R\setminus\{-1,1\}$. Hence $H_{\varphi,g}=\A_0u-b_\varphi$ satisfies
\[
 \nrm{H_{\varphi,g}}_{L^2(\pi_0)}^2
 \ge\sum_I\frac{(\int_I b_\varphi\,\mathrm{d}\pi_0)^2}{\pi_0(I)}
 =\frac{8p_0(1)^2}{1-\Phi_{\rm N}(1)},
\]
using $f(\pm1)=2$. To see sharpness, on each $I$ approximate
$b_\varphi-\int_I b_\varphi\,\mathrm{d}\pi_0/\pi_0(I)$ in $L^2(I,\pi_0)$ by mean-zero
$z\in C_c^\infty(I)$, correcting each approximant's integral with a fixed
unit-integral bump. Then $u(x)=p_0(x)^{-1}\int_{\inf I}^x z(t)p_0(t)\,\mathrm{d}t$ is compactly
supported in $I$, $\A_0u=z$, and $u/(x^2-1)$ extends smoothly by zero.
Summing these fields over the three intervals attains the bound in the limit.
\end{proof}

\subsection{Transfer across levels and nested spaces}\label{app:transfer}
For a field fitted at level $j$, if refinement adds independent prior coordinates, decompose
$v=(v_{\rm old},v_{\rm new})$ into the first $d_j$ coordinates and
the remaining $d_\ell-d_j$. Denote the extended map by $T_{\ell,j}$.
For nested coordinates in the same units, use
\[
 T_{\ell,j}(v)=\bigl(v_{\rm old}+(\varepsilon_\ell/\varepsilon_j)
 (T_j(v_{\rm old})-v_{\rm old}),\,v_{\rm new}\bigr).
\]
The Jacobian is block diagonal with an identity block on the new
coordinates. We check invertibility of the rescaled first block and
evaluate both likelihoods with their own level projections. This
extension leaves any mismatch in the new coordinates to the weights.
The timed Darcy study keeps all 256 coordinates fixed (\cref{sec:darcy_exp}).

\subsection{The distribution fit as a projection}
Let $\mathcal G$ be the span of the basis fields $b_1,\ldots,b_{n_b}$ in
\cref{prop:obs_aware}.
\begin{corollary}[Distribution matching and the predicted gain]\label[corollary]{cor:stein_ls}
Let $\Pi_{\mathcal{G}}$ be the $L^2(\R^d, \pi_{\ell-1})$-orthogonal projection
onto $\operatorname{span}\{(\A_{\ell-1} b_j)^\circ\}_{j=1}^{n_b}$, and let
$\mathcal R_\ell^2 := \nrm{\Pi_{\mathcal{G}}\psi_\ell^\circ}_{L^2(\pi_{\ell-1})}^2 /
\nrm{\psi_\ell^\circ}_{L^2(\pi_{\ell-1})}^2$.  Any minimizer of
$\nrm{a_g}_{L^2(\pi_{\ell-1})}$ over $\mathcal{G}$ achieves
$\rho_\ell(g)^2 = 1 - \mathcal R_\ell^2$.  Under \cref{cor:regimes} with
$\mathcal R_\ell^2\to \mathcal R_\infty^2<1$, the asymptotic KL gain is $1/(1-\mathcal R_\infty^2)$.
The same Pearson gain holds under the additional uniform Pearson moment
conditions of \cref{thm:expansion} for both maps.
If $1-\mathcal R_\ell^2=O(\varepsilon_\ell^2)$, KL rate doubling follows under
\textup{\hyperref[ass:A3b]{\textbf{(A3b)}}}, or with the $L^4(\pi_{\ell-1})$ rate in \cref{cor:regimes}(ii) under \textup{\hyperref[ass:A3a]{\textbf{(A3a)}}}.
\end{corollary}

\phantomsection\label{proof:stein_ls}
\begin{proof}[Proof of \cref{cor:stein_ls}]
Because $a_g = (\A_{\ell-1} g)^\circ - \psi_\ell^\circ$, minimizing
$\nrm{a_g}_{L^2(\pi_{\ell-1})}^2$ over $g \in \mathcal{G}$ orthogonally projects
$\psi_\ell^\circ$ onto $\operatorname{span}\{(\A_{\ell-1} b_j)^\circ\}_{j=1}^{n_b}$
in $L^2(\R^d, \pi_{\ell-1})$.  By Pythagoras' theorem,
\[
  \nrm{a_g}_{L^2(\pi_{\ell-1})}^2
  = \nrm{\psi_\ell^\circ}_{L^2(\pi_{\ell-1})}^2
  - \nrm{\Pi_{\mathcal{G}}\psi_\ell^\circ}_{L^2(\pi_{\ell-1})}^2
  = (1 - \mathcal R_\ell^2)\,\nrm{\psi_\ell^\circ}_{L^2(\pi_{\ell-1})}^2,
\]
so $\rho_\ell(g)^2=1-\mathcal R_\ell^2$. This gives the KL claims by
\cref{cor:regimes}. Under the additional moments, dividing the two
Pearson expansions in \cref{thm:expansion} by $\varepsilon_\ell^2$
gives limits $\eta^2$ for identity and $(1-\mathcal R_\infty^2)\eta^2$ for transport.
At $\mathcal R_\infty^2=1$ the latter vanishes and no finite limiting gain follows.
\end{proof}

\section{Supplementary benchmark protocols}\label{app:exp_supp}
We use HMC for the fits in \cref{sec:validation} and
monitor mixing with the potential scale reduction factor $\widehat R$.
Pointwise 95\% bootstrap intervals
condition on the data. We resample whole runs for the
\hyperref[study:A]{reference check}, independent fits for correction
variances and randomized blocks for timings. For each RMSE resample
we draw one common Gaussian perturbation of the independent reference
using its estimated Monte Carlo covariance. The settings in
\cref{sec:exp_setup} apply to the rate and fitting diagnostics. Each
subsequent study specifies its own sampling design.

\subsection{Benchmark hierarchies, discretizations, and observables}\label{sec:exp_setup}
In the PDE examples, $x$ is a spatial point, $p$ is pressure and $u$
is log permeability. We represent $u$ by a sine series with Gaussian
coefficients $\theta_j$ and use $n_\ell$ cells per coordinate.
The exponent $\alpha_{\rm pr}$ controls the decay of the one-dimensional
series. In two dimensions we order the positive integer frequency pairs
$(\xi_{j,1},\xi_{j,2})$ by decreasing prior eigenvalue $\Lambda_j$.
For classification, $f$ denotes the latent logit and $f_\ell$ its
level-$\ell$ approximation.

We evaluate our theoretical predictions and closed-form estimators across four
multilevel hierarchies.  For these diagnostics, ridge and shrinkage
hyperparameters in~\eqref{eq:obs_aware} and~\eqref{eq:affine} are selected on a
held-out $20\%$ validation split of the Phase-1 training pool.

\subsubsection*{One-dimensional elliptic PDE ($d \in \{2, 64\}$, $s = 2$)}
We solve $-(e^u p')' = 1$ on $(0, 1)$ with homogeneous Dirichlet boundary
conditions $p(0) = p(1) = 0$ by midpoint finite differences ($h_\ell = 1/n_\ell$)
under a standard Gaussian prior $\theta \sim \mathcal{N}(0, I_d)$ on the
log-diffusivity modes
\[
  u(x) = \sum_{j=1}^{d} j^{-\alpha_{\rm pr}}\theta_j\sin(j\pi x).
\]
In the two-parameter test ($d = 2$, $\alpha_{\rm pr} = 1$, $n_\ell = 4\cdot 2^\ell$),
three noisy pressure observations $p(1/4), p(1/2), p(3/4)$ are generated from a
$2048$-cell reference solve with Gaussian noise standard deviation $10^{-3}$;
expectations are evaluated on a $301\times 301$ quadrature grid, and $g$ is a
cubic polynomial fitted by minimizing $\Lkl_\ell(T_\ell)$ with a quadratic
penalty for $\det\nabla T_\ell<0.2$ at grid points. This numerical check
does not certify global invertibility. In dimension $d = 64$
($\alpha_{\rm pr} = 3/2$, $n_\ell = 32\cdot 2^\ell$ for $\ell = 0, \dots, 4$), we
observe $15$ interior pressures $p(j/16)$ ($j = 1, \dots, 15$) with noise
standard deviation $2{\times}10^{-3}$, and draw $8000$ coarse samples per level
via preconditioned Crank--Nicolson (pCN) chains ($4000$ for fitting, $4000$
held out).  To probe non-Gaussian geometry, we also construct skewed and bimodal
$d = 64$ variants by adjusting the field amplitude, sensor locations, and
ground truth to induce marginal skewness $1.4$ and two separated posterior
modes, respectively.

\subsubsection*{Bayesian GP binary classification ($d = 32$)}
We sample $n = 400$ covariates $x_i \sim \mathcal{U}([-2, 2]^2)$ with binary
labels $y_i^{\rm cls} \in \{-1, +1\}$ generated from a smooth nonlinear logit surface,
using a radial basis function (RBF) kernel
$K_{\rm GP}(x, x') = 1.5^2\exp(-\nrm{x - x'}_2^2/(2\cdot 0.75^2))$ truncated to its top
$d = 32$ eigenmodes ($\theta \sim \mathcal{N}(0, I_{32})$).  The hierarchy uses
the Bernoulli-logit negative log-likelihood
\[
  \Phi_\ell(\theta) = \sum_{i=1}^{n}\log\bigl(1 + \exp(-y_i^{\rm cls} f_\ell(x_i; \theta))\bigr)
\]
built from Nystr\"om approximations with nested sets of inducing points of sizes
$r_{\rm GP,\ell} \in \{32, 44, 60, 80, 108\}$ (for which the relative Frobenius error in the latent function matrix
decays from $8.4{\times}10^{-2}$ to $3.1{\times}10^{-5}$).  Coarse pools of
$8000$ draws ($4000$ train / $4000$ test) are generated by
Laplace-preconditioned Metropolis-adjusted Langevin algorithm (MALA) chains
with acceptance rate $0.80$--$0.81$. In the GP rate diagnostics we set $\varepsilon_\ell$
    to the sample standard deviation of the log-likelihood difference
    on the 4,000 coarse training draws. The four scales are
    $1.024$, $0.120$, $0.0231$ and $0.00184$.

\subsubsection*{Two-dimensional Darcy flow ($d = 256$, $s = 2$)}
We solve $-\nabla\cdot(e^u\nabla p) = 1$ on $(0, 1)^2$ with $p = 0$ on
$\partial(0, 1)^2$ and Karhunen--Lo\`eve expansion
\[
  u(x_1, x_2) = \sum_{j=1}^{256}\theta_j\Lambda_j^{1/2}
  \sin(\xi_{j,1}\pi x_1)\sin(\xi_{j,2}\pi x_2),
  \qquad \Lambda_j = (\xi_{j,1}^2 + \xi_{j,2}^2)^{-2},
  \qquad \theta \sim \mathcal{N}(0, I_{256}),
\]
with $49$ interior observations $p(i/8, j/8)$ ($i, j = 1, \dots, 7$)
generated from a $256\times 256$ reference solve with noise standard deviation
$10^{-3}$.  Five-point finite differences on $n_\ell\times n_\ell$ grids
($n_\ell = 16\cdot 2^\ell$, $\ell = 0, \dots, 4$, $16^2$--$256^2$) with exact
edge coefficients are solved by conjugate gradients preconditioned with one
multigrid V$(2,2)$-cycle, and gradients are computed via implicit
differentiation (costing $c_{\ell,\rm solve}=n_\ell^2$ units per forward solve and
$2c_{\ell,\rm solve}$ per gradient). Let $V_{64}$ contain the leading 64 eigenvectors of the
coarse-posterior average of the outer product of the negative log-likelihood gradient with itself.
Write $\widehat C_{64}$ for the sample covariance in this subspace.
The Darcy MALA chains use the preconditioner
$P_{\mathrm{pre}}=I_{256}+V_{64}(\widehat C_{64}-I_{64})V_{64}^\top$.

\subsubsection*{Observables}
Let $\sigma(t) := (1 + e^{-t})^{-1}$ and let $(\mu_0, \mathrm{sd}_0)$ denote the
coarse posterior mean and standard deviation of the target quantity.  On the
1D and 2D PDE benchmarks (at $x_* = 0.3$ in 1D and $x_* = (0.3, 0.6)$ in 2D),
we evaluate the point value $\varphi_{\mathrm{pt}} = u(x_*)$, centered variance
$\varphi_{\mathrm{var}} = (u(x_*) - \mu_0)^2$, smooth exceedance probability
$\varphi_{\mathrm{exc}} = \sigma(6((u(x_*) - \mu_0)/\mathrm{sd}_0 - 1))$, and
oscillatory stress test $\varphi_{\mathrm{osc}} = \sin(6u(x_*)/\mathrm{sd}_0)$.
On GP classification at test point $x_* = (0.55, -0.45)$ with predictive
probability $p_* = \sigma(f(x_*))$, we evaluate binary predictive entropy
$\varphi_{\mathrm{ent}} = -p_*\log p_* - (1 - p_*)\log(1 - p_*)$,
decision-boundary risk $\varphi_{\mathrm{fail}} = \sigma(6(0.5 - p_*))$, and
$\varphi_{\mathrm{osc}} = \sin(5f(x_*)/\mathrm{sd}_0)$.

\Cref{app:extra} gives the optimizer settings, additional
comparisons and correlated-chain diagnostics.

\subsection{Additional solver and cost comparisons}\label{app:extra}
To validate the bounded-tail hypothesis of
\cref{thm:est_var}\hyperref[part:imh]{(i)} on GP $\ell = 2$--$4$, we multiply the learned affine
field by a $C^2$ quintic radial cutoff $\chi_{\rm cut}(\nrm{v}_2)$ equal to $1$ inside the empirical 99th percentile of $\|v\|_2$ and $0$ beyond the 99.9th percentile plus $1.5$,
computing exact Jacobian determinants from
\[
  \nabla T_\ell(v) = I_d + \varepsilon_\ell\chi_{\rm cut}(\nrm{v}_2)\nabla g(v)
  + \varepsilon_\ell\frac{\chi_{\rm cut}'(\nrm{v}_2)}{\nrm{v}_2}\,g(v)v^\top,
  \qquad \det\nabla T_\ell(v) > 0.
\]
This preserves the held-out KL divergence while giving exact-to-predicted IMH
variance ratios $1.015, 1.003, 1.000$ at $\ell = 2, 3, 4$.

Let $\widehat{\mathcal L}_\ell(\vartheta)$ denote the training average of the map-dependent terms in~\eqref{eq:kl}. \Cref{tab:d64_diag}a compares closed-form Stein least squares against direct
L-BFGS-B minimization ($120$ iterations, \texttt{ftol=1e-13},
\texttt{gtol=1e-9}) of the rescaled objective
$\varepsilon_\ell^{-2}\widehat{\mathcal{L}}_\ell(\vartheta) + \lambda\nrm{\vartheta}_2^2$
over the exact same $k = 16$ affine space ($N_{\mathrm{tr}} = 4000$,
$\lambda \in \{10^{-2}, \dots, 10^4\}$).  Without the Stein control variate
(\cref{prop:stein_cv}), $O(\varepsilon_\ell)$ gradient noise causes L-BFGS to
terminate near the identity at $\ell \geq 2$.  With the control variate, L-BFGS
recovers curvature effects at the coarsest level $\ell = 1$, whereas closed-form
Stein least squares achieves $1.42$--$1.43\times$ lower held-out KL at
$\ell = 2, 3$ using $86$--$121\times$ fewer fine evaluations; warm-starting
L-BFGS from Stein LS halves evaluations without altering final KL.  The evaluation counts compare affine solvers only.

For comparison on $d = 64$ levels $1$--$3$, an oracle moment-matching shift fitted
to $8000$ fine draws yields KL
$(7.64{\times}10^{-2}, 1.14{\times}10^{-2}, 8.51{\times}10^{-3})$, while a
two-layer width-$256$ ResNet trained by Adam yields
$(1.89, 4.91, 6.65{\times}10^{-1})$ without the Stein CV (on matched mesh pairs
$32{\to}64$, $64{\to}128$, $128{\to}256$) and
$(5.20{\times}10^{-3}, 3.92{\times}10^{-5}, 1.67{\times}10^{-4})$ with it.
The affine Stein fit gives smaller KL on all three pairs.

Replacing the gradient-informed subspace $\widehat\Sigma_{\nabla\psi}$ by
gradient-free coarse PCA lowers KL gains to $0.6$--$1.1\times$ on the 1D PDE,
$2.8$--$9.3\times$ on GP, and $0.9\times$ on Darcy $\ell = 2$, while leading
prior modes give $1.0$--$1.3\times$ on 1D PDE and $9.8\times$ on Darcy (versus
$36.6\times$ with $\widehat\Sigma_{\nabla\psi}$), confirming that
$\nabla\psi_\ell$ is essential on 1D PDEs and improves Darcy $3.7\times$.

Let $\epsilon_{\rm tol}$ denote the target tolerance, $\gamma$ the solver cost exponent and $\mathcal W_{\rm train}$ the fitting cost. On $d = 64$ ($\ell = 0$--$4$), achieving
total estimator variance $\epsilon_{\mathrm{tol}}^2/2$ given effective
per-sample variances $v_\ell$ and costs $c_\ell$ requires total work
\[
  \mathcal W(\epsilon_{\mathrm{tol}})
  = \frac{2}{\epsilon_{\mathrm{tol}}^2}\Biggl(\sum_{\ell=0}^{L}\sqrt{v_\ell c_\ell}\Biggr)^2
  + \mathcal W_{\mathrm{train}},
\]
where an IMH step charges one fine solve plus one independent coarse draw
(coarse MALA integrated autocorrelation time (IACT) times one forward and one adjoint solve), a synchronous MALA
step charges one forward and one adjoint solve at both levels, and training
charges $4000$ coarse draws, fine solves, and adjoint solves per fitted level.
\Cref{tab:e2e} reports the resulting asymptotic speedups under solver cost
scaling $2^{\gamma\ell}$ ($\gamma = 1$ actual 1D solver; $\gamma = 2, 3$
higher-dimensional cost models).

We also benchmark Stein least squares on Test Case~1 of \citet{beh2026seot}
with spatial coordinate $t$, conductivity $a$, uniform parameter vector $x$ and Fourier modes $e_j$ ($d = 50$, levels $0$--$9$): $-(a p')' = 100 t$ on $(0, 1)$ with
$a(t) = 0.15 + \sum_{j=1}^{50} x_j\,0.4\cdot 4^{-j} e_j(t)$ ($e_j(t) = \sin(j\pi t)$
for odd $j$, $\cos(j\pi t)$ for even $j$), uniform prior
$x \sim \mathcal{U}([-1, 1]^{50})$ sampled in unconstrained coordinates
$z = \operatorname{atanh}(x)$, P1 finite elements on $2^{\ell+3}$ cells,
observations $p(1/4), p(3/4)$ with noise $0.05$ from a $2^{14}$-cell reference
solve, and observable $\varphi = p(1/2)$.  Coarse draws use $8000$
preconditioned MALA chains per level (initialized at $\ell = 0$ by importance
resampling $10^6$ prior draws, matching direct importance sampling with
$\E_{\pi_0}[\varphi] = 52.54$ vs.\ $52.43$ and SD $0.36$ vs.\ $0.37$).  As
shown in \cref{tab:beh}, Stein least squares continues decaying as $O(h_\ell^2)$
through $\ell = 9$ (versus published entropic-OT and MLSMC-pCN values from
\citet{beh2026seot} on their separate data realization, where entropic OT
plateaus near $9{\times}10^{-6}$ at $N_\ell = 100$ for $\ell = 7$--$9$).

\begin{table}[t]
\centering
\small
\setlength{\tabcolsep}{6pt}
\begin{tabular}{@{}lcccccc@{}}
\toprule
& \multicolumn{3}{c}{vs.\ identity} & \multicolumn{3}{c}{vs.\ sync.\ MALA} \\
\cmidrule(lr){2-4}\cmidrule(lr){5-7}
cost exponent $\gamma$ & 1 & 2 & 3 & 1 & 2 & 3 \\
\midrule
least squares, per level & $2.5\times$ & $3.0\times$ & $3.9\times$ & $2.3\times$ & $4.0\times$ & $8.8\times$ \\
least squares, learned once & $2.4\times$ & $2.8\times$ & $3.4\times$ & $2.3\times$ & $3.8\times$ & $7.8\times$ \\
sync.\ MALA & $1.1\times$ & $0.7\times$ & $0.4\times$ & $1.0\times$ & $1.0\times$ & $1.0\times$ \\
\bottomrule
\end{tabular}
\caption{Modeled asymptotic speedup with training charged ($d = 64$ PDE,
levels $0$--$4$) under solve cost $2^{\gamma\ell}$ ($\gamma = 1$ actual 1D
solver; $\gamma = 2, 3$ cost models).}
\label{tab:e2e}
\end{table}

\begin{table}[t]
\centering
\small
\setlength{\tabcolsep}{7pt}
\begin{tabular}{@{}rcccc@{}}
\toprule
Level $\ell$ & Identity & Stein LS & Entropic OT & MLSMC-pCN \\
\midrule
1 & $8.4$ & $\mathbf{0.19}$ & $0.48$ & $2.86$ \\
3 & $4.5{\times}10^{-2}$ & $\mathbf{2.6{\times}10^{-3}}$ & --- & --- \\
5 & $2.3{\times}10^{-3}$ & $\mathbf{1.2{\times}10^{-4}}$ & --- & --- \\
7 & $1.4{\times}10^{-4}$ & $\mathbf{8.6{\times}10^{-6}}$ & ${\approx}\,9{\times}10^{-6}$ & --- \\
8 & $3.7{\times}10^{-5}$ & $\mathbf{2.5{\times}10^{-6}}$ & ${\approx}\,9{\times}10^{-6}$ & --- \\
9 & $8.9{\times}10^{-6}$ & $\mathbf{4.9{\times}10^{-7}}$ & ${\approx}\,9{\times}10^{-6}$ & --- \\
\bottomrule
\end{tabular}
\caption{External reference: effective variance per sample on Test Case~1 of
\citet{beh2026seot} with spatial coordinate $t$, conductivity $a$, uniform parameter vector $x$ and Fourier modes $e_j$ ($d = 50$, levels $0$--$9$; published entropic-OT and
MLSMC-pCN numbers are reported from their separate data realization at
$N_1 = 35356$ and $N_{7\text{--}9} = 100$).}
\label{tab:beh}
\end{table}

\subsection{Multi-observable and correlated-chain diagnostics}
We also validate the multi-observable and autocorrelation-aware extensions of
\cref{prop:obs_aware}.  When fitting a single $k = 16$ map simultaneously
to $m \in \{1, 5, 10, 20\}$ equally weighted exceedance thresholds ($d = 64$
PDE) or test-point entropies ($d = 32$ GP),~\eqref{eq:obs_aware} outperforms
distribution matching at every $m$: at $m = 20$ and $\ell = 3$, mean /
worst-case variance gain reaches $42.1\times$ / $22.6\times$ (versus
$35.2\times$ for Dist.\ $T_\ell$) on PDE and $86.3\times$ / $48.7\times$
(versus $79.1\times$) on GP.  For the autocorrelation test, let $\mathbf 1_4$ be the vector of four ones and set $\varepsilon=0.1$. We use
$\pi_{\ell-1} = \mathcal{N}(0, I_4)$, $\pi_\ell = \mathcal{N}(\varepsilon\mathbf 1_4, I_4)$, and
$\varphi(x) = \sin(2.5x_1) + \sin(2.5x_2) + 0.5x_3 + 0.5x_4$ along an
anisotropic first-order autoregressive chain with lag-1 correlations $(0.97, 0.97, 0.10, 0.10)$
($200$ chains of $1000$ steps).  Using a lag-$25$ Bartlett long-run covariance
lowers chain variance to $0.070$ (IACT $2.26$), compared with $0.107$ (IACT
$3.47$) for marginal observable-aware regression ($\beta = 0$), $0.140$ (IACT
$2.50$) for distribution matching, and $0.390$ (IACT $2.88$) for identity
($1.52\times$ gain over marginal Obs.\ $T_\ell$).  Similarly, on $d = 64$
correlated MALA chains ($32$ runs, $N_{\mathrm{tr}} = 1600, k = 16$), per-step
variance on $\varphi_{\mathrm{osc}}$ across $\ell = 1$--$4$ drops from
$(5.1{\times}10^{-1}, 6.2{\times}10^{-2}, 5.0{\times}10^{-3}, 3.4{\times}10^{-3})$
under sync.\ MALA and
$(9.7{\times}10^{-2}, 1.1{\times}10^{-3}, 4.0{\times}10^{-5}, 3.2{\times}10^{-6})$
under $T_\ell = \Id$ to
$(1.6{\times}10^{-2}, 1.6{\times}10^{-4}, 1.3{\times}10^{-5}, 7.9{\times}10^{-7})$
for Dist.\ $T_\ell$ and
$(1.1{\times}10^{-2}, 7.1{\times}10^{-5}, 6.6{\times}10^{-6}, 3.3{\times}10^{-7})$
for Obs.\ $T_\ell$.

\subsection{Independent fits and timed sampling protocols}\label{app:paired}

For the comparison in \cref{tab:cv_sep}, each repetition uses
20 new Hamiltonian Monte Carlo (HMC) chains. We discard 150
transitions per chain. For the elliptic and GP problems we retain
400 states per chain and assign 8 chains to fitting, 2 to validation
and 10 to testing. For Darcy we retain 200 per chain and allocate
12, 3 and 5 chains, respectively. After selecting the penalty we
refit the preprocessing, basis and coefficients on the combined
fitting and validation sets. Across the unconstrained fits, the
largest rank-normalized split or folded potential scale reduction
factor $\widehat R$ was below $1.005$.

In \cref{sec:timing}, each elliptic job starts in a fresh process,
builds the model and preconditioner, and generates its own posterior
draws. Each of 40 chains discards 100 steps after tuning. Each fit
uses 1,600 training states per correction. A 48-step pilot allocates
time in proportion to the square root of the product of estimated
long-run variance and measured step cost.

For \cref{sec:darcy_exp}, five independence Metropolis chains per
component supply the SNIS inputs. Gaussian proposals use the $16^2$
grid for the base and first correction and the $32^2$ grid thereafter.
The clock includes construction of both proposals. Each acceptance
test uses the posterior required for that component. After 100
discarded transitions per chain the base and four corrections retain
$(12000,3200,1000,400,250)$ states in total across chains. Refit and
Reuse share production draws. Separate 20-chain checks give
$\widehat R<1.002$ on all four coarse grids. Independent importance
sampling gives a finest-grid reference mean of $0.249005$ with
standard error $0.000207$. For the exploratory three- and four-second
comparisons we resample the 20 blocks 30,000 times with a common
reference perturbation in each resample.

\subsection{Verification of the elliptic reference}\label{app:reference}
For each of the base and finest grids we averaged two independent HMC
ensembles, one preconditioned by an empirical covariance and one by a
Gauss--Newton approximation at the posterior mode. Each retained
12,000 steps on each of 256 chains. We use these direct estimates
to assess the effect of incomplete equilibration on a telescoping
reference.

To quantify sensitivity to burn-in, we compare the direct HMC
estimate with a five-level reference based on pCN sampling. After
3,000 transitions the base-grid point mean is $0.321608$. Extending
those chains by 9,000 transitions and averaging the last 3,000 gives
$0.333263$, close to the independent HMC value of $0.333347$.
The base term accounts for $96.2\%$ of the difference between the
short-chain telescoping estimate ($0.320045$) and the direct
finest-grid estimate ($0.332251$).

This difference matters when scoring the samplers. For the same
64 identity SNIS estimates at the largest budget, the point RMSE
is $8.57\%$ against the short-chain reference and $0.75\%$
$[0.64,0.87]$ against HMC. The corresponding oscillatory RMSEs
are $1.48\%$ and $0.41\%$ $[0.35,0.46]$. We use the direct HMC
reference throughout \cref{sec:timing}.

\subsection{Separate Darcy diagnostics with MALA}\label{app:mala}
On $d = 256$ Darcy flow with the unbounded point observable
$\varphi_{\mathrm{pt}} = u(0.3, 0.6)$ (subject to the fourth-moment conditions in
\cref{prop:snis,thm:est_var}), held-out $1/(1-\mathcal R^2)$ ($k = 64$) rises from $3$
at $N_{\mathrm{tr}} = 2000$ to $189$--$251$ at $N_{\mathrm{tr}} = 14000$.
Offline fits ($12000$ draws from independent MALA chains with step size $0.1$,
acceptance $0.85$, $400$ steps; IMH evaluated on $4000$ held-out draws) achieve
KL gains $73, 207, 267$ at $\ell = 1$--$3$ against predictions $184, 226, 255$,
reflecting higher-order curvature on the coarsest jump $\ell = 1$.  We also
tested starting the hierarchy one grid coarser at $n_0 = 8$ ($8^2 \to 16^2$):
because all $49$ sensors lie on the $7\times 7$ interior nodes of the $8\times 8$
mesh, the $8^2 \to 16^2$ jump is non-perturbative and curvature-dominated (SNIS
variance $4.4$ versus $2.9{\times}10^{-2}$ for sync.\ MALA), confirming
$n_0 = 16$ as the appropriate perturbative base level.

\begin{table}[t]
\centering
\small
\setlength{\tabcolsep}{5pt}
\begin{tabular}{@{}lccccccc@{}}
\toprule
MALA step size $\delta_{\rm M}$ & $0.00625$ & $0.0125$ & $0.025$ & $0.05$ & $0.10$ & $0.15$ & $0.25$ \\
\midrule
Per-step variance & $1.91{\times}10^{-4}$ & $\mathbf{8.62{\times}10^{-5}}$ & $4.01{\times}10^{-4}$ & $4.84{\times}10^{-4}$ & $1.44{\times}10^{-3}$ & $2.66{\times}10^{-3}$ & $8.04{\times}10^{-3}$ \\
Marginal acceptance & $0.998$ & $0.994$ & $0.981$ & $0.948$ & $0.857$ & $0.740$ & $0.473$ \\
Same-decision rate & $0.99999$ & $0.99995$ & $0.9998$ & $0.9995$ & $0.9975$ & $0.9948$ & $0.9869$ \\
Coarse chain IACT & $298.6$ & $165.2$ & $69.6$ & $39.2$ & $20.3$ & $16.5$ & $19.1$ \\
\bottomrule
\end{tabular}
\caption{Synchronous MALA step-size sweep on 2D Darcy $\ell = 2$
($32^2 \to 64^2$; $80$ chains $\times 1000$ steps for $\delta_{\rm M} \leq 0.0125$,
$100$ chains $\times 500$ steps for $\delta_{\rm M} \geq 0.025$).  Online weighted $T_\ell$
achieves $4.4{\times}10^{-5}$ at $1.6\times$ lower per-step solve cost.}
\label{tab:mala_sweep}
\end{table}

As a separate check, \cref{tab:mala_sweep} reports a seven-point synchronous MALA step-size
sweep at Darcy $\ell = 2$ ($\delta_{\rm M} \in [0.00625, 0.25]$), which brackets the
variance minimum at $\delta_{\rm M} = 0.0125$ ($8.62{\times}10^{-5}$) between slow mixing at
$\delta_{\rm M} = 0.00625$ (IACT $298.6$) and accept--reject decoupling for $\delta_{\rm M} \geq 0.025$.
At the best tested step size, synchronous MALA incurs $2.0\times$ higher
per-step variance and $1.6\times$ higher per-step solve cost than online
weighted $T_\ell$ ($4.4{\times}10^{-5}$).


\subsection{Oscillatory Darcy reference and paired runs}\label{app:osc_reference}
We use independent importance samples to estimate the mean on the
$64^2$ grid and a paired correction from $64^2$ to $256^2$. For every
256 draws from the Gaussian proposal based on the $32^2$ posterior
mode, we include one prior draw and evaluate the mixture density.
We use 128 batches of 4,112 draws for the mean and 64 independent
batches of 257 draws for the correction. Within each correction batch
we evaluate both grids on the same draws. We normalize the weights
separately for each grid over all batches in the corresponding sample.
We combine the two independent batch jackknife standard errors in
quadrature. This reference is used only for scoring.

Each fit in \cref{sec:osc_reuse} uses five independent training
chains with 100 discarded transitions and 1,200 retained transitions
per chain. We keep every second retained state, choose penalties on
one held-out chain after fitting on the other four, then refit on all
3,000 states. The training and production chains are independent.
We resample the 20 paired blocks 30,000 times with one common
reference perturbation per resample. Intervals are pointwise.

\end{document}